\pdfoutput=1
\documentclass[journal]{IEEEtran}
\IfFileExists{glyphtounicode-cmex.tex}{\input{glyphtounicode-cmex.tex}}{}
\usepackage[T1]{fontenc}
\usepackage[utf8]{inputenc}
\usepackage{amsmath,amssymb}
\usepackage{booktabs}
\usepackage{array}
\usepackage{url}
\usepackage{cite}
\usepackage{graphicx}
\usepackage{tabularx}
\usepackage[hidelinks]{hyperref}
\usepackage{microtype}
\newcommand{\Pass}{\textbf{[Pass]}}
\newcommand{\Fail}{\textbf{[Unmet]}}
\newcommand{\Desc}{\textit{[Descriptive]}}
\newcommand{\Post}{\textit{[Post hoc]}}
\newcommand{\Cp}{\ensuremath{C_{\mathrm p}}}
\newcommand{\Cf}{\ensuremath{C_{\mathrm f}}}
\hypersetup{
  pdftitle={Fewer Messages or Coarser Messages? Predicting the Better Equal-Bit Scheme from Natural Messages},
  pdfauthor={Xuanyu Yang and Tong Guo},
  pdfsubject={Version 2}
}

\newcommand{\pp}{\,pp}
\newcommand{\TtoI}{T$\to$I}

\newcommand{\rseE}{\mathbb{E}}

\newcommand{\rsenorm}[1]{\lVert#1\rVert}
\newcommand{\rseip}[2]{\langle #1,#2\rangle}
\newcommand{\rselead}[1]{\emph{#1}\space}
\newcommand{\rseend}{\hfill$\square$}
\newenvironment{rsetablebody}[1][.94\columnwidth]{\centering\begin{minipage}{#1}\footnotesize
  \setlength{\tabcolsep}{3.2pt}}{\end{minipage}\par}
\newcommand{\rsetabnote}[1]{\par\smallskip\noindent\emph{Note.} #1\par}

\begin{document}

\title{Fewer Messages or Coarser Messages? Predicting the Better Equal-Bit Scheme from Natural Messages}

\author{Xuanyu~Yang and Tong~Guo\thanks{Preprint, version 2. This work has not been peer reviewed.}\thanks{X. Yang is with the University of Washington, Seattle, WA, USA \mbox{(e-mail: xy223@uw.edu)}.}\thanks{T. Guo is with the Department of Electrical and Computer Engineering, The University of Hong Kong, Hong Kong \mbox{(e-mail: u3677981@connect.hku.hk)}.}}

\markboth{Preprint, December 2026}{Yang and Guo: Predicting Equal-Bit Communication}

\maketitle

\begin{abstract}
At a fixed bit budget, should a recurrent sender transmit precise updates when messages change or coarser updates at every step? From uncompressed messages we estimate reconstruction errors for direct quantization, residual coding and transmission on change, including timing costs. We predict the winner and its lead. A rule based on message persistence and change concentration failed prospectively. A revised formula met all criteria on familiar tasks with fresh seeds but missed targets for selection accuracy and residual distortion on new tasks. All large-gap selection errors in that test on new tasks involved random telegraph signals. Post hoc analysis showed that residual coding concentrated errors at switches, when receivers were most sensitive. A controlled study reproduced the contrast between rare and frequent switches. Message replay missed an accuracy target, and predicted loss shares at switches failed in some settings. The failure boundary varied with noise level and was not determined by switching probability alone. In a fifth prospective study, we replayed each scheme on a separate sample of natural messages and measured changes in receiver outputs without task labels. On unseen tasks, receiver replay selected the scheme minimizing task loss in 503/503 distinguishable cases with a large predicted gap. With approximately uniform receiver sensitivity, the message formula chose correctly in 70/70 distinguishable cases with a large formula gap. On these tasks the observed decline in formula accuracy outside this group fell short of the registered threshold. Identifying the group itself requires receiver access.
\end{abstract}

\begin{IEEEkeywords}
Event-triggered communication, predictive coding, recurrent neural networks, remote state estimation, scalar quantization, working memory.
\end{IEEEkeywords}
\IEEEpeerreviewmaketitle

\section{Introduction}\label{sh:intro}
\IEEEPARstart{A}{} sender with 48 bits for a twelve-step sequence can send four bits at every step or eight bits at every other step. The second schedule represents each reported value more accurately. At the intervening steps the receiver must use an old value. In the first prospective study below, mean squared task error across 840 network pairs was .148848 with the first schedule and .281061 with the second. At 12 bits the same equal-budget comparison went the other way. One bit at every step gave .417504 and two bits at alternate steps gave .353609. Both comparisons spend exactly the available bits. They illustrate why a practical choice at a relatively generous budget can become uncertain when the budget shrinks.

With enough bits for a sufficiently precise value at every step, the simple schedule avoids stale estimates. At the lower budget the designer has to decide which error to accept. Sending a coarse value can erase a small correction. Skipping an update can hide a change altogether. The comparison above fixes the update times in advance. Allow the sender to decide when to transmit, and even silence can tell the receiver something. Charging for that information reduces the precision available at the next update.

Consider the two ends of this tradeoff. A sender may report a value that stays almost constant until a new draw replaces it. A receiver can then reuse a relatively precise report for many steps. A different sender may make small corrections at nearly every step. If both ends can predict the next report from the last reconstruction, each correction may cost very little to encode. Many signals lie between these cases. Even at the same correlation between adjacent values, the changes may be spread over time or concentrated in a few transitions.

We consider a network split across chips, a device and a server, or an implant and an external processor. The designer can record the traffic at full precision. Comparing every alternative on the downstream task may require labeled data and repeated access to a working receiver. Can a designer choose an encoding from the original traffic, and recognize when the choice deserves a closer check?

For example, the designer of a link between chips may know its capacity and have recorded a sequence of values crossing it. The designer can quantize those values, replay a trigger on the recording and compare reconstructions without touching the second chip. A record of the traffic does not reveal how that chip will respond to a missed change. This separation gives us a prediction problem even when all the encoders are known.

We study a one-way link between trained recurrent modules. We call the full-precision traffic on that link the \emph{natural messages}. The sender may repeat a value or rely on the receiver to remember it. Knowing the input process alone therefore leaves open what the encoder will see. We measure how persistent the messages are and how their changes are distributed. For each budget we predict the reconstruction error of direct quantization, residual coding and sending on change. We report the scheme with the lowest predicted error and its margin over the next choice. These message-based choices require no receiver runs.

The prediction makes a testable assumption. If the encoder preserves the message better on average, the receiver should often do its job better as well. We examined this assumption in five prospectively registered rounds. The first establishes where the ranking reverses as the budget, timing charge and pattern of changes vary. The second shows why a model based on persistence and concentration alone can fail. The third tests a revised rule and a warning for close decisions, separately on new tasks and on fresh networks trained for familiar tasks. The fourth tests the formula and replay on random telegraph signals as switching probability and observation noise vary. The fifth tests receiver replay (B), which uses natural messages and the trained receiver without task labels. It also tests where the message formula remains reliable.

There are two reasons to keep the margin alongside the choice. A wrong recommendation may cost little if the two schemes yield almost the same task error. Conversely, two codes that differ substantially in their average message error can place that error at very different steps. We measure the cost of following a recommendation as well as how often it identifies the winner. These quantities let us distinguish a useful ranking from a detectable but practically small difference.

The clearest failure occurs where the sender has the most predictable stretches of traffic. A rare change can account for little of the average reconstruction error and much of the damage to the estimate. We examine this discrepancy after reporting the registered verdicts. It limits what even an accurate replay of the encoders can tell a designer about task performance.

\section{Related Work and Positioning}\label{sh:related}

\emph{When is an update worth sending?} Periodic and event-based sampling can be compared at equal average sampling rates~\cite{rseAstrom} or with a fixed number of samples over a finite horizon~\cite{rseRabi}. The latter constraint makes waiting costly near the end of a sequence. A limit on samples leaves the precision of each sample open. Once bits are scarce, the choice also depends on how much information a sampling time can carry. In the Wiener-process setting of Guo and Kostina, free observation of arrivals makes a threshold crossing and a sign bit sufficient for optimal causal coding under their average-rate constraint~\cite{rseGuo}. Quantization and delay can change the relation between the number of transmissions and the bit rate required for stabilization~\cite{rseLi}. We compare the same kind of trigger with free timing and with an explicit charge for telling the receiver when to update.

\emph{What should the update contain?} Resolution and freshness compete in remote monitoring~\cite{rseRoth,rseArafa}. Jinan \emph{et al.} compare using the available bits every slot with accumulating bits for a finer update~\cite{jinan}. They encode the error in the decoder's estimate of the latest source sample. With a suitable quantizer, updating every slot is asymptotically optimal in their high-dimensional, long-horizon setting. Our short scalar sequences allow a direct comparison with quantizing the value itself. For residual coding we draw on differential pulse-code modulation~\cite{rseArnstein,rseFarvardin,rseNaraghi}. Farvardin and Modestino propagate a prediction-error density using innovations and previous quantization errors to design a quantizer under an entropy constraint~\cite{rseFarvardin}. We use this dependence to score a specified quantizer over a finite sequence.

\emph{What makes an intermediate case difficult?} A slowly changing process can justify higher resolution even when the extra precision delays the update~\cite{rseArafa}. But a message can also be slow in a different sense. It can remain on a plateau for much of the time and move abruptly when its state changes. Remote estimation of discrete Markov sources makes the cost of missing a state change explicit~\cite{rseKam18,rseKam20}. Relative performance can change with the transition rate~\cite{rseSalim}. Our comparison varies the frequency of holding a value while controlling the source correlation. Training then determines how much of that difference persists at the link.

\emph{What can be learned before deployment?} Correlation and the law of the innovations describe different aspects of a signal~\cite{unserI,unserII}. Send-on-delta sensors use changes since the last report~\cite{miskowicz2006,rseDiaz}, and delta networks exploit temporal sparsity to reduce recurrent computation~\cite{neil2017,rezk2022}. We credit Howe~\cite{rseHowe} with the earlier question of predicting temporal sparsity from level crossings. We formulated our equal-bit question independently. That earlier question motivated two baselines in our first round.

One could also observe the receiver. Recorded input and output trajectories support simulation of linear systems~\cite{mark} and can inform dynamic quantizer design for an unknown plant~\cite{d4q}. In a trained recurrent pair, observing the downstream output would make a fitted response model possible. The message formula omits receiver outputs. Round Five uses them for a separate comparison. This restriction matters when the device that records the messages has no access to the downstream state, labels or output.

Here the source available to the encoder is itself a learned message. Counting its changes may tell us how often a trigger would fire. Choosing a code also requires comparing what each candidate loses under the same budget. We ask how often this comparison on uncompressed traffic predicts the ranking of downstream task errors for an individual trained pair. Appendix~\ref{sec:related} gives the broader context and the connections to work on memory and communication between modules.

This question leaves the recurrent computation fixed. Changing the modules during training, learning a communication policy or varying the resolution of a bottleneck can give a different set of candidate messages~\cite{liu2023,hu2023}. By intervening only on the link, we can compare encoders on identical inputs to the sender and attribute differences in the measured loss to the messages that reach the receiver.

\section{A Scalar Link Under a Common Bit Cap}\label{sh:setting}
\subsection{What the predictor may observe}
A trained pair comprises a recurrent sender and a recurrent receiver. In the prospective studies each module has ten units, both are GRUs or both are LSTMs, and a scalar affine readout connects them. At step $t$ the sender reads the observation and emits $M_t$. The receiver takes this number as its only input and produces a scalar estimate $y_t$. There is no feedback. States start at zero and training is joint, with an uncompressed link. Evaluation keeps the weights fixed. A \emph{natural message} is the value that crossed this link in an uncompressed run. A policy can change the entire subsequent receiver trajectory even if it alters a single message.

For a sequence of length $T=12$, let $\tilde M_t^s$ be the value delivered by scheme $s$, $y_t^s$ the resulting output and $X^*_t$ the target. Define
\begin{align}
 z_t&=(M_t-\mu_t)/\sigma_t,\qquad
 \tilde z_t^s=(\tilde M_t^s-\mu_t)/\sigma_t,\nonumber\\
 D_s&=\frac{1}{T}\sum_{t=1}^T\mathbb{E}[(z_t-\tilde z_t^s)^2],\label{eq:message}\\
 L_s&=\frac{1}{T}\sum_{t=1}^T\mathbb{E}[(X_t^*-y_t^s)^2].\label{eq:task}
\end{align}
The time-specific mean and standard deviation come from uncompressed calibration sequences. Replay M applies the stated coding and reconstruction rules to stored messages and estimates $D_s$. It needs neither the target, the natural output, the hidden state nor the receiver's weights. Its recommendation is the scheme with the smallest estimated $D_s$. The two formulas replace some or all of these estimates with calculations on the natural message distribution. The quantity we want to minimize is $L_s$. Its measurement requires running the receiver and comparing the output with the target.

The distinction between~\eqref{eq:message} and~\eqref{eq:task} matters even when the receiver has a scalar input and a scalar output. In the first average a unit of squared standardized error carries the same weight wherever it occurs. In the second a receiver may attenuate one perturbation and propagate another through its recurrent state. An encoder is judged on the entire output trajectory. The messages alone contain no measurement of this response. Receiver replay measures it on a separate sample.

\subsection{A common budget and what it covers}
Let $B$ be the cap in bits per sequence and $b=B/12$. We use 24, 36 and 48 bits for the three-way comparison. A 12-bit comparison leaves no value bits for a trigger with a flag at every step. Fixed schedules need no flags. All scalar allocations obey the cap on \emph{each} sequence. Rounding down and a limit on payload precision can leave unused bits. The link is noiseless. The parties share the time index, the quantizers, the per-step scales and the selected configuration. Their setup costs are outside $B$.

\emph{Uniform (U).} The sender quantizes $z_t$ at every step using the nearest level of a $b$-bit quantizer $Q_b$ optimized for the standard normal law~\cite{max1960,lloyd1982}. The receiver restores the time-specific scale and mean. It can therefore interpret each update independently of all previous ones.

\emph{Residual (R).} Both ends form the same prediction from the previous reconstruction. They use the pooled lag-one correlation of standardized messages, clipped to $[-.99,.99]$, as coefficient. The initial prediction is zero. The sender quantizes the scaled difference between the actual message and this prediction at every step. The receiver rescales the decoded difference and adds it to its prediction. Thus an error in one reconstruction can affect the next quantizer input. Appendix~\ref{sec:setting} specifies the scales and update equations.

\emph{Sending on change (C).} With $k$ updates of $n$ bits each, the sender compares the candidate reconstruction $\mu_t+\sigma_t Q_n(z_t)$ with the cached value, initially zero. It transmits if the difference in absolute value exceeds a threshold and quota remains. It must also transmit if every remaining slot is needed to spend the quota. On silence the receiver still advances, taking the cached value as input. A threshold determines where to spend the updates. The allocation determines how many updates there are and how precisely each can represent the value.

\begin{table}[!t]
\centering
\caption{Allocations under a sequence cap $B$. The last two rows are the 24-bit fixed-quota contrasts.}\label{tab:menu}
\footnotesize\setlength{\tabcolsep}{4pt}
\begin{tabular}{@{}lrrl@{}}
\toprule
Scheme & Flags & Updates $k$ & Bits per update $n$\\
\midrule
U, R & 0 & 12 & $B/12$\\
\Cf{} (free) & 0 & $1,\ldots,12$ & $\min(8,\lfloor B/k\rfloor)$\\
\Cp{} (paid) & 12 & $1,\ldots,11$ & $\min(8,\lfloor(B-12)/k\rfloor)$\\
$C[6]$ & 0 & 6 & 4\\
$C[3]$ & 12 & 3 & 4\\
\bottomrule
\end{tabular}
\end{table}

Table~\ref{tab:menu} gives the feasible allocations, omitting $n<1$. In \Cf{} the receiver observes silence for free. In \Cp{} a flag costs one bit on every step, including a forced transmission. These conventions can produce different winners on precisely the same traffic. Free timing includes U at $k=12$. At 24 bits, U and R can spend two bits on every step. With free timing, $C[6]$ can instead send six four-bit values. Paid timing consumes twelve flags before any value is sent, so $C[3]$ can afford only three updates at that precision. The two fixed quotas illustrate how timing changes the feasible choices even if the number of bits per value stays fixed. In the budget sweep $C[6]$ uses $B/6$ bits per update. The flag convention prices an explicit timing channel without presuming it is the shortest possible encoding of the schedule.

\section{From Natural Messages to a Choice and a Margin}
\label{sh:predict}

Consider two senders with equally persistent messages. One changes slightly at almost every step. The other repeats a value until a large change arrives. The first gives a residual coder many small corrections to encode. The second lets a trigger reuse a precise value over a long interval. Between these extremes a trigger can spend its last update just before a large change, and a residual quantizer can overload on that change. We first locate the message between these regimes. We then score the feasible codes at the specified budget, keeping uniform quantization in the comparison throughout.

\subsection{How much changes, and how often?}

Record trajectories with the original link at full precision. Standardize separately at each step so that a change in the scale of the sender's output does not by itself determine the ranking. Measure persistence by the lag-one Pearson correlation $\rho$ of adjacent standardized pairs pooled over steps and sequences. This describes the traffic that the encoder will see. Even when the input remains constant, the sender may pass a new value just once and leave the receiver to remember it.

A related persistence measure appears in the first two predictions of Round~1. There we computed a correlation across sequences for each adjacent pair of steps, then averaged the 11 correlations to obtain $\bar\rho$. Pooling and averaging can give different values. \Post{} A fit to earlier data gave the forecast
\begin{equation}
  \widehat{L_U-L_{C[6]}}=.15(\bar\rho-.70).
  \label{sh:drift}
\end{equation}
We fixed this forecast before training the new pairs. It applies to the 24-bit comparison on drifting signals with free timing and a quota of six updates. Applying the same cutoff to a charged trigger would overlook the bits needed to indicate the update times.

For the second coordinate, ask how much of the change is concentrated in occasional large increments. For $0<\rho<1$, pool $\delta_t=z_t-z_{t-1}$, including zero increments, and compute
\begin{equation}
  c_{\rm raw}=\frac{1-\rho}{\rho}
      \left[\frac{\mathbb{E}\delta_t^4}
      {3(\mathbb{E}\delta_t^2)^2}-1\right].
  \label{sh:concentration}
\end{equation}
The expectations here are empirical averages. For negative correlations the sign-adjusted statistic uses $|\rho|$ and $z_t-\operatorname{sgn}(\rho)z_{t-1}$. In a model that mixes Gaussian drift with a transition that either holds or redraws the value, the population statistic equals the mixing probability of the latter transition. Every mixture at fixed $\rho$ has the same autocorrelation at every lag. The fourth moment distinguishes how it accumulates change.

To see what each coordinate contributes, fix the lag-one correlation. In a drift process the next value generally differs from the present value, even when it is nearby. In a hold-or-redraw process it often agrees exactly. In the latter process the long intervals without a change contribute zeros to both increment moments. The occasional redraws contribute disproportionately to the fourth moment. A correlation-only forecast assigns the same persistence to these paths. A forecast using concentration can allow the trigger to use its quota differently on them.

This construction also explains why the measurement belongs at the link. A sender can convert a maintained source value into a brief pulse when the value arrives. The receiver can use its own state for the intervening estimates. An observer who classifies only the source would count a plateau in a place where the encoder actually sees a transient. We therefore estimate both coordinates anew for each trained pair.

On a learned link the raw statistic can fall outside $[0,1]$. We clip it to that interval to obtain the weight $c$ for the model. \Post{} In Round~1 the group means of the measured concentration ranged from .01 to .04 for drifting signals and .96 to 1.00 for holding signals. At the same intermediate source weight of .50 the learned messages averaged .49 for GRUs and .62 for LSTMs. The distinction between a source parameter and a property of a message matters even when both vary in the expected direction.

A simpler comparator counts the fraction of adjacent differences with $|z_t-z_{t-1}|<.1$. It recommends \Cp{} when that fraction reaches .60 and R otherwise. This gives a direct check on how much a detailed prediction adds to recognizing the two extremes. Since this comparator can never recommend U, it can miss the case where sending the value directly at each step is best.

\subsection{Scoring the candidates}

\emph{Replay (M).} Run each candidate encoder on the recorded sequences and reconstruct the value available to the receiver at each step. Average the squared standardized reconstruction errors to estimate $D_s$ for each scheme $s$. Because the sender receives no feedback, its recorded trajectory remains valid under every candidate code. This lets replay follow a particular trajectory through a sequence of holds, a depleted quota or an overloaded residual quantizer. The resulting distortion ranking is a prediction about the task. Checking it requires running the receiver.

The flexible trigger requires a choice within the scheme. For every feasible allocation, choose its threshold by minimizing replay distortion on stream~7. Compare the allocations at their chosen thresholds on stream~1 and report the winning allocation's distortion on stream~8. This separates the reported score from both tuning steps. In Rounds~1 and 2 the task evaluation separately chose the allocation by calibration task loss. Hence these rounds tested which \emph{class} of scheme would win. In Round~3 we deployed the predicted count, bit depth and threshold unchanged.

\emph{Formula v0.1 (F1).} After Round~1 we asked how far we could get using only $\rho$, $c$ and the budget. F1 assigns U its Gaussian quantization distortion. For R it propagates the mean squared error across the possible transitions in the mixture. For \Cp{} it estimates when the update quota will run out if each change of quantization cell uses an update. It then charges for the error from retaining the last value. Appendix~\ref{app:formula01} gives the model, numerical conventions and limits of these approximations.

The mixture makes a particular prediction about what happens between the endpoints. On a hold, the last quantized value can still serve the receiver. On a redraw, that same value can be far from the new one. A trigger that spends an update on a small drift has less quota for a later redraw. For R the corresponding risk is that an unexpectedly large correction reaches the end of a quantizer designed for small innovations. These are different ways in which a short sequence can make the order of the changes important. A single persistence threshold does not represent either cost.

\emph{Version 0.2 (V2).} After Round~2 we kept the same objective and used more of the recorded distribution. V2 scores U by the empirical quantization error on stream~2. It also uses this stream to estimate $\rho$ and pool the innovations $e_t=z_t-\rho z_{t-1}$. For R the coder predicts from the previous reconstruction. An innovation and the previous reconstruction error therefore jointly determine the next quantizer input when the coefficient needs no clipping. V2 tracks the distribution of the error through successive applications of the quantizer. It starts with a Gaussian error, pairs the previous error independently with an innovation, and represents the same innovation law at every step by 400 empirical quantiles. Appendix~\ref{app:formula02} specifies the recursion and the approximation when clipping is active.

The distinction between predicting a residual and encoding a residual is important here. Write $\epsilon_{t-1}=z_{t-1}-\tilde z_{t-1}$ for the previous reconstruction error. When the coefficient is unclipped, the input to the residual quantizer before scaling is
\begin{equation}
 x_t=e_t+\rho\epsilon_{t-1}.
 \label{sh:residual}
\end{equation}
Scoring the natural innovation $e_t$ alone would treat the receiver as though it had seen the exact preceding value. V2 instead uses the distribution of the preceding error to estimate the distribution of $x_t$. The coder still uses the same Gaussian codebook and the same predetermined scale. A large input can therefore carry substantial error into the following update. The recursion estimates this contribution without running the receiver.

Two losses of information remain. A finite set of quantiles can give too little weight to the size of an extreme innovation. Pairing the innovations independently with the reconstruction errors also breaks their dependence along a trajectory. These approximations affect the prediction of R even if all observations of the natural message are accurate. Replay preserves both the observed values and their order.

\Post{} Three analytic approximations for the trigger placed only 47\% to 73\% of their scores within a factor of 1.2 of replay on development data. We retained replay for \Cp{} in V2. Thus persistence and concentration describe the message, while the revised decision uses the empirical errors, innovation distribution and trigger trajectories.

\emph{Putting the scores on a common scale.} With $N$ natural sequences in stream~2, the direct score at rate $b=B/T$ is
\begin{equation}
 F_U(B)=\frac{1}{TN}\sum_{i=1}^{N}\sum_{t=1}^{T}
              [z_{ti}-Q_b(z_{ti})]^2 .
 \label{sh:uniform}
\end{equation}
For R we average the estimated squared reconstruction errors over the same horizon, using the direct distortion at the initial step. For \Cp{} the receiver holds its cache in the original message units. Before scoring, we divide the discrepancy between the cached value and the natural message by the natural standard deviation at that step. A held report can therefore have different standardized errors at different times even though its value never changes.

We search the trigger thresholds in increasing order and use the first minimum for each allocation. When allocations tie, we prefer the one with more updates. The recommendation includes the selected update count, payload precision and threshold. This detail lets us test a configuration exactly as predicted. Without it, a recommendation to send on change would leave a further optimization problem to the designer.

\subsection{Returning a recommendation}

Order the predicted distortions as $F_{(1)}\leq F_{(2)}\leq F_{(3)}$. In V2 break ties in the order U, R, \Cp{}. Choose the scheme attaining the minimum and report
\begin{equation}
 \gamma=F_{(2)}/F_{(1)}-1 .
 \label{sh:margin}
\end{equation}
The margin gives the relative lead over the runner-up. Each predictor has its own margin. In Round~2, F1 abstained for a gap below 5\% or a zero or nonfinite minimum. V2 always returns a choice and flags a close call. \Post{} We selected the 20\% cutoff after examining Round~2 and fixed it before Round~3. Below it, a designer can keep both leading schemes for further evaluation. At or above it, the scores indicate a clear separation in predicted message error. How often this separation survives in task loss is the prospective question.

For V2 and M, the margin compares \emph{message} scores. It is neither a probability of being correct nor a forecast of a percentage saving in task loss. Two pairs with the same winning scheme and the same margin can have very different costs if the recommendation is wrong. We therefore evaluate the fraction of problems on which the rule declares a large lead, the accuracy within that subset and the cost of following the rule on the remaining problems. Reporting the first quantity prevents a method that only makes a few easy decisions from appearing broadly useful.

\section{Prospective Evaluation Protocol}\label{sh:protocol}
\subsection{Two records separate development from evaluation}
Before training each cohort we recorded the design, the proposed comparisons and the criteria for judging them. We time-stamped the files by e-mail and recorded their digests. Appendix~\ref{app:register} distinguishes the original records from later amendments. The records are held in the correspondence. The rounds are successive tests of a developing method. An analysis used to revise a predictor counts as development even if it explains earlier data very well.

The prospective pairs were trained for 3,000 joint updates with batches of 64 sequences. We evaluated the trained modules without adapting them to any compressed link. This separates the effect of a communication rule from any ability to learn around it. Each round used fresh network seeds. The earlier rounds informed the later designs, so the final test on new tasks is especially important for judging transfer.

An implementation can change after a design is recorded. In Round~1 amendments A4 and A5 changed code after training. In Round~2 the ECG deadline changed after the initial condition for omission had been met. In Round~3 we could check the numerical prediction for R against replay before observing compressed task losses. We knew that T5 had failed on the new tasks and made no change to the predictions. Appendices~\ref{app:r1}--\ref{app:r3} give the sequence of checks and the exceptions.

\subsection{Scoring a decision}
The experimental unit is a trained pair. A record indexes a pair and one budget. Multiple records for a pair share weights and natural messages. Table~\ref{tab:streams} separates calibration, prediction and evaluation. The design and revisions were dated by e-mail with file hashes. After training, a second record fixed the natural statistics and predictions before task evaluation on the compressed links. The reported signs, ranking tests and stopping decisions have separate denominators.

A comparison across budgets thus counts opportunities to make a choice for the same trained link. It does not increase the number of independently trained pairs. Similarly, testing new random seeds on a familiar task and testing a new signal family address different questions. We keep these cohorts separate even when they use the same network architectures and budgets.

We reserved stream~0 for uncompressed validation. Streams 1, 2, 7 and 8 provided calibration, message statistics, threshold selection and replay scores, respectively. The schemes shared the same evaluation inputs on stream~9, with 16,384 sequences in 64 paired blocks. This pairing lets us compare task losses on identical realizations of the signal.

A measured winner is distinguishable, or resolved, when the difference between the smallest two task MSEs exceeds twice the standard error of their paired block differences. This rule describes numerical separation on the evaluation sample. It differs from the predicted relative gap, which uses no measured task losses. For a recommendation $\hat s$ the relative cost is $L_{\hat s}/\min_s L_s-1$. We retain the specific sign rules for tests that did not require numerical separation.

For a three-way decision we count a hit when the recommended scheme has the smallest measured task MSE. A predictor can abstain on a record even when its task winner is distinguishable. Conversely, a large predicted margin can occur on a record where the measured losses are too close to resolve. We report which restriction defines each denominator. A direct check of a numerical distortion forecast against message replay needs neither a measured task winner nor a labeled output.

\subsection{Reading the evidence}
We use four labels in the results and give the corresponding test identifiers. \Pass{} identifies a prespecified criterion met and \Fail{} a prespecified criterion not met. Where an earlier plan distinguished an unresolved or untestable claim, we retain that verdict explicitly. \Desc{} identifies a quantity specified for description without a pass threshold. \Post{} identifies an exploratory analysis informed by observed data. A label applies through the reported comparison, including its associated table or figure. We identify locally recorded plans separately from the timestamped rounds. Mathematical identities and conditional proofs do not constitute empirical tests.

We checked scores separately from the original implementation. The compressed-link checks covered 140 pairs in Round~1 and the 768 non-ECG pairs in Round~2. In Round~3 the checks covered all 3,888 records. The checks used separate forward passes and coding routines but reused input generators and, in Round~3, the frozen formula code. Rescoring saved values checks a verdict. Regenerating the transmission also checks the implementation that produced those values.

\section{Five Prospective Tests}\label{sh:results}

\subsection{Round one on the value of skipping an update}
We trained 840 pairs. In the drift tasks, the receiver estimated a continuously varying state or its recent mean. In the hold tasks, a draw remained in force until a replacement arrived. The mixed tasks let us vary how often a value was held while keeping the source correlation fixed at .85. This last comparison separates the pattern of change from the correlation of the input. We express a gain over U as the task MSE of U minus that of the alternative, so positive values favor the alternative.

\Desc{} The distinction between tasks and messages is particularly important in this round. Of the 240 pairs trained on hold tasks, 238 met the near-zero-change definition of a hold-type message. Of the 200 mixed pairs, 79 did so. None of the drifting pairs qualified. We kept all 840 pairs. The registered comparisons below specify when eligibility depended on the messages rather than on the training task.

In the drift comparison the sender observed a noisy autoregressive process. One target was the latest state and the other a moving mean. On the hold tasks, the sender observed each new draw with a flag and otherwise received zeros. The receiver had to report the current value throughout. In the mixed family the sender instead observed the current state at every step. This family gave us a way to ask whether the pattern of changes mattered even at a common input correlation, without using an explicit draw flag.

\Pass{} \emph{P4 and P5.} The budget changed the answer even on the 400 drifting pairs. With free timing and six updates, the trigger beat uniform delivery on 399/400 pairs at 12 bits, 236/400 at 24 bits and 0/400 at both 36 and 48 bits. The win fraction never increased and met the endpoint requirements of at least 80\% and at most 10\%. P5 compared periodic schedules with intervals of $1,2,3,4$ or $6$ steps. For each pair the rule used natural lag correlations and quantization errors to select the interval with the lowest estimated distortion (Appendix~\ref{sec:r1}). Across all 840 pairs it achieved lower mean task MSE than every common interval at 12 and 24 bits and tied delivery at every step at 36 and 48 bits.

These two tests hold different aspects of the link fixed. A trigger can choose where to spend six updates. A periodic rule commits to the interval before it sees the sequence. At high budgets, even selecting the times adaptively failed to make up for skipping half the updates on the drifting tasks. At low budgets the gain in precision was sufficient for even a periodic scheme to improve on sending every step in the opening comparison.

\Pass{} \emph{P1 and P2.} At the intermediate budget of 24 bits, the correlation of the \emph{message} separated wins from losses on the drift tasks. The frozen prediction $.15(\bar\rho-.70)$ for the task MSE of U minus that of $C[6]$ achieved a pooled $R^2$ of .9059 against a minimum of .80. The trigger lost on all 112 pairs below .63 and won on all 176 above .74. The sign rule made no prediction for the 112 pairs in between. \Desc{} Two wins above .74 were within two paired standard errors of zero. P2 used the observed signs.

\Desc{} The separate $R^2$ values were .9342 on the repeated drift settings and .7864 on the transfer settings. The registered criterion applied to their union. P2 required all signs outside the abstention band to be correct for a full pass and allowed up to 2\% exceptions for a partial pass. The mean advantage of $C[6]$ relative to each pair's U loss was only $+0.5764\%$. Predicting how this difference varies across pairs need not imply a large saving averaged across the cohort.

\Pass{} \emph{P6a and P6b.} The flexible trigger with free timing beat U on 167/167 drifting pairs with message correlation at least .75 at 24 bits, exceeding the 90\% requirement. Charging for timing reversed the direction over much of the same range. At each of 24, 36 and 48 bits, \Cp{} lost to U on 354/354 drifting pairs with message correlation below .85, exceeding the required 95\%. \Desc{} At 24 bits all 121 pairs in the overlap changed ranking when the sender had to pay for flags.

The reversal compares a trigger with the same direct code on the same trained pairs. With free timing the sender can wait for a larger change and spend the saved payload bits there. Under paid timing it must budget even for silence. Thus the sign predicted for a free six-update comparison cannot be carried over by simply changing the interpretation of silence.

\Pass{} \emph{P3.} A charged trigger could still win when the value rarely changed. At 24 bits, $C[3]$ beat U on 134/160 hold-type pairs in the two specified settings, above the pooled minimum of 80\%. Wins fell from 80/80 to 54/80 as the replacement probability rose from .06 to .15. \Desc{} At .30 the trigger won on 0/78 hold-type pairs.

\begin{figure}[!t]
\centering\includegraphics[width=.98\columnwidth]{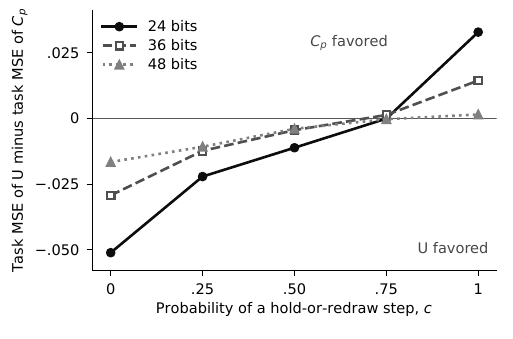}
\caption{At a fixed source correlation of .85, the ranking changes as more steps use the hold-or-redraw transition. Points are the Round~1 P7 group means from the A5 scoring package, Table~\ref{tab:r1mix}. Lines connect the five measured settings.}\label{fig:r1mix}
\end{figure}

\Pass{} \emph{P7a and P7b.} In the mixed tasks, the advantage of \Cp{} over U grew as the process more often used the hold-or-redraw transition (Fig.~\ref{fig:r1mix}). All three series of means were nondecreasing, and the rank correlations of .9567, .9564 and .9448 at 24, 36 and 48 bits had 95\% intervals excluding zero. At 24 and 36 bits the trigger lost on at least 80\% of pairs at the continuous endpoint and won on at least 80\% at the hold endpoint, as required. The continuous and hold endpoint counts meeting these directions were 40/40 and 40/40 at 24 bits, then 40/40 and 38/40 at 36 bits. \Desc{} The interpolated crossings were .751, .695 and .796. Only the 36-bit crossing lay in the anticipated range of .50 to .75.

\Pass{} \emph{P8a and P8b.} Adding R changed the practical choice. At 24 bits R minimized task MSE on 400/400 drifting pairs. In the specified hold-type subset (H1--H4 and M9--M10) \Cp{} beat R on 196/200 pairs. Each criterion required 80\%.

\Pass{} \emph{P9a and P9b.} Replay M identified the best of U, R and \Cp{} on 760/770 distinguishable cases at 24 bits and 769/779 at 36 bits. Both exceeded 85\%. These tests predicted the scheme class. We still used task calibration to select the allocation within \Cp{}. A separate test compared only \Cp{} and U on all 440 hold and mixed pairs at 24 bits. Adding change concentration to correlation raised correct choices from 247 to 394, a gain of 33.41 percentage points against a minimum of 15.

This binary comparison retained 24 indistinguishable cases and used a fixed-threshold proxy for the charged trigger. It establishes the value of concentration for that comparison. Whether the same two coordinates suffice to rank three codes, including residual coding, was left open for the following round.

\Post{} The trigger allocations chosen by message distortion and by calibration task loss agreed on 98.3\%, 96.9\% and 95.5\% of pairs at the three increasing budgets. A test of scheme class and a test of the exact configuration were therefore close in this cohort. They can come apart on different tasks.

\Post{} Much of the accuracy came from identifying the extremes. Choosing \Cp{} for a hold-type message and R otherwise gave 93.1\%, 95.0\% and 85.5\% accuracy on distinguishable cases at 24, 36 and 48 bits. Replay reached 98.7\%, 98.7\% and 99.0\%. The additional reduction in mean task loss was small. At 24 bits, for example, the mean over all pairs fell from .19719 to .19501 (Table~\ref{tab:r1simple}).

\begin{table}[!t]
\caption{Post hoc comparison in round one. Mean task MSE across all 840 pairs. The oracle uses the measured winner for each pair.}\label{tab:r1simple}
\centering\footnotesize
\begin{tabular}{@{}lrrr@{}}
\toprule
Selection & 24 bits & 36 bits & 48 bits\\
\midrule
Two-line rule &.19719&.15767&.14749\\
Replay M &.19501&.15751&.14694\\
Oracle &.19492&.15746&.14692\\
\bottomrule
\end{tabular}
\end{table}

\Fail{} \emph{P10a.} Could we identify pairs requiring an extra receiver measurement? For a separate comparison of U with a fixed six-update trigger with free timing, the order needed to certify the message ranking served as a screening rule. The high-order group included 309 of 840 pairs, within the required 5--60\% range. There were 13 errors, above the minimum of five for testing their concentration. Below order 12 the error count was 3/531, meeting the 2\% ceiling. At order 12 the share of errors was 10/13 (76.9\%), short of the required 80\%. \Pass{} \emph{P10b.} Probing only the high-order group gave 825 correct choices against 826 with exhaustive probing, within the allowed shortfall of 8.4. \Desc{} Without probes M made 827 correct choices. The close agreement with exhaustive probing gave no evidence that probing improved accuracy. Appendices~\ref{sec:origins} and~\ref{sec:r1} give the certificate, probe protocol and full comparisons.

\subsection{Round two tests a rule based on two statistics}
We trained 864 pairs across 18 settings. The five standard tasks tested familiar signals with new seeds. Four further families introduced oversampled equalization, denoising, electrocardiogram (ECG) prediction and sparse innovations. These families vary different aspects of the link. An equalizer can see multiple observations associated with the same symbol. A denoiser can encounter smooth stretches punctuated by an edge. A sparse innovation can change a signal whose successive values were otherwise highly predictable. None of these descriptions specifies how the two recurrent modules will divide the task. We used their observed messages to make the predictions.

The standard tasks were nonlinear channel equalization, NARMA10, Mackey--Glass prediction, FIR5 and Wiener--Hammerstein modeling. In oversampled equalization we lengthened a symbol while retaining the channel. Denoising used windows from the Donoho--Johnstone signals~\cite{r2dj}. The ECG task predicted a waveform sample using disjoint training and evaluation recordings from the MIT-BIH Arrhythmia Database~\cite{r2mit,r2mitpaper,r2phys}. One participant contributed records to both pools, so the split is at recording level. The sparse family held the autoregressive coefficient fixed while varying how often an innovation occurred.

\begin{table}[!t]
\caption{Round two, Q1. F1 accuracy is conditional on a decision and a distinguishable task winner.}
\label{tab:r2pool}
\centering\footnotesize
\setlength{\tabcolsep}{3.4pt}
\begin{tabular}{@{}lrrrr@{}}
\toprule
Family & Records & Distinct & Abstain & Hits/decisions\\
\midrule
Standard &720&664&149&511/515\\
Oversampled &576&549&124&141/425\\
Denoising &576&548&116&303/432\\
ECG &288&231&168&2/63\\
Sparse &432&421&61&285/360\\
\midrule
All &2,592&2,413&618&1,242/1,795\\
\bottomrule
\end{tabular}
\end{table}

\Fail{} \emph{Q1.} F1 had to reach 90\% pooled accuracy and 80\% in each testable family. After abstentions it reached 69.19\% overall (Table~\ref{tab:r2pool}). Four families were testable, above the required minimum of three. F1 abstained on more than half the distinguishable ECG records, so the ECG family criterion was unevaluable. Its 63 decisions counted in the pooled test.

\Fail{} \emph{Q2a and Q2b.} On 1,280 decisions in the four new families, F1 scored 57.1\%, compared with 62.5\% for the hold-type rule and 50.2\% for always choosing R. Q2a required a score at least as high as the better rule, and Q2b required a lead of at least five percentage points. F1 missed both targets. On the same decisions the respective hit counts were 731, 800 and 643. The difference from the stronger rule was $-5.39$ percentage points.

\Fail{} \emph{Q3.} Full replay also fell short. Across all five families, including cases where F1 abstained, M scored 89.8\%, 78.3\% and 86.0\% at 24, 36 and 48 bits. The counts were 747/832, 624/797 and 674/784 against a minimum of 95\% at each budget. \Post{} M chose incorrectly on 368 of the 2,413 distinguishable records across all five families. For these errors, the median excess task MSE relative to the measured minimum was 7.5\% (interquartile range 3--17\%). For F1's 549 errors across the four new families, the median was 21\% (interquartile range 9--76\%). These summaries use different sets of errors and are unpaired.

\Pass{} \emph{Q4, Q5a and Q5b.} On the standard tasks at 24 bits, the charged trigger had 0/240 raw F1 selections and 0/240 strict task wins, both within the 5\% limit. The test counted all pairs, including abstentions. In oversampled equalization, increasing the symbol length through $2,3,4,6$ steps strictly increased median persistence in each architecture. At 36 bits the rank correlation of symbol duration with the advantage of \Cp{} over R reached .657 for GRUs and .780 for LSTMs, both above .5. As the innovation probability fell from .50 through .20 to .05, median concentration rose from one endpoint to the other without an intervening decrease in either architecture. \Pass{} \emph{Q6.} Both fixed-trigger comparisons met the stopping requirements. \Desc{} Q7 had no pass threshold. Appendix~\ref{app:r2} gives the details.

\begin{table*}[t]
\centering
\caption{Round three. Registered decisions for the primary and replication cohorts}
\label{tab:r3tests}
\footnotesize
\setlength{\tabcolsep}{4pt}
\begin{tabular*}{\textwidth}{@{\extracolsep{\fill}}lllr r@{}}
\toprule
 & Quantity & Requirement & New tasks & Replication \\
\midrule
 & Distinct / all & & $1{,}458/1{,}584$ & $2{,}161/2{,}304$ \\
T1 & Large-gap hit rate & $\geq95\%$ pooled & $\mathbf{1{,}038/1{,}101\ (94.3\%)}$ & $1{,}280/1{,}308\ (97.9\%)$ \\
   & Lowest eligible family rate & $\geq90\%$ in each & $\mathbf{55.9\%}$ & $91.4\%$ \\
T2 & Large-gap share & $\geq40\%$ & $75.5\%$ & $60.5\%$ \\
T3a & Mean relative cost on close calls & $\leq10\%$ & $6.5\%$ & $3.8\%$ \\
T3b & Winner among first two on close calls & $\geq90\%$ & $345/357\ (96.6\%)$ & $818/853\ (95.9\%)$ \\
T4 & V2 minus M, hit rate & $\geq-3$ pp & $-1.0$ pp & $-0.6$ pp \\
T5 & R estimate within factor 1.2 of replay & $\geq85\%$ & $\mathbf{1{,}212/1{,}584\ (76.5\%)}$ & $2{,}193/2{,}304\ (95.2\%)$ \\
T6 & V2 minus best simple rule, hit rate & $\geq0$ pp & $+13.4$ pp & $+19.1$ pp \\
\bottomrule
\end{tabular*}
\par\smallskip
\begin{minipage}{.98\textwidth}\footnotesize
\Fail{} Bold entries missed their thresholds. \Pass{} All other tested entries met theirs.
We pool pair--budget records across budgets. T5 uses every record. Other tests use distinguishable records only.
Differences in percentage points (pp) use unrounded rates.
\end{minipage}
\end{table*}

\Desc{} F1 was correct on 99.2\% of its distinguishable decisions on the standard tasks and 133/134 on the sparsest innovation setting. Between these extremes U could win outright, as it did on 93/131 distinguishable cases in oversampled equalization with four-step symbols. The hold-type rule could never choose U.

\Desc{} F1 could in principle choose U but was correct on only 43/109 decisions in that setting. Familiar drift and extreme sparsity therefore gave a misleading picture of how well the model would work between them. Adding direct coding to a menu is useful only if the method can recognize where it wins.

\Post{} We examined the 768 non-ECG pairs to separate two possible causes of a miss. First, did we test the trigger configuration we had scored? The allocations differed on 453 of 2,182 distinguishable records. Replay was correct on 89.6\% with matching allocations and 70.9\% with different allocations. Among 130 cases in which the trigger won but replay chose another scheme, the allocations differed in 97.

\Post{} Across the non-ECG cohort, deploying the trigger allocation that M had evaluated raised replay accuracy from 85.7\% to 89.0\%. The distinguishable set changed from 2,182 to 2,191 records. With matched allocations, replay reached 98.3\% where its predicted gap was at least 20\%, compared with 74.0\% below it. The large-gap group included 1,351 decisions. The corresponding mean excess losses were .30\% at or above the cutoff and 4.11\% below it. Matching the evaluated configuration thus let us ask a second question. Once the encoder is the one we scored, does the size of the predicted lead tell us which choices warrant further checks? We selected the cutoff after inspecting these data. We then fixed it before testing V2 on new networks. This analysis leaves the Q3 verdict unchanged.

\subsection{Round three tests the margin on fresh data}
The revised design removed the configuration mismatch, retained trigger replay and used the recorded innovation distribution to score R. It also required a choice on every record. A pair of separate tests would reveal whether the forecast for R was numerically reliable and whether the overall recommendation was right when its predicted lead was large.

The new tasks included one-step prediction on chaotic systems and denoising of oscillatory autoregressions, processes with non-Gaussian innovations, telegraph signals and piecewise functions. Some changes were modest. Ramp and Cusp changed the test function within an existing windowing protocol. The replication cohort kept the earlier non-ECG settings while changing the seeds, data streams and Mackey--Glass windows. We excluded ECG by design because the earlier independent data audit did not cover those records.

We evaluated V2 on 528 pairs in 11 new settings and, separately, on 768 pairs with new seeds in the 16 familiar non-ECG settings. Prediction and evaluation used the same trigger allocation and threshold throughout. Table~\ref{tab:r3tests} reports both cohorts. T1 required at least 30 distinguishable large-gap records for a family to count and at least three eligible families for a cohort decision. All five new families and all four replication families qualified.

\begin{table}[t]
\centering
\caption{T1 by family. Hits among distinguishable large-gap records}
\label{tab:r3family}
\footnotesize
\setlength{\tabcolsep}{2pt}
\begin{tabular*}{\columnwidth}{@{\extracolsep{\fill}}lrr@{}}
\toprule
Family & Hits / eligible & Rate (\%) \\
\midrule
\multicolumn{3}{@{}l}{\emph{New tasks}} \\
Chaotic systems & 171/171 & 100.0 \\
Second-order autoregression & 251/251 & 100.0 \\
Non-Gaussian innovations & 309/309 & 100.0 \\
Random telegraph & \textbf{80/143} & \textbf{55.9} \\
Piecewise signals & 227/227 & 100.0 \\
\midrule
\multicolumn{3}{@{}l}{\emph{Replication}} \\
Standard tasks & 423/423 & 100.0 \\
Oversampled equalization & 235/257 & 91.4 \\
Donoho--Johnstone signals & 340/344 & 98.8 \\
Sparse innovations & 282/284 & 99.3 \\
\bottomrule
\end{tabular*}
\end{table}

\Fail{} \emph{T1, new tasks.} With a gap of at least 20\%, V2 chose the task winner on 1,038/1,101 distinguishable records. It missed both the pooled and family thresholds. All 63 mistakes occurred on random telegraph signals, where V2 hit on 80/143. Full replay made exactly the same choices on these records.

Table~\ref{tab:r3family} shows why the family requirement matters. The other new families had no large-gap errors. The pooled rate alone gives little indication of how poorly a link carrying a telegraph signal fared. \Post{} Removing G10 after inspecting the results would leave 1,023 hits in 1,027 distinguishable large-gap records. This exclusion was never part of the primary test.

\Fail{} \emph{T5, new tasks.} We knew this verdict before receiving the compressed-link results. The predicted distortion of R lay within a factor of 1.2 of replay on 1,212/1,584 records. \Desc{} With Student's $t$ innovations only 7/144 estimates met this tolerance, yet all 144 choices had large gaps and were correct. The rare-switch telegraph setting G10 showed the opposite pattern. All 144 estimates met the tolerance, yet only 15/74 large-gap choices were correct.

\Pass{} \emph{T2, T3a and T3b.} Large gaps covered most distinguishable records in each cohort. For close calls the mean relative cost stayed below 10\%, and retaining the top two schemes captured the winner in 345/357 new and 818/853 replication cases. \Desc{} The first choice was right on 74.2\% and 76.4\% of close calls, respectively. The median cost was zero in both cohorts, and the 90th percentiles were 11.3\% and 9.6\%. The average conceals a substantial exception. On 41 close calls in G10 the mean cost reached 41.3\%.

\Pass{} \emph{T4 and T6.} V2 scored 89.4\% in each cohort, close to M at 90.3\% and 90.1\%. Its lead over the strongest simple comparator was 13.4 and 19.1 percentage points, respectively. That comparator was F1 forced to choose even when its original rule would abstain. On new tasks the forced F1, always R and hold-type rules scored 76.0\%, 72.3\% and 74.4\%. Their replication rates were 70.3\%, 62.7\% and 69.9\%. Differences use unrounded rates.

The tests answer different questions about transfer. T4 compares the revised scores with the more direct calculation available on the same traffic. T6 asks what the revised scores add over rules a designer could use with less information. Passing these comparisons does not compensate for missing the absolute accuracy target. A method can come close to replay and substantially improve on a simple rule even when every method that ranks message errors encounters the same exceptional family.

\Pass{} \emph{Replication.} In replication, V2 made 1,280/1,308 correct choices at large gaps, and 2,193/2,304 estimates of R met the numerical tolerance. It therefore passed T1 and T5 as well, meeting every criterion on fresh seeds in familiar settings. Both failures on new tasks stand. All 1,296 pairs are now development data.

\subsection{Round four controls switching frequency and noise}\label{sec:r4}
We crossed eight switching probabilities $q$ with three levels of observation noise in 24 random telegraph settings. All 1,152 trained pairs entered scoring. Across three budgets, 2,610 of the 3,456 records had a distinguishable task winner.
The second time stamp fixed the choices of formula v0.2 (V2) and natural-message replay (M) before compressed-link evaluation. Five preregistered predictions yielded seven verdicts because H1 and H3 each had two parts (Table~\ref{tab:r4tests}).

\begin{table}[!ht]
\centering
\caption{Round Four. Registered criteria and results. Each part of H1 and H3 required at least 30 eligible records. H4 required median shares of R $\geq 80\%$ and U $\leq 50\%$ at 36 bits in every eligible setting.}
\label{tab:r4tests}
\footnotesize
\setlength{\tabcolsep}{1.6pt}
\begin{tabular*}{\columnwidth}{@{\extracolsep{\fill}}llrl@{}}
\toprule
Test & Criterion & Observed & Verdict\\
\midrule
H1 G100b & $\leq 50\%$ & 14/74 = 18.9\% & \Pass{}\\
H1 G300b & $\geq 85\%$ & 62/69 = 89.9\% & \Pass{}\\
H2 Spearman & $\leq -0.80$ & $-1.00$ & \Pass{}\\
H3 tilt $\leq 1.1$ & $\geq 95\%$ & 792/883 = 89.7\% & \Fail{}\\
H3 tilt $>2$ & $\leq 50\%$ & 41/411 = 10.0\% & \Pass{}\\
H4 shares & All eligible & 9 of 11 & \Fail{}\\
H5 agreement & $\geq 95\%$ & 2,843/2,851 = 99.7\% & \Pass{}\\
\bottomrule
\end{tabular*}
\end{table}

\emph{Switching frequency.} H1 scored V2 on distinguishable records with a large V2 gap. At noise 0.5, G100b ($q=0.1$) and G300b ($q=0.3$) reproduced the contrast between G10 and G30 on fresh seeds.
Let $h_s$ denote excess task loss per unit of replay distortion as in~\eqref{eq:impact}. For H2 and H4 we took the median of the valid ratios $h_{\mathrm R}/h_{\mathrm U}$ in each setting, pooling budgets and cell types and including unresolved records. H2 tested the rank correlation of this median with $q$ across the eight settings at noise 0.5. The median decreased monotonically with $q$.

\emph{Replay accuracy and loss at switches.} H3 scored M on distinguishable records with a large M gap. Tilt is the ratio of $h_s$ for M's first choice to that for its runner-up. For tilt at or below 1.1, the hit rate was 89.7\%, below the required 95\%. The prediction for tilt above 2 passed.
H4 selected settings with median loss ratio above 2. At 36 bits, the median share of excess task loss incurred at switches had to be at least 80\% for R and at most 50\% for U in every selected setting. G150a and G200a failed this requirement.

\emph{Agreement.} V2 and M agreed on 99.7\% of all records with a large V2 gap (H5), including unresolved cases. When V2 missed, the formula and replay almost always chose the same scheme. The failure was not specific to the formula.

\Desc{} The failure boundary varied with noise level and was not determined by switching probability alone. Appendix~\ref{app:r4} gives the hit rates by setting and documents the auditor's independent recomputation, the source of the Round Four results.

\subsection{Round five tests receiver replay}\label{sec:r5}
\Post{} Telegraph failures led us to develop B and set thresholds after comparing candidates in sample (Appendix~\ref{app:r5}). B comes close to direct measurement. On a separate sample, it minimizes mean squared deviations from receiver outputs under natural messages without using labels. Both replay and evaluation use M's message-based \Cp{} configuration. \emph{Prospective test.} We froze predictions before evaluation on six new tasks and six familiar settings with fresh seeds (576 pairs, Table~\ref{tab:r5main}). \Pass{} On new tasks with distinguishable winners, B achieved 503/503 at large B gaps and V2 achieved 70/70 at large V2 gaps on uniform pairs (sensitivity variance divided by squared mean $\leq 0.5$). \Fail{} Among distinguishable records with a large V2 gap, K4 required the hit rate on uneven pairs to be at least 10 percentage points below that on uniform pairs. It was 92.2\%, only 7.8 points lower. \Desc{} SIN2 supplied 38 of 43 uniform new-task pairs. SPK and DP each contributed one K1 record.

\begin{table}[!t]
\centering
\caption{Round Five. Registered tests. New tasks were primary. All passed except K4 on new tasks (bold).}\label{tab:r5main}
\footnotesize
\setlength{\tabcolsep}{1pt}
\renewcommand{\arraystretch}{1.02}
\begin{tabular*}{\columnwidth}{@{\extracolsep{\fill}}lrrr@{}}
\toprule
Test & New tasks & Replication & Pooled\\
\midrule
Resolved / all & 680/864 & 704/864 & 1,384/1,728\\
K1 B $\geq 95\%$ & 503/503 (100\%) & 380/380 (100\%) & 883/883 (100\%)\\
K2 Share $\geq 50\%$ & 503/680 (74.0\%) & 380/704 (54.0\%) & 883/1,384 (63.8\%)\\
K3 V2 $\geq 95\%$ & 70/70 (100\%) & 162/162 (100\%) & 232/232 (100\%)\\
K4 V2 & \textbf{400/434 (92.2\%)} & 142/212 (67.0\%) & 542/646 (83.9\%)\\
K4 Drop $\geq 10$ & \textbf{7.8} \Fail{} & 33.0 & 16.1\\
K5 B & 678/680 (99.7\%) & 696/704 (98.9\%) & 1,374/1,384 (99.3\%)\\
K5 V2 & 581/680 (85.4\%) & 540/704 (76.7\%) & 1,121/1,384 (81.0\%)\\
K5 Lead $\geq 3$ & 14.3 & 22.2 & 18.3\\
K6 U & 0.9933 & 0.9915 & 0.9926\\
K6 R & 0.9910 & 0.9940 & 0.9924\\
K6 \Cp{} & 0.9976 & 0.9965 & 0.9973\\
\bottomrule
\end{tabular*}\par\vspace{3pt}\noindent
\parbox{\columnwidth}{\footnotesize
Tests K1--K5 use resolved records. Large gaps are at least 0.20. K1 scores B hits at large B gaps and requires at least 90\% hits per setting with 30 or more such records. All five qualifying new settings and all four qualifying replication settings reached 100\%. K2 is the share with large B gaps. K3 and K4 score V2 hits at large V2 gaps on uniform and uneven pairs, respectively. K3 requires 30 eligible uniform records and K4 requires 30 per side. The K4 drop from K3 and the K5 lead of B over V2 on all resolved records are in percentage points. K6 requires each median ratio of mean squared output change to measured excess task loss in $[0.80,1.25]$, using all positive denominators.}
\end{table}

\section{When Does the Prediction Fail?}\label{sh:failure}

The third round separates two possible failures. T5 asks whether the formula estimates a property of an encoder. T1 asks whether a choice made from those estimates survives the receiver's computation. A more faithful model of the encoder can address the first problem. On some signals it leaves the second problem intact.

\Post{} After fixing the predictions and observing the T5 failure, but before receiving the compressed-link results, we examined the residual approximation. Replacing the full innovation sample by 400 quantiles missed rare changes that overloaded the quantizer on heavy-tailed inputs. In other settings the assumption of independence across steps mattered more. The in-sample diagnostics in Appendix~\ref{sec:limits} distinguish these mechanisms. They provide no new prospective test.

\Desc{} At a large V2 gap the telegraph family accounted for all 63 mistakes on new tasks. The split by switching probability was striking. With infrequent switches (G10), V2 was correct on 15/74 records. With more frequent switches (G30), it was correct on 65/69. On the 143 records replay made the same choices as V2. Both predictors chose R in all 59 G10 misses. Of the seven misses at 24 bits, \Cp{} had the lowest task MSE in six and U in one. U had the lowest task MSE in all 39 misses at 36 bits and all 13 at 48 bits. To understand why, we need to know which errors the receiver can absorb.

\subsection{Why the rare-switch task defeats replay}
\Post{} In G10 a binary state switches sign with probability .10 at each transition. A receiver whose output is already close to $+1$ or $-1$ can absorb substantial perturbations without changing its estimate much. Near a switch it has to change the estimate quickly. The two codes place different amounts of error at these steps (Table~\ref{tab:g10}). R predicts from the previous reconstruction. After a long stable run the first residual at a switch can exceed the range the coder handles well. Away from a switch, R represents the nearly constant signal accurately.
\begin{table}[!t]
\centering
\caption{G10 at three bits per step. Post hoc, in-sample medians over eight pairs.}\label{tab:g10}
\footnotesize\setlength{\tabcolsep}{4pt}
\begin{tabular*}{\columnwidth}{@{\extracolsep{\fill}}lrr@{}}
\toprule
Quantity & U & R\\
\midrule
Message MSE on the switch step & .031 & .151\\
Message MSE at least three steps away & .047 & .012\\
Share of excess task loss on switch steps & 20\% & 95\%\\
Task loss per unit message error & .11 & .61\\
Same errors assigned to other sequences & .20 & .26\\
\bottomrule
\end{tabular*}
\end{table}

\Post{} In this subset, reassigning the same errors to different sequences reduced the R-to-U loss ratio from 4.9 to 1.4. Reassignment disrupts alignment with changes in the underlying state. A loss ratio computed within pairs need not equal the ratio of the marginal medians in Table~\ref{tab:g10}. At the higher switching probability .30 in G30 the residual coder operated with a wider range. The concentration of damage seen in G10 was much weaker. A separate linear-response score fitted to natural messages and outputs also selected the measured winner in only 15 of the 74 G10 cases. These comparisons support an explanation based on the timing of error for the pairs examined.

\subsection{An observed boundary and a prospective measurement}
\Desc{} Amendment R1 specified the following descriptive measurement for scheme $s$,
\begin{equation}
 h_s=\frac{L_s^{(9)}-L_{\rm natural}^{(1)}}{D_s^{(8)}} .
 \label{eq:impact}
\end{equation}
Superscripts identify streams. Zero denominators count as missing. The measure compares excess task loss with replay distortion and can be calculated only after the compressed link has been evaluated. Across all 144 G10 records the median $h_{\mathrm R}/h_{\mathrm U}$ was 4.7 (5.27 among the 115 distinguishable records). The respective medians at 24, 36 and 48 bits were 8.0, 5.3 and 2.1. Across the other 26 settings the all-record medians ranged from .81 to 1.37. Appendix~\ref{app:impactdetail} lists the individual settings.

For a replay winner $s$ and runner-up $u$ with positive distortions and positive $h_u$, the two measured losses obey
\begin{equation}
 L_s^{(9)}<L_u^{(9)}
 \quad\Longleftrightarrow\quad
 \frac{h_s}{h_u}<\frac{D_u^{(8)}}{D_s^{(8)}} .
 \label{eq:boundary}
\end{equation}
This follows by canceling the common natural loss. The rightmost ratio equals one plus the replay gap. To win the whole menu the selected scheme must also beat every remaining candidate. The identity explains why unequal sensitivity is tolerable up to a point, and why a large predicted lead can be lost. It is a diagnostic identity that requires observed outcomes.

\Post{} We pooled the 2,334 distinguishable records from both cohorts for which replay M itself gave a gap of at least 20\%. This subset differs from the one identified by V2. Among 93 misses in this in-sample analysis, 62 came from G10 and 22 from oversampled equalization. Table~\ref{tab:impact} shows how often the replay winner actually minimized task loss as its error became more damaging than the runner-up's error.
\begin{table}[!t]
\centering
\caption{Post hoc, in-sample comparison at a replay gap of at least 20\%. Bins refer to the chosen scheme relative to the runner-up.}\label{tab:impact}
\footnotesize\setlength{\tabcolsep}{6pt}
\begin{tabular*}{.93\columnwidth}{@{\extracolsep{\fill}}lrrr@{}}
\toprule
$h_s/h_u$ & Records & Hits & Hit rate\\
\midrule
$\leq1.1$ & 1,913 & 1,905 & 99.6\%\\
$(1.1,1.2]$ & 157 & 152 & 96.8\%\\
$(1.2,1.35]$ & 102 & 94 & 92.2\%\\
$(1.35,1.5]$ & 57 & 44 & 77.2\%\\
$(1.5,2]$ & 53 & 37 & 69.8\%\\
$(2,3]$ & 21 & 9 & 42.9\%\\
$>3$ & 31 & 0 & 0.0\%\\
\bottomrule
\end{tabular*}
\end{table}

\begin{figure}[!ht]
\centering
\setlength{\unitlength}{1pt}
\begin{picture}(239,132)
\footnotesize
\put(30,20){\vector(1,0){201}}
\put(30,20){\vector(0,1){106}}
\put(28,20){\makebox(0,0)[tr]{$0$}}
\put(26,47){\makebox(0,0)[r]{$1$}}
\put(27,47){\line(1,0){6}}
\put(37,125){\makebox(0,0)[l]{Relative damage $h_s/h_u$}}
\put(230,6){\makebox(0,0)[r]{Replay margin $\gamma_M$}}
\linethickness{.9pt}
\put(30,47){\line(3,1){189}}
\put(157,104){\makebox(0,0)[r]{$h_s/h_u=1+\gamma_M$}}
\thinlines
\put(48,86){\makebox(0,0)[l]{$u$ wins on task loss}}
\put(125,42){\makebox(0,0)[l]{$s$ wins on task loss}}
\end{picture}
\caption{Break-even line for the replay winner $s$ against the runner-up $u$ under the conditions of~\eqref{eq:boundary}. Increasing relative damage moves the comparison upward. A larger lead in replay distortion moves it to the right. This diagram shows the identity, with no fitted points.}
\label{sh:tilt}
\end{figure}
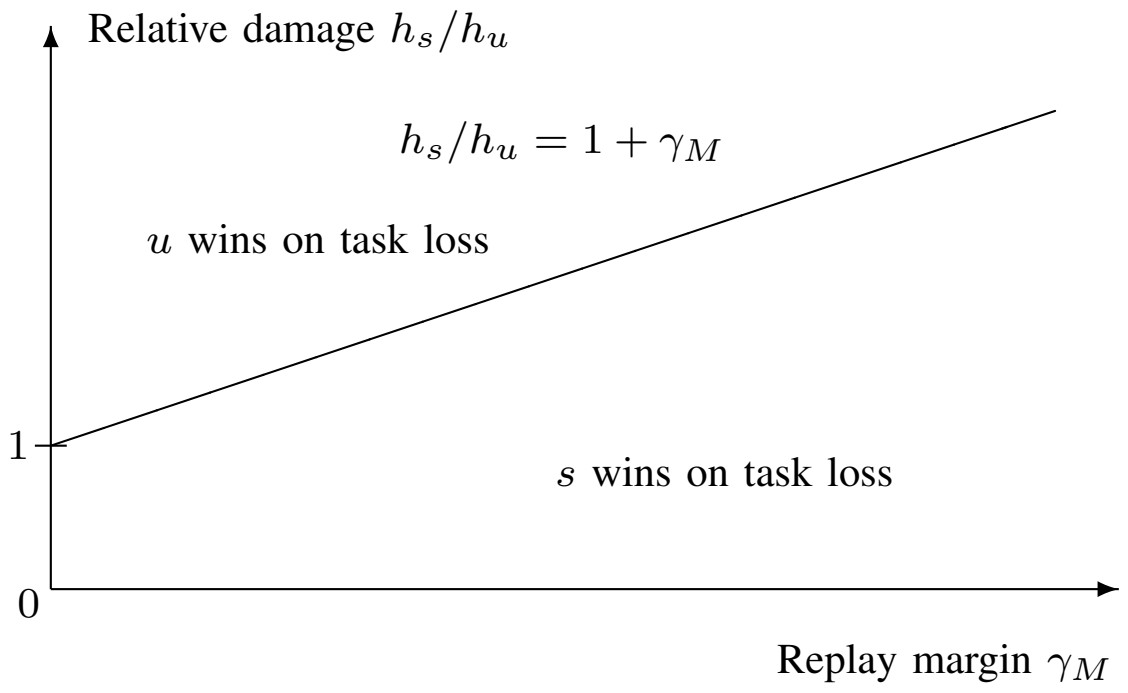

The boundary in Fig.~\ref{sh:tilt} slopes upward. As the lead in message fidelity grows, the chosen code can tolerate a larger disadvantage in task loss per unit distortion. For the same pair of codecs, moving the errors toward sensitive steps can reverse the choice without any decrease in the margin. A vertical cutoff on the margin alone cannot separate these outcomes. The identity gives a way to read a reversal after observing it. It cannot supply the missing vertical coordinate from the traffic alone.

\Post{} In Table~\ref{tab:impact}, replay was correct on 1,905 of 1,913 records in the lowest bin and on none of the 31 in the highest. The 93 misses here concern M on both cohorts. The 63 misses in T1 concern V2 on new tasks. The two margins select different records.

\Post{} Could an extra measurement warn us about an unusually sensitive receiver? A perturbation at a single step gave widely varying output responses in G10. The same heterogeneity appeared in G30, where the ranking was usually right. This check requires receiver runs and does not establish a reliable warning rule. Appendix~\ref{sec:limits} reports the in-sample comparisons on the 1,021 pairs with at least one distinguishable large-gap replay record.

\Post{} Weighting errors by sensitivity illustrates the difficulty. On the 74 G10 records selected by the large V2 margin, the number of correct decisions rose from 15 to 43, but performance deteriorated on several other tasks. This in-sample comparison motivates checking how the damage varies across steps. It leaves the original recommendations and their verdicts unchanged.

\emph{Prospective test.} Section~\ref{sec:r4} reports the registered tests on fresh telegraph pairs. The sensitivity cutoffs were descriptive in Round Four (Appendix~\ref{app:r4}). Round Five tested the unevenness cutoff prospectively (Section~\ref{sec:r5}).

\section{Discussion and Conclusion}\label{sh:discussion}
\subsection{Choosing a code from the traffic already available}
With joint training, designers usually have the receiver whose output determines task loss. We recommend B. If another party controls the receiver or training is incomplete, use V2 or M on representative messages. Distinguish rare replacements from small corrections and compare the codes including timing costs. Report the lead. In close calls prefer the lower score and retain both choices for a receiver check. Even a large lead in message fidelity gives no distribution-free assurance about task loss.

\Pass{} In Round~3 the revised predictor's overall hit rate was within one percentage point of replay on each cohort. Its advantage over the strongest of the three simple alternatives was 13.4 points on new tasks and 19.1 points on fresh seeds of earlier tasks. For close calls, the first two choices captured the winner in 96.6\% and 95.9\% of cases, respectively. The mean costs of following the first choice were 6.5\% and 3.8\%. These averages describe the specified mixtures of tasks and budgets.

\Fail{} The Round Three test on new tasks failed on two criteria. Residual distortion was often underestimated. Separately, accurate replay did not prevent large-gap mistakes in the telegraph family. \Post{} The sharpest exception among the 27 settings was G10. Excluding it leaves a high hit rate on new tasks, but that exclusion was made after observing the mistakes. The other settings varied both in their hit rates and in how often a large gap occurred. The data do not warrant a universal decision threshold or a validated alarm.

\emph{Round Five.} The 0.5 cutoff supports large-gap V2 choices on uniform pairs. Accuracy above it varies by task. B captures the receiver's response to error timing. Messages alone reveal neither group membership nor when V2 will fail.

\subsection{What does a better ranking buy?}
The cost of a wrong choice depends on the difference in task loss between the alternatives. A rule that often picks the wrong winner in near ties can still serve a designer well. Conversely, in the rare-switch setting even some choices flagged as close in message distortion were expensive in task loss. An application that cannot tolerate a missed transition needs evidence about performance on those transitions. The average distortion of the traffic offers only part of that evidence.

The comparison with a simple rule also depends on which alternatives it can select. A distinction between holding and drifting helps when a trigger and a residual code divide most of the wins. In intermediate cases, uniform transmission may preserve changes that the trigger misses and avoid overload in the residual code. Keeping the direct code in the menu makes this possibility testable.

A useful check is to ask which part of a recommendation would change if more measurements were available. If the concern is an innovation distribution with heavy tails, comparing the formula with direct replay on stored traffic tests the relevant approximation. In G10 the replay ranking already agreed with the predictor. Repeating that check would give the same recommendation. Here a measurement that connects the timing of errors to the receiver's estimate addresses the missing information. Round Five used receiver replay to measure that response directly on separate, unlabeled sequences.

For a split implementation, a designer can record representative traces at the proposed cut, specify which timing signals and addresses must cross it, and cost each candidate at the same cap. A link with an explicit validity wire, a link that exposes idle slots, and a packetized link need different accounting. Power and latency also depend on the receiver updates required during silence. Validation on an FPGA board is reserved for a separate study.

The cost of making the decision also matters. Replay requires a sample of trajectories and a run of each candidate encoder. The simpler model reduces the traffic to a few statistics, at a cost in predictive accuracy on the second cohort. V2 retains replay for the trigger and therefore still needs the recorded trajectories. Its agreement with full replay on many decisions is evidence about the rankings. It does not demonstrate a saving in hardware, computation or energy.

\subsection{Scope of the new claims}
The prospective evidence concerns twelve-step, one-way scalar links between trained GRUs or LSTMs on the listed settings. It does not establish that either formula works with long feedback loops, vector messages or an unseen task distribution. A predictor based on natural samples also presupposes relevant calibration traffic. The first two rounds required task calibration for the flexible trigger used in evaluation. The matched-configuration comparison has not been repeated on the first cohort. The remaining exceptions in oversampled equalization still lack a verified explanation. The 1,296 pairs used for Round~3 are development data for subsequent work. Round Four covers only the random telegraph family. Its 1,152 pairs are now development data. Further analyses of these pairs are post hoc and cannot change the registered verdicts. Round Five retained the same 12-step scalar link and 10-unit modules. Its 576 pairs now count as development data. We did not test tuning \Cp{} by receiver replay.

\subsection{Conclusion}
At a common bit budget, we can predict which compression scheme will minimize task loss before deployment, without task labels. With natural messages alone, the formula made reliable large-gap choices on the tested networks with approximately uniform receiver sensitivity. With access to the receiver, we can replay each scheme on natural messages and compare its outputs with the uncompressed outputs. On the previously untested tasks, this procedure chose correctly in every distinguishable case with a large predicted gap.

The earlier studies explain why the rankings can differ. The distortion produced by a candidate encoder is often informative about its effect on a learned computation. It is most informative when the receiver assigns similar costs to the errors made by the competing schemes. In the rare-switch example, a smaller error at most steps could not compensate for a larger error at precisely the steps that changed the estimate. For the random telegraph signals tested here, the failure boundary varied with noise level and was not determined by switching probability alone.

\clearpage
\appendices
\section{Background and Original Research Questions}
\label{sec:intro}
The opening example and the practical question appear in Section~\ref{sh:intro}. The following appendices retain the earlier studies and the detailed accounts of each round. For the permutation experiments see Appendix~\ref{wm}. For the development of the scalar rules see Appendix~\ref{sec:origins}. Appendices~\ref{sec:r1}--\ref{sec:limits} give the full comparisons and diagnostics. The dated record and setting-level results begin in Appendix~\ref{app:register}. The derivations are in Appendices~\ref{app:formula01} and~\ref{app:formula02}.

The two schedules in the opening example both assign the update times in advance.
A third option is to wait until a change warrants an update. A fourth is to send a quantized prediction error at each step. The case for frequent updates depends on the process, the quantizer, and what the decoder knows about silence~\cite{jinan,rseGuo,rseRabi,rseArafa}. Even a precise model of the external signal leaves a difficulty when both ends of the link have learned to compute. The sender may retain a value and repeat it. It may instead transmit a brief update and rely on the receiver to remember it. The signal presented to the encoder and the cost of losing an update can both depend on the trained pair.

\emph{What can we see?} On a permutation task with known answers, message changes predicted which frames mattered better than the task timeline. Exchanging states identified networks vulnerable to coarse quantization, yet adding exchange type to architecture changed none of 530 decisions under one recorded selection rule. We keep that distinction between diagnosing vulnerability and selecting a code throughout.

\emph{What can we predict?} For a scalar channel we first characterize persistence and the concentration of changes. We then use either a model of the message or a direct replay of the candidate encoders to rank their distortions. These message-based predictions precede any receiver run on the candidate messages. With a trained receiver, we can also predict from the change in its outputs on a separate sample of natural messages, without task labels. A large gap means that the predicted errors differ substantially. Its usefulness for predicting task loss is an empirical question.

\emph{Does this improve communication?} We measure both how often the ranking is correct and the cost of following it. A frequent winner may be easy to predict. A different winner may save very little. We therefore compare against fixed choices, a simple classification rule, and, where available, a limited number of measurements on the receiver.

Our contributions are as follows.
\begin{enumerate}
\item We connect the vector experiments in \href{https://arxiv.org/abs/2612.05825v1}{the first version} and their follow-ups to a scalar problem in which the timing charge and the message dynamics can be varied separately. The original event-based hypothesis and the registered transfer prediction S2-P1 were unsupported.
\item We test a persistence rule on 840 new pairs and track its limits. Errors were less concentrated than predicted among pairs selected for measurement (P10a). On 864 further pairs, formula v0.1 missed its accuracy targets and direct replay missed its own target.
\item We freeze a revised predictor, v0.2, and test it separately on new seeds and on new tasks. On new tasks it beat the strongest simple baseline by 13.4 percentage points, yet failed both the large-gap accuracy criterion and the numerical criterion for residual coding. We locate the failures and examine their mechanism in sample.
\item We vary switching probability and observation noise in a controlled study of random telegraph signals. We test five preregistered predictions about the choices of the formula and replay and the task losses at switches. Replay fell short of its accuracy target even in the group with a low ratio of task costs per unit distortion. The predicted shares of loss at switches did not hold in every eligible setting.
\item We test receiver replay (B), which uses natural messages and the trained receiver without task labels. On six new tasks B chose correctly in every distinguishable case with a large B gap. With messages alone, v0.2 met its large-gap target on pairs with approximately uniform receiver sensitivity. On the new tasks, the observed decline in accuracy above the cutoff fell short of the registered threshold.
\end{enumerate}

The original scalar study used stepwise receiver outputs as well as messages. Its exchange tests, schedule comparisons, transfer studies and proofs appear in Appendices~\ref{rse}--\ref{thm}. They explain why our present claim concerns a measured rate of successful choices within specified menus. Even exact passive prediction of output displacement alone need not identify the best policy.

\section{Extended Related Work and Positioning}\label{sec:related}

\subsection{What does the communication budget buy?}

A limit on the number of transmissions leaves their precision unspecified. A bit budget makes time and precision compete. Chakravorty and Mahajan characterized how remote estimation error varies with the cost of transmitting an autoregressive Markov source~\cite{chak2017}. Gao \emph{et al.} jointly designed transmission schedules, encoders and estimators for a memoryless source over a noisy channel, including a hard limit on transmissions~\cite{gao2018remote}. For first-order stochastic systems, {\AA}str{\"o}m and Bernhardsson compared periodic and event-based sampling at equal average sampling rates~\cite{rseAstrom}. Rabi \emph{et al.} imposed a cap over a finite horizon~\cite{rseRabi}. In their Brownian example, a delta sampler can beat a periodic sampler with one sample available and lose with two or more. A trigger that waits too long can leave useful samples unspent. Our fixed-count scalar triggers force transmissions when the number of remaining steps equals the number of unspent updates.

Timing can itself convey information. In the Wiener-process problem of Guo and Kostina, the decoder observes arrival times without charge. A threshold crossing and a single bit indicating the sign of the innovation suffice for optimal causal coding under their average-rate constraint~\cite{rseGuo}. Khojasteh \emph{et al.} studied how delay limits the value of timing information for stabilization~\cite{rseKhojasteh}. Cuvelier \emph{et al.} derived rate bounds for event-based tracking of continuous-time Gauss--Markov processes~\cite{rseCuvelier}. Li \emph{et al.} showed why fewer transmissions need not imply a lower stabilizing bit rate once quantization and delay enter the analysis~\cite{rseLi}. In our free-timing comparison a silent step is recognizable at no cost. In the paid comparison the receiver learns the same fact through a flag. The flag is one implementable convention. It need not be the shortest description of a schedule.

\subsection{Resolution, freshness and predictive coding}

Bao \emph{et al.} used a high-rate approximation to allocate bits across time in quantized feedback systems~\cite{bao}. Stavrou \emph{et al.} developed a finite-horizon allocation algorithm for a sequential coding bound~\cite{stav}. The cost of waiting depends on how quickly a sample loses its value. Roth \emph{et al.} studied resolution and freshness for Gauss--Markov monitoring~\cite{rseRoth}. In the Ornstein--Uhlenbeck examples of Arafa \emph{et al.}, slower variation justified more quantization bits per sample despite the additional delay~\cite{rseArafa}. For Brownian monitoring see also Hu \emph{et al.}~\cite{rseHu}. A crossover in a scalar distortion model belongs to this established class of tradeoffs. Our question is whether a crossover computed from an internal message predicts the ranking of task losses for an individual trained pair.

What the encoder sends matters even at a fixed rate. Jinan \emph{et al.} compared spending the available bits every slot with pooling several slots' bits for a finer update~\cite{jinan}. They encode the error in the decoder's estimate of the latest source sample. With a suitable quantizer, updating every slot is asymptotically optimal in their high-dimensional, long-horizon setting. An additive component of quantization error can favor slower updates. Nourian \emph{et al.} considered a sensor choosing between a local estimate and a local innovation under packet loss and imperfect acknowledgments~\cite{rseNourian}. On our short scalar links, the recurrent modules have already learned what to send and how to use it. We compare direct and residual quantization of that same message while keeping the modules fixed.

Classical references on predictive quantization and differential pulse-code modulation (DPCM) include~\cite{rseArnstein,rseFarvardin,rseNaraghi}. In particular, Farvardin and Modestino~\cite[eqs.~(19)--(20)]{rseFarvardin} propagate a prediction-error density using the innovation law and the preceding quantization error. They use the distribution in designing a quantizer under an output-entropy constraint. We use the same feedback identity to score a specified residual code over twelve steps. The innovation law is approximated from natural traces, and the resulting distortion competes with the scores of two other codes. We then test whether the code with the smallest predicted distortion also gives the smallest task loss.

\subsection{From plateaus to continuous variation}

Remote estimation of discrete Markov sources provides a useful comparison~\cite{rseKam18,rseKam20}. Under a sampling-cost constraint, Salimnejad \emph{et al.} found a change in the relative performance of semantics-aware and randomized stationary sampling as the source sped up~\cite{rseSalim}. For a smooth process plus an independent jump process, Dalmao and Mordecki distinguish continuous crossings from crossings caused by jumps~\cite{rseDalmao}. These distinctions matter for a finite budget. Two traces with similar adjacent correlation may spend most of their variation on different numbers of steps. That changes how many updates a trigger must buy.

The sparse-innovation tasks draw on the separation of correlation structure and innovation law in the continuous- and discrete-domain formulations of Unser \emph{et al.}~\cite{unserI,unserII}. We vary the excitation of a discrete recursion and measure the resulting messages after training. Even when the source law is given, the persistence of the learned message remains an empirical quantity.

\subsection{Sending on change in networks}

A send-on-delta sensor reports a new value when the signal moves sufficiently far from the last report~\cite{miskowicz2006}. Diaz-Cacho \emph{et al.} adapted a threshold to a target mean transmission rate~\cite{rseDiaz}. In a delta network a trigger acts on individual activations. Neil \emph{et al.} exploited temporal sparsity to reduce recurrent computation on speech tasks~\cite{neil2017}. Subsequent work implemented the updates in FPGA accelerators~\cite{gao2018,gao2020} and extended temporal sparsity to backpropagation~\cite{chen2024}. Related approaches quantize changes between layers~\cite{oconnor2017}, use threshold events in recurrent units~\cite{subramoney2023} and propagate changes through video models~\cite{dutson2022}. Rezk \emph{et al.} combined post-training quantization with elimination of repeated operations in four recurrent architectures~\cite{rezk2022}. Brehove \emph{et al.} varied thresholds in sigma--delta networks on Loihi~2 to trade accuracy against synaptic operations~\cite{rseBrehove}.

We credit Howe~\cite{rseHowe} with posing the question of predicting temporal sparsity from level crossings before us. We formulated our equal-bit question independently before learning of that preprint. In Round~1 we implemented two baselines motivated by this question. On stored natural traces we found the threshold corresponding to a target event count. We used the threshold first as a predictor of the trigger's advantage and then as the operating threshold itself. Choosing a communication scheme requires two further steps. We must price the transmitted values and timing, then determine whether the resulting errors matter to the receiver.

The cost of locating an event is especially visible for vectors. In digital wireless split computing, Wu \emph{et al.} charged both spike addresses and payloads, so a larger payload could force the transmitter to drop spikes~\cite{rseWu}. In our permutation task Stage~B sends a whole vector when any quantized element differs sufficiently from the receiver's copy. Stage~C sends only the elements crossing the threshold and charges for their locations.

\subsection{Memory and communication between modules}

Recurrent independent mechanisms use attention to restrict communication among groups of recurrent units~\cite{goyal2021}. Adaptive discrete bottlenecks vary the resolution of messages between modules~\cite{liu2023}. A learned trigger can limit communication between agents under a bandwidth constraint~\cite{hu2023}. Quantization can also affect memory within a module. Erbas \emph{et al.} found that low-precision storage suppressed small recurrent updates in a GRU estimator~\cite{erbas2026}. STEPQuant uses the persistence and spatial distribution of errors to quantize delta-rule recurrent states~\cite{step}. We modify the message crossing the link and retain full-precision internal states on both sides.

Feedback can extend the memory of circuits with rapidly fading responses~\cite{rseMaass}. Fixed and slow points help characterize the dynamics of trained recurrent networks~\cite{rseSussillo}. In trained memory models, nearly persistent and sequential responses can occupy a continuum whose position depends on circuit and task conditions~\cite{rseOrhan}. Masse \emph{et al.} linked the amount of persistent activity to the manipulation required during a delay~\cite{rseMasse}. We distinguish the persistence of an observed message from the location of the memory supporting behavior. A receiver may retain a brief update long after it disappears from the link. Conversely, a sender can repeat a value that the receiver does little to retain.

\subsection{Communication, intervention and prediction}

In macaque visual cortex, a low-dimensional subspace of V1 activity predicted fluctuations in V2~\cite{semedo2019}. Kleinman \emph{et al.} studied how a multi-area recurrent model preferentially propagates choice information~\cite{kleinman2025}. Interchange interventions probe a representation by substituting values from another input~\cite{geiger2021}. Interventional state-space models address the related problem of predicting neural responses to new perturbations~\cite{nejat2025}. Our whole-state exchanges measure how strongly a receiver's later outputs depend on earlier messages. All interventions here are computational.

Markovsky and Rapisarda simulated linear systems from recorded input--output trajectories~\cite{mark}. Fujimoto and Minami used input--output data to design a dynamic quantizer for an unknown plant~\cite{d4q}. In the original scalar study we forecast responses to a common link intervention using natural messages and outputs. We hold each receiver's fitted contemporaneous gains fixed to test the contribution of delayed responses, and distinguish output displacement from task loss. The message-based selectors V2 and M rank codes from natural messages alone. Receiver replay (B) also uses the trained receiver.

We are not aware of an earlier study that compares change-triggered and uniform delivery at equal bit budgets between trained recurrent modules, derives a persistence boundary from the messages and tests it pair by pair, and relates the choice to both the endpoint carrying memory and the persistence or decay of that memory. Each link in this account can fail separately. An exchange can reveal dependence without improving a policy choice, and an accurate distortion forecast can still misrank task losses.

\section{Coding Details and Stream Assignments}\label{sec:setting}
Section~\ref{sh:setting} defines the signal, distortions, bit cap and update menu. We give additional conventions here.

We distinguish three other sources of information. A fitted linear response G also uses natural outputs. An exchange replaces a state with one from another sequence. A probe supplies the receiver with a modified input and measures a response or a loss. Only the first of these uses exclusively unperturbed runs, and even that procedure requires more than messages alone. The permutation task in Appendix~\ref{wm} has additional inputs and a vector message. We introduce its separate notation there.

\emph{Uniform (U).} Send $Q_b(z_t)$ at every step. Here $Q_b$ is nearest-neighbor quantization with $2^b$ levels optimized for a standard normal law~\cite{max1960,lloyd1982}. The receiver converts the level back to the original scale. A fixed interval $F[m]$ instead sends $mb$ bits at steps $1,1+m,\ldots$ and holds the last delivered value in between. The interval sweep uses a uniform midpoint quantizer on $[-4,4]$ for precision above eight bits, with overload assigned to an end bin.

\emph{Residual (R).} Both ends keep the same previous reconstruction. With $a$ the pooled lag-one correlation of standardized messages clipped to $[-.99,.99]$, let $p_1=0$, $v_1=1$ and, for $t>1$,
\begin{align}
 p_t&=a\tilde z_{t-1},\qquad
 v_t=1-a^2+a^2 G_b v_{t-1},\nonumber\\[-2pt]
 \tilde z_t&=p_t+\sqrt{v_t}\,Q_b((z_t-p_t)/\sqrt{v_t}).\label{eq:actualR}
\end{align}
Here $G_b$ is the distortion of $Q_b$ on a unit Gaussian. The reconstruction equation also applies at the first step. The recurrence specifies the coder's scale. Whether it predicts the true distortion is a separate question. Round~1 also evaluates a first-difference code D2. The earlier scalar study in Appendix~\ref{rse} uses a time-dependent coefficient for its own predictive-coding sensitivity check.

\emph{Sending on change.} A configuration provides $k$ updates of $n$ bits. At a given step let $q_t=\mu_t+\sigma_t Q_n(z_t)$ and let $h$ be the receiver's cached value, initially zero. With quota left, transmit if $|q_t-h|>\theta$ or if all remaining slots are needed to spend the quota. On receipt set $h=q_t$. On silence keep $h$ unchanged. In either case the receiver advances using the current $h$. For a given allocation, we minimize standardized message error on the threshold stream over
\begin{equation}
 \theta_j=\frac{j}{4}\left(T^{-1}\sum_{t=1}^T\sigma_t^2\right)^{1/2},
 \qquad j=0,\ldots,12 .
\end{equation}
Ties favor the smaller threshold. For the flexible trigger compare allocations at their respective thresholds, favoring more updates in a tie.

In Table~\ref{tab:menu} we omit allocations with $n<1$. Free timing makes silence observable without a separate bit. Paid timing charges a flag on every step, even a forced step. The free menu contains U at $k=12$. In the budget sweep $C[6]$ uses $B/6$ bits per transmission. Fixed rules C6fix and C3fix use the last two allocations in the table with threshold .60 on the \emph{standardized} trajectory and a zero initial cache. The threshold and the units of that cache distinguish them from the tuned rules.

\subsection{From a prediction to a measured choice}
\begin{table}[!t]
\centering
\caption{Data streams for the prospective scalar studies. Counts are sequences per trained pair.}\label{tab:streams}
\footnotesize\setlength{\tabcolsep}{4pt}
\begin{tabular}{@{}lrl@{}}
\toprule
Stream & Count & Purpose\\
\midrule
0 & 8,192 & Uncompressed validation\\
1 & 8,192 & Scales, allocation and natural loss\\
2 & 16,384 & Message statistics and response fits\\
7 & 4,096 & Threshold for each allocation\\
8 & 8,192 & Report replay scores\\
9 & 16,384 & Evaluate task losses in 64 paired blocks\\
91201 & 1,024 & Sequential probes, rounds 1 and 2\\
91202 & 8,192 & Reference for stopping, rounds 1 and 2\\
\bottomrule
\end{tabular}
\end{table}

For M the allocation minimizes message distortion on stream~1. In the first two rounds the actual flexible trigger used task loss on stream~1 to choose its allocation after prediction. A successful recommendation then identifies the \emph{class} of scheme. It does not eliminate receiver calibration. In the third round the primary evaluation instead deploys the predicted configuration unchanged. We report the task-calibrated alternative separately.

\section{The Permutation Experiments}\label{wm}
We begin with the working-memory experiments that motivated the choice of codes. The first study (ST1) tested a schedule tied to task events. The second (ST2) compared schemes at equal bit budgets. We present the main ST2 comparison before returning to the earlier hypothesis. In this section C4 and C8 specify bits per element, whereas $C[k]$ on the scalar link specifies a number of updates.
\subsection{Task and networks}

\subsubsection{Task}
The networks and the task are those of \cite{yang2026}. Each trial presents a permutation of seven items, a context, and an instruction cue. The context sets the operation that the cue calls for, and a final query asks for one element of the resulting permutation. A trial has 37 or 47 frames, depending on a delay of 0 or 10 frames. Because the task is built on permutations, the correct answer is computable exactly for every trial. Accuracy is measured on a held-out pool of 882 permutations with 14 queries, three contexts, three cues and both delays, 222{,}264 trials per model.

\subsubsection{Networks}
Each network has two recurrent modules, written T and I as in \cite{yang2026}. Module T receives the context, cue, phase and query inputs. Module I receives the items, the phase and T's output in the same frame. A readout receives the final outputs of both modules. The \TtoI{} message $m(t)$ is T's output at frame $t$, a vector of dimension $D$ equal to the width of T. For an LSTM it is the hidden state. For this link we call T the \emph{sender} and I the \emph{receiver}. In \cite{yang2026} and in the frozen files T is called the control module and I the memory module. We avoid those names here because which module the answer depends on differs between networks. In the networks with feedback, I also sends a signal to T. That direction is not studied here.

\subsubsection{Types}
In \cite{yang2026} the state of one module is exchanged between two trials that differ only in context, and the network's answer is compared with the answer prescribed for each trial. A model is \emph{receiver-dependent} when its answer follows the state of I and \emph{sender-dependent} when it follows the state of T, under the fixed criterion of that paper, where the two are called I-type and T-type. Other qualified models are called \emph{mixed}. Types were assigned before this study and were not recomputed.

\subsubsection{Evaluation models}
The 530 qualified Stage B models came from two earlier cohorts and comprised 64 LSTMs with feedback from I to T (FBK-LSTM, widths 80/80), 98 LSTMs (128/80) and 368 GRUs (40/80 and 53/107). Of these, 253 are receiver-dependent, 161 sender-dependent and 116 mixed. No model was retrained. Stage B thresholds and ranges came from separate tuning models. The follow-ups specify their own calibration rules.

\subsection{Equal-Bit Policies for Vector Messages}

In every scheme the receiver keeps the last value it received, initially zero, and uses it on frames in which nothing is sent.

\subsubsection{Reference and budget}
In Stage B the reference sends $m(t)$ on every frame in 32-bit floating point. Its payload per trial, $B_0 = 32\,D\,L$ bits for $L$ frames, defines the reference budget. A cap of $1/16$ allows $B_0/16$ payload bits per trial.

\subsubsection{Uniform precision}
Every frame is sent after a fixed-point quantizer $Q_b$ with $b$ bits per element. The number of integer bits is fixed in advance from a range table measured on the tuning models. Uniform 2 bits spends exactly $1/16$ of $B_0$ and uniform 4 bits $1/8$.

\subsubsection{Combined condition}
The combined condition C$b$ sends the whole quantized message when
\begin{equation}
\max_i \bigl| Q_b(m(t))_i - h_i \bigr| > \theta ,
\label{eq:rule}
\end{equation}
where $h$ is the receiver's copy. No frame is sent unconditionally. Thresholds are $\theta_j = 2^{(8-j)/8}$ for a set of even $j$ fixed per architecture and type by a rule applied to the tuning models. Each threshold gives one point (payload, accuracy) per model. The accuracy at a budget is read from the upper envelope of a model's points, interpolated linearly in $\log_2$ of the payload, without extrapolation. Points at which a threshold sends nothing are not part of the envelope: they coincide with never sending and have no position on a logarithmic axis. A model \emph{reaches} a budget only if some threshold that sends at least one frame costs no more than the budget. Otherwise it \emph{does not reach} the budget and is left out of paired comparisons. Such models are counted and reported.

\subsubsection{Fixed-time control}
Two conditions send 4-bit messages at times fixed in advance on either even or odd frames. Their payloads lie just above and just below $1/16$ of $B_0$, and the accuracy at the budget is interpolated between them in $\log_2$ of the payload.

\subsubsection{Accounting}
Stage B counts only payload bits in the primary analysis. One sensitivity analysis adds a flag bit for each decision that depends on the data. A second also adds padding to the next whole byte. Fixed schedules need no flags.

\subsubsection{An asymmetry stated in advance}
The combined side is the best of several threshold points per model, while each comparator has one or two points. This favors the combined condition and was written into the registration. Appendix~\ref{sec:preset} repeats the comparison without it.

\subsection{Registration of the Working-Memory Study}

The first author stated or adopted the directional predictions before their respective tests. University e-mail records fix the dates in Table~\ref{tab:stamps}. For Stage B they include the predictions, threshold tables, code manifest and analysis script hash. The cluster required the stamped file. The two additional cost conventions and a two-sided sign test for the fixed-time control were planned there, and their analysis code was hashed before opening the results. We use the original verdicts \emph{holds}, \emph{fails}, \emph{unresolved} and \emph{untestable} for this stage. Later plans could use earlier results. We distinguish these decisions below. The model is the statistical unit. Shared training data or initial weights within cohorts limit independence. The first scalar estimation studies used separate local records. The subsequent prospective tests used the dated records in Appendix~\ref{app:register}.

\begin{table}[t]
\caption{Working-memory records in 2026, Pacific standard time}
\label{tab:stamps}
\begin{rsetablebody}[.98\columnwidth]
\begin{tabular*}{\linewidth}{@{\extracolsep{\fill}}lll@{}}
\toprule
Record & Plan & Outcome \\
\midrule
First experiment & Nov 27 13:04 & Nov 28 06:58 \\
Stage B & Nov 30 13:22 & Dec 3 01:42 \\
Preset rule after B & Dec 3 04:15 & --- \\
Stage C & Dec 3 07:48 & Dec 3 14:37 \\
Stage CG & Dec 3 21:07 & Dec 4 01:02 \\
Second task (S2) & Dec 4 17:11 & Dec 5 04:46 \\
\bottomrule
\end{tabular*}
\rsetabnote{CG completed at 00:46 on Dec 4, before the decision at 01:02. The S2 plan preceded range calibration. The final plan included the range hash at 02:14 on Dec 5. Completion was recorded at 04:38 before the analysis.}
\end{rsetablebody}
\end{table}

\subsection{Stage B of ST2}\label{sec:wmresults}

All 530 models completed every Stage B condition without a numerical stop or exclusion. Unless noted, the Stage B results use the main task, the \TtoI{} message, both delays pooled, and the payload-only accounting. Differences are in percentage points (pp).

\subsubsection{Equal bits: sending on change against uniform precision}

\begin{figure}[t]
\centering
\includegraphics[width=\columnwidth]{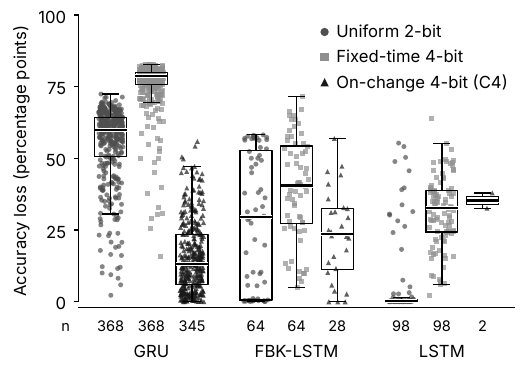}
\caption{Loss of accuracy against sending every frame at full precision, at $1/16$ of the payload. Each point is one model. Boxes show the median and quartiles, and whiskers the most extreme points within 1.5 interquartile ranges. Only models in which a scheme reaches the budget are shown. The count $n$ is given under each box. The on-change scheme (C4) does not reach the budget in 23 GRU, 36 FBK-LSTM and 96 LSTM models.}
\label{fig:schemes}
\end{figure}

\Pass{} \emph{Prediction P-B1. At $1/16$ of the bits, C4 is more accurate than uniform 2 bits.} It holds (Fig.~\ref{fig:schemes}). Both sides reached the budget in 375 models. C4 was more accurate in 372 and less accurate in 3 (one-sided sign test, $p = 1.1\times10^{-106}$), with a median difference of $+40.53$\pp. The counts were 345 of 345 for GRUs (median $+41.79$\pp), 26 of 28 for FBK-LSTMs (median $+7.40$\pp) and 1 of 2 for LSTMs. With flags counted, C4 was better in 367 of 371 models. With flags and padding, in 128 of 132, because under that accounting 256 GRU models no longer reach the budget on the uniform side.

\Fail{} \emph{Prediction P-B2.} \emph{At $1/8$ of the bits, C8 is not more accurate than uniform 4 bits.} The original verdict was \emph{unresolved}, which is distinct from a directional failure. In 349 models C8 was better in 195, worse in 150 and tied in 4, with a median of $+0.43$\pp. The median is not at or below zero, as required for the prediction to hold, and the share is below the two thirds required for it to fail. The two cohorts point in opposite directions. In FBK-LSTM, C8 was better in 1 model and worse in 20 (median $-20.56$\pp). In GRU it was better in 194 and worse in 129 (median $+1.10$\pp). The pooled figure is dominated by the number of GRU models.

\subsubsection{Is the gain only due to keeping 4 bits?}

\Desc{} No direction was predicted for this comparison. A reading rule was fixed in advance. Table~\ref{tab:f4} gives the result. Pooled over models, C4 was more accurate than fixed-time 4-bit sending in 368 of the 375 models in which both reached the budget and less accurate in 7 (two-sided sign test, $p = 5.2\times10^{-99}$), with a median difference of $+63.23$\pp. Against sending everything, the median loss was 13.61\pp{} for C4, over the 375 models in which it reaches the budget, and 76.47\pp{} for the fixed-time control, over all 530 models. Counting flags and padding leaves 364 wins and 7 losses.

The reading rule allows the statement that triggering on change adds to keeping 4 bits when C4 is better in at least two thirds of models with $p<0.05$. Before the results were opened we fixed the denominator as all models of a group, including those that do not reach the budget. On that reading the statement is allowed for the pooled models (69.4\%) and for GRU (93.8\%). For FBK-LSTM the two denominators disagree (34.4\% of all models, 78.6\% of comparable models), and by the stricter reading the two schemes are not distinguished at this budget. For LSTM the comparison could not be made.

\begin{table}[t]
\caption{C4 against fixed-time 4-bit sending at $1/16$ of the bits}
\label{tab:f4}
\centering
\begin{tabular}{@{}lrrrrr@{}}
\toprule
Group & Models & Both & C4 & C4 & Median \\
 & & reach & better & worse & (pp) \\
\midrule
All & 530 & 375 & 368 & 7 & $+63.23$ \\
GRU & 368 & 345 & 345 & 0 & $+64.03$ \\
FBK-LSTM & 64 & 28 & 22 & 6 & $+13.52$ \\
LSTM & 98 & 2 & 1 & 1 & $+14.91$ \\
\bottomrule
\end{tabular}
\end{table}

\subsubsection{Exchange type and the loss under uniform two-bit transmission}

\begin{figure}[t]
\centering
\includegraphics[width=\columnwidth]{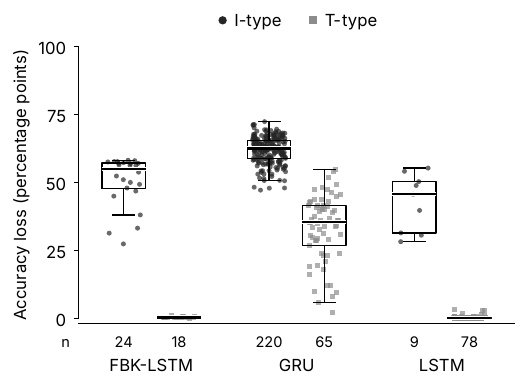}
\caption{Loss of accuracy under uniform 2 bits, by type. I-type denotes receiver-dependent and T-type sender-dependent networks, the names used in \cite{yang2026}. Each point is one model. The boxes follow Fig.~\ref{fig:schemes}. Mixed models are not shown.}
\label{fig:types}
\end{figure}

\Pass{} \emph{Prediction P-B3. Under uniform 2 bits, receiver-dependent models lose more accuracy than sender-dependent models of the same architecture.} It holds in all three architectures (Table~\ref{tab:ivt}, Fig.~\ref{fig:types}). In each, none of 100{,}000 random relabelings gave a difference of medians as large as the observed one ($p<10^{-5}$, below 0.05 after Holm correction~\cite{holm1979}). In FBK-LSTM and LSTM the sender-dependent models lost less than half a percentage point at the median, while the receiver-dependent models lost about half of their accuracy.

\begin{table}[t]
\caption{Median loss of accuracy under uniform 2 bits (pp)}
\label{tab:ivt}
\centering
\begin{tabular}{@{}lrrrr@{}}
\toprule
Architecture & Receiver-dep. & $n$ & Sender-dep. & $n$ \\
\midrule
FBK-LSTM & 55.05 & 24 & 0.31 & 18 \\
GRU & 62.60 & 220 & 35.40 & 65 \\
LSTM & 45.69 & 9 & 0.18 & 78 \\
\bottomrule
\end{tabular}
\end{table}

\subsubsection{What predicts which frames must be sent}

\Pass{} A frame is \emph{necessary} when holding the previous message on that frame alone changes the answer. \emph{Prediction P-B7a. Within models, the change of the message predicts necessity better than membership of a task event.} It holds. The gain in held-out area under the ROC curve of change alone over event membership alone, with its 95\% bootstrap interval~\cite{efron1979}, was 0.280 [0.272, 0.288] in GRU, 0.124 [0.100, 0.151] in LSTM and 0.174 [0.130, 0.213] in FBK-LSTM.

\Pass{} \emph{Prediction P-B7b. No sending scheme tailored to the type matches the plain threshold scheme at equal accuracy.} It holds. In no architecture did a type-specific scheme need no more frames than the threshold scheme in at least two thirds of models with $p<0.05$.

\subsubsection{Models that do not reach the budget}

\Desc{} C4 did not reach $1/16$ of the bits in 155 of the 530 models. They are concentrated in sender-dependent LSTMs (77 of 78) and sender-dependent FBK-LSTMs (15 of 18). The registration anticipated this where uniform 2 bits already loses little, and specified that it be reported as the combined condition not applying there, neither as a win nor as a loss. C8 did not reach $1/8$ in 181 models.

\Post{} An analysis made after the verdicts, and therefore exploratory, shows why. No frame is sent unconditionally and the receiver starts from zero, so with bounded messages rule~\eqref{eq:rule} never fires for $\theta \ge 1$: all 739 points with $\theta\ge1$ sent nothing, and all 3{,}575 points with $0<\theta<1$ sent something. The largest registered threshold below one was 0.84. At that threshold sender-dependent LSTMs still sent a median of 79\% of frames, with a median loss of 0.34\pp, against 35\% of frames in sender-dependent GRUs. The rule sends the whole message when any one element has changed by more than the threshold, and in LSTMs some element does so on most frames. Stage C tested whether sending individual elements restores coverage after charging for their locations (Appendix~\ref{sec:stageC}).

\subsection{One threshold per group, fixed in advance (post hoc)}
\label{sec:preset}

\Post{} The comparisons above read C4 from the best of several thresholds per model. We repeated them with a single threshold for each group of models (architecture by type, nine groups), chosen from tuning models only. This analysis was registered after the results above had been seen. Its selection rule, the selected thresholds and the counting rules were time-stamped before the preset-threshold results were computed (Table~\ref{tab:stamps}), and no direction was predicted.

\emph{Selection.} For each group we used that group's own tuning models. Among the frozen thresholds at which the median tuning model sends at least one frame, we kept those whose median payload is at most $1/16$ of $B_0$ and took the smallest threshold. Five groups received a threshold (401 evaluation models). In the sender-dependent and mixed groups of LSTM and FBK-LSTM (129 models) no threshold qualified: the largest threshold that sends anything already exceeds the budget on the median tuning model. Four groups had fewer than five tuning models (sender-dependent GRU 3, mixed GRU 2, mixed FBK-LSTM 2, mixed LSTM 1). The comparators are single conditions without interpolation: uniform 2 bits, and the fixed-time 4-bit condition whose payload lies just below the budget.

\emph{Main result.} At its preset threshold C4 stayed within $1/16$ of the bits in 212 of the 401 models and exceeded it in 189 (Table~\ref{tab:preset}). With every model in the denominator, and with models that have no threshold or exceed the budget counted as not won, C4 was more accurate than uniform 2 bits in 206 of 530 models (38.9\%) and more accurate than the fixed-time condition in 203 of 530 (38.3\%). The envelope gave 372 and 368. Among the 212 models compared under the same payload cap the outcome depended on the architecture. In GRU, C4 was more accurate in all 203 models against both comparators (medians $+37.03$\pp{} and $+59.55$\pp, two-sided sign test, $p = 1.6\times10^{-61}$). In FBK-LSTM only 9 models could be compared. C4 was better in 3 and worse in 6 against uniform 2 bits ($p = 0.51$, median $-1.54$\pp), and worse in all 9 against the fixed-time condition ($p = 0.0039$, median $-20.96$\pp). No LSTM could be compared.

\begin{table}[t]
\caption{C4 at one preset threshold per group, $1/16$ of the bits}
\label{tab:preset}
\centering\setlength{\tabcolsep}{3.8pt}
\begin{tabular}{@{}lrrrrrr@{}}
\toprule
 & & No & Over & Com- & \multicolumn{2}{c}{C4 better than} \\
Group & Models & thr. & budget & pared & unif. 2 & fixed 4 \\
\midrule
All & 530 & 129 & 189 & 212 & 206 & 203 \\
GRU & 368 & 0 & 165 & 203 & 203 & 203 \\
FBK-LSTM & 64 & 40 & 15 & 9 & 3 & 0 \\
LSTM & 98 & 89 & 9 & 0 & 0 & 0 \\
\bottomrule
\end{tabular}
\end{table}

\emph{Reported alongside.} If models without a threshold and models above the budget are counted as losses, C4 has 206 wins against 324 losses and 203 against 327, significantly more losses than wins ($p = 3.4\times10^{-7}$ and $8.0\times10^{-8}$). Within GRU the count is 203 against 165 ($p = 0.054$). If the budget condition is dropped and all 401 models with a threshold are compared, C4 is more accurate in 386 and 385 of them, including all 368 GRUs, but this is not an equal-bit comparison. The GRUs above the budget exceeded it modestly (median payload $1.11/16$ of $B_0$, 90th percentile $1.30/16$, maximum $1.90/16$), whereas the nine LSTMs used between $1.58/16$ and $1.95/16$. Requiring two thirds of the tuning models to meet the budget selected the same thresholds. Counting flag bits put eight more models above the budget and left the pattern unchanged (198 and 195 wins). Under the first wording of the rule, which allowed a threshold at which the median tuning model sends nothing, the four remaining groups receive such a threshold. All 129 of their models then send no frame and are less accurate than both comparators.

The advantage of group-preset C4 therefore holds only for the 203 of 368 GRUs that kept the budget. Sending the entire message or withholding it as one unit creates large jumps in payload between adjacent thresholds. The single-setting analysis in Stage C uses each evaluated model's own send counts to select a threshold without consulting accuracy.

\subsection{ST1 and the earlier event hypothesis}
\label{sec:st1}

\Fail{} The first experiment tested whether the division of labor and task events were better guides to transmission time than the size of the message change. On 1{,}952 models from several cohorts and tasks, at full precision, an \emph{event} scheme that transmits on frames fixed by the task timeline was compared with a \emph{threshold} scheme at equal accuracy, with settings tuned on 610 models and tested on 1{,}342. Under the registered rule, in the main task the event scheme held in 1 of 5 architecture units, failed in 2 and was inconclusive in 2. In 39 units of other tasks it held in 7, failed in 28 and was inconclusive in 4. A hybrid of the two, compared with the threshold scheme, held in 1 and failed in 2 of the 5 main-task units, and held in 16 and failed in 14 of the 39 others. Before the results the first author had recorded an attitude, not a formal prediction: pessimistic for the event scheme, which agrees with the outcome, and optimistic for the hybrid, which does not.

In these tests the change in the message predicted which frames mattered better than the task timeline did. The exchange label predicted the loss from lowering precision (P-B3). The following analyses ask whether that information changes a transmission decision.

\subsection{Stage C of ST2 and the cost of element addresses}\label{sec:stageC}
\Desc{} We returned to all 64 FBK-LSTMs and 98 LSTMs of Stage B. All 162 matched the earlier full-precision records and passed the implementation checks. The plan fixed two analyses after seeing Stage B, without a directional prediction. We focus on the primary budget, $B_0/16$, aggregated over trials. It does not impose a cap on each trial.

\emph{Informal expectation before Stage C.} After seeing Fig.~\ref{fig:schemes} and before the elementwise runs, the first author recorded that he expected FBK-LSTM to succeed and was less sure about ordinary LSTM, which might still beat the four-bit scheme. He gave no success criterion and did not specify which four-bit comparator he meant. The contemporaneous review interpreted it as fixed-time four-bit transmission. Neither expectation was registered as a prediction.

\emph{Which elements to send.} E4 tests $|Q_4(m(t))_i-h_i|>\theta_j$ separately for each of the 80 elements, with $j\in\{10,12,18,26\}$ and the same threshold formula as in Stage B. Only transmitted elements update the initially zero copy. There is no forced first send. With $k$ elements transmitted, the primary cost per frame is
\begin{equation}
 4k+1+\min\{80,7+7k\}\quad\text{bits}.
\end{equation}
One bit selects an 80-bit mask or a seven-bit count followed by seven bits per index. This charge applies even when $k=0$. Whole-vector C4 pays one flag per frame. Uniform two-bit (U2) and fixed-time four-bit (F4) schedules need no flags.

\emph{Two ways to select a setting.} The envelope uses accuracy at the four E4 settings and an all-elements anchor, with interpolation in log cost and no extrapolation. C4 uses its own envelope and F4 interpolates between even and odd frames. The single-setting rule uses only each model's traffic counts. For E4 and C4 it takes the most expensive nonempty setting within budget, breaking ties toward larger $j$, without the anchor or interpolation. F4 then uses odd frames. U2 is unchanged. This calibration uses counts from trials under the candidate policies, so it requires access to the modified link. For each comparison the registered criterion requires at least two thirds of the full group to win or lose and a two-sided exact sign test with $p<.05$ on comparable non-ties. Missing comparisons remain in the group denominator.

\begin{table}[t]
\caption{Elementwise E4 at $B_0/16$ with addressing charged}\label{tab:e4}
\begin{rsetablebody}[.99\columnwidth]
\begin{tabular*}{\linewidth}{@{\extracolsep{\fill}}llrrrr@{}}
\toprule
& & \multicolumn{2}{c}{Against U2} & \multicolumn{2}{c}{Against F4}\\
\cmidrule(lr){3-4}\cmidrule(lr){5-6}
Models & Rule & W/L & Med. & W/L & Med.\\
\midrule
FBK-LSTM & Envelope & 64/0 &$+17.35$& 63/1 &$+33.80$\\
$n=64$ & Single & 57/7 &$+3.82$& 57/7 &$+21.71$\\
\addlinespace
LSTM & Envelope & 30/68 &$-0.65$& 95/3 &$+27.48$\\
$n=98$ & Single & 23/75 &$-2.68$& 87/11 &$+33.83$\\
\addlinespace
Pooled & Envelope & 94/68 &$+0.09$& 158/4 &$+29.52$\\
$n=162$ & Single & 80/82 &$-0.25$& 144/18 &$+31.07$\\
\bottomrule
\end{tabular*}
\rsetabnote{Wins/losses and median paired accuracy difference in percentage points, E4 minus comparator. All 162 models reached the budget with E4. Neither comparator tied E4.}
\end{rsetablebody}
\end{table}

\emph{Coverage and accuracy.} E4 restored coverage in both groups (Table~\ref{tab:e4}). Compared with U2 it won in FBK-LSTM and lost in LSTM under both analyses (all four $p<.001$). The pooled comparison met neither decision threshold. Even the envelope's $p=.049$ came with only 94 wins out of 162. Both groups favored E4 over F4. Only 29 models allowed comparison with C4, yielding 26 wins, one loss and two ties on the envelope and 25, two and two at a single setting. Neither met the full-group criterion.

The two analyses disagreed on three subgroup decisions. The envelope alone favored E4 in mixed FBK-LSTM against C4 (15/0 versus 14/1 wins/losses), receiver-dependent LSTM against U2 (8/1 versus 7/2) and mixed LSTM against F4 (11/0 versus 9/2). None of the three comparisons met the criterion at a single setting. In the payload-only sensitivity analysis, E4 beat U2 in 162 of 162 models on the envelope and 157 of 162 at a single setting. In ordinary LSTM alone the single-setting count rose from 23 wins to 93 of 98 when location costs were omitted. Accounting for locations can thus change which policy one would choose.

\subsection{Did exchange type change the choice?}\label{sec:cg}
\Desc{} After seeing Stages B and C, we recorded a decision rule before adding E4 measurements for the 368 GRUs (Stage CG). Its sole purpose was to decide whether to train new models. At the same charged budget, the rule compares U2, odd-frame F4, E4 and C4 using single settings. A scheme must cover at least half the group. We select the highest median accuracy after substituting U2 for unavailable settings, with ties resolved in the order just listed. Groups below 15 models inherit the broader rule.

Pooling all 530 models selected E4. Grouping by architecture selected E4 for FBK-LSTM and GRU and U2 for LSTM. Adding exchange type changed neither the assigned nor the effective policy in any of the 530 models. Two LSTM groups (9 receiver-dependent and 11 mixed) inherited the architecture decision. The recorded stopping rule therefore ended this branch without new training. These counts describe rule construction and provide no out-of-sample test of its accuracy.

\subsection{A registered test on a second task family (S2)}\label{sec:s2}
The second family comprised seven selection and insertion variants (\emph{rev100}, \emph{rev75}, \emph{label}, \emph{swap}, \emph{rank}, and immediate and delayed width variants). We used all 512 qualified models in the development half of a previously defined split (176 tuning and 336 test models in the first experiment). We left the other half untouched. The \TtoI{} link had 32, 53 or 80 elements. We set ranges by architecture from uncompressed validation magnitudes on this half without using accuracy.

\Fail{} \emph{S2-P1.} We predicted that a higher post-cue memory exchange score $m$ would accompany a larger loss of accuracy under U2 within each architecture. The scalar $m$ here differs from the message vector $m(t)$. At the task's specified point we replaced the entire state of I, including both LSTM state vectors, by the donor's state. For each cell we counted pairs in which the recipient was originally correct and then gave the donor's correct answer. The denominator includes \emph{all} pairs with distinct correct answers, including originally incorrect recipients. We averaged the fractions equally over length-three cells in the validation and test pools. Loss was full-precision minus U2 accuracy in percentage points on the final curriculum test pool, so the two measurements share trials.

\begin{table}[t]
\caption{S2-P1 for a positive association with two-bit loss}\label{tab:s2}
\begin{rsetablebody}[.98\columnwidth]
\begin{tabular*}{\linewidth}{@{\extracolsep{\fill}}lrrrrr@{}}
\toprule
Family & $n$ & $\rho$ & $p_{\rm strat}$ & Holm $p$ & $p_{\rm free}$\\
\midrule
GRU  &174& $-.2444$ & .430216 & .765502 & .999450\\
LSTM &174& $-.0545$ & .365456 & .765502 & .762462\\
RNN  &164& $+.2532$ & .255167 & .765502 & .000520\\
\bottomrule
\end{tabular*}
\rsetabnote{One pooled rank correlation per family. The registered test permutes within task and configuration. The last column removes that restriction for description only.}
\end{rsetablebody}
\end{table}

Within each architecture we computed one pooled Spearman correlation with average ranks for ties. For a one-sided test we shuffled $m$ within 29 task-by-configuration cells 100,000 times, added one to both the exceedance count and the draw count, and applied Holm correction across the three architectures. A positive correlation with adjusted $p<.05$ was required. \emph{S2-P1 failed in all three} (Table~\ref{tab:s2}). In vanilla RNN the unstratified test gave $p=.000520$. Preserving task and configuration raised it to $.255167$ even before correction. The correlation itself is unchanged. S2-P1 uses a continuous post-cue score on other tasks, whereas P-B3 compares pre-cue types on the main task.

\Desc{} \emph{S2-P2 (descriptive).} We reapplied the Stage CG rule at $B_0/16$ with location costs included. The pooled rule selected U2. By architecture it chose U2 for GRU and LSTM and odd-frame F4 for vanilla RNN. Further grouping by task changed the effective choice in 18/174 GRUs, 0/174 LSTMs and 90/164 vanilla RNNs. All GRU changes occurred in \emph{rev100}. The RNN changes occurred in \emph{rank} (17), \emph{rev100} (16), \emph{swap} (15) and the immediate width variant (42). Their benefit on new models remains unknown.

\subsection{Which rules can be checked on a scalar link?}\label{sec:rules}
Two comparisons carry over directly in intent. Does sending on change beat uniform precision at the same payload? Does it beat fixed-time sending at the same precision? An address has no scalar counterpart, but a receiver may still need bits to learn when a message was sent. We therefore check whether charging for timing can change the winner. The vector budget is averaged across trials. The scalar protocols below enforce a budget on every sequence.

\emph{Damage under compression.} The pre-cue type predicted two-bit loss on the main task (P-B3). The continuous post-cue score did not pass its registered test on S2 (S2-P1).

\emph{Choice of policy.} Stage CG gave the same choices with and without type once architecture was known. This comparison counts changes of policy, irrespective of the size of the loss.

The scalar networks lack the original cue and exchange labels. We can instead ask how well natural records predict an actual receiver exchange and whether the predicted effect helps rank schedules. We also distinguish a trigger's performance over a sequence from the separate question of whether an individual frame is necessary.

\section{From Persistent Memory to Continuously Changing Messages}\label{sec:origins}

When does an update bought at the expense of precision carry useful new information? We first examined how long the sender's message persisted. We then held persistence fixed and varied how often the message changed abruptly. These development studies also motivated a separate question about measurement. If we can afford to test the compressed link on only some networks, which networks should we test?

\subsection{The original 480 pairs and three predictions}

\Post{} The starting point was the scalar cohort in Table~\ref{quota}. In each cell family, 80 pairs tracked the current state at each of two process correlations (.94 and .75), and 80 estimated a trailing mean of up to four states at .94. For every pair, we standardized each step on 8,192 uncompressed sequences. On another 16,384 sequences we calculated
\begin{equation}
 \bar\rho=\frac{1}{11}\sum_{t=1}^{11}
     \operatorname{Corr}(z_t,z_{t+1}) ,
 \label{eq:origpersist}
\end{equation}
with each Pearson correlation taken across sequences. This average can differ from a single pooled correlation. We compared it with the measured advantage
$\Delta_6=\mathrm{MSE}_{\rm task}(U)-\mathrm{MSE}_{\rm task}(C[6])$
on 16,384 paired test sequences. Both policies spent 24 bits. The trigger had free timing.

\begin{table}[t]
\caption{Post hoc associations in the original scalar cohort}\label{tab:oldpersist}
\centering\footnotesize
\setlength{\tabcolsep}{2.5pt}
\begin{tabular*}{\columnwidth}{@{\extracolsep{\fill}}lrrr@{}}
\toprule
Task and cell & Wins & $\rho_s(\bar\rho,\Delta_6)$ & $\rho_s(\bar\rho,S_R)$\\
\midrule
Track .94 GRU &76& .971 [.945,.981]&$-.956$\\
Track .94 LSTM &35& .926 [.876,.953]&$-.907$\\
Track .75 GRU &5& .958 [.919,.975]&$-.992$\\
Track .75 LSTM &0& .885 [.806,.932]&$-.971$\\
Mean .94 GRU &80& .976 [.950,.985]&$-.938$\\
Mean .94 LSTM &79& .944 [.903,.964]&$-.930$\\
\midrule
Pooled &275& .986 [.982,.988]&$-.461$\\
\bottomrule
\end{tabular*}
\par\smallskip\raggedright
Wins count strict $C[6]$ improvements over $U$. Each task--cell row contains 80 pairs. Brackets give pointwise 95\% percentile intervals from 20,000 bootstrap draws of whole pairs, stratified by task and cell for the pooled row.
\end{table}

The rank association was positive in every group (Table~\ref{tab:oldpersist}). A positive association need not imply any wins. For Track .75 LSTMs even the smallest excess loss of the trigger was .02019. Pooling the groups, it won 0/106 times below .60, 76/175 on $[.60,.75)$, and 199/199 at or above .75. The least persistent winner had $\bar\rho=.6347$. The most persistent loser had $\bar\rho=.7332$.

We also measured the receiver's share $S_R=R_{\rm swap}/(R_{\rm swap}+S_{\rm swap})$. Each term averages the future squared output change after swapping that module's full state at cuts 3, 6 and 9, giving the cuts equal weight. Within groups, a larger share went with lower message persistence. Pooling weakened this association substantially. These measurements cannot establish that moving memory to one side causes a change in persistence. The original exchange tests, schedule comparisons and subsequent checks on fresh pairs are retained in Appendices~\ref{rse}, \ref{mainres}, \ref{bridge} and~\ref{fresh}.

On December 18, 2026 we fixed three predictions for networks yet to be trained. The coefficients and thresholds for the first two came from the 480 pairs. They had no prospective standing on those pairs.
\begin{enumerate}
\item[(P1)] At 24 bits with free timing, predict
$\widehat\Delta_6=.15(\bar\rho-.70)$ in the original task MSE units.
\item[(P2)] Predict a loss for $C[6]$ below .63 and a win above .74, with no sign prediction on $[.63,.74]$.
\item[(P3)] A trigger paying for timing, such as $C[3]$ with 12 flags and three four-bit updates, will beat $U$ on signals with long holds and occasional jumps.
\end{enumerate}
P3 came from a scalar simulation with a receiver that held its last value. In the original drift cohort the paid trigger won 0/480 comparisons. The later design specified the tasks, jump probabilities and pass criteria. We report the formal verdicts with Round~1.

\subsection{What a second statistic can add}

Consider a stationary, standard-normal marginal and $0<\rho<1$. At each step, independently choose the following transition. With probability $1-c$ use $X'=\rho X+\sqrt{1-\rho^2}\,\xi$, with $\xi$ an independent standard normal. Otherwise keep $X$ with probability $\rho$ and draw a fresh standard normal with probability $1-\rho$. Both transitions have conditional mean $\rho X$, hence autocorrelation $\rho^h$ at lag $h$. They allocate the same increment energy very differently over time. For $\delta=X'-X$,
\begin{align}
 \mathbb E\delta^2 &=2(1-\rho),\nonumber\\
 \mathbb E\delta^4 &=12[(1-c)(1-\rho)^2+c(1-\rho)],\nonumber\\
 c &=\frac{1-\rho}{\rho}
 \left[\frac{\mathbb E\delta^4}{3(\mathbb E\delta^2)^2}-1\right].
 \label{eq:origconcentration}
\end{align}
We pooled increments before taking the ratio, including sequences with no changes. For negative correlations the sign-adjusted model uses $|\rho|$ and $X'-\operatorname{sgn}(\rho)X$. Outside the model the result is a shape statistic and can fall outside $[0,1]$. Even two independent processes added with weights $\sqrt a$ for renewal and $\sqrt{1-a}$ for drift give $a^2$ by additivity of fourth cumulants at matched correlation.

\emph{A fixed schedule.} For a standard Gaussian centroid quantizer $Q_b$ with distortion $D_b$, the centroid identity gives $\mathbb E[XQ_b(X)]=\mathbb E[Q_b(X)^2]=1-D_b$. Sending four bits on odd steps and holding on even steps thus gives
\begin{align}
 D_O&=\tfrac12[D_4+1+(1-2\rho)(1-D_4)]\nonumber\\
 &=1-\rho(1-D_4).
\end{align}
Thus $O$ beats two bits each step in reconstruction precisely when $\rho>(1-D_2)/(1-D_4)\simeq .89098$ for $D_2\simeq .117482$ and $D_4\simeq .009501$. Starting on even steps gives $D_E=D_O-(1-2\rho)(1-D_4)/T$ because the initial cache is zero. This calculation illustrates the familiar rate--precision tradeoff~\cite{jinan}. Its crossing and the empirical zero .70 of P1 concern different schedules and losses.

\emph{A change trigger.} In the development study called Link Phase, the cache started at zero. With $n$ slots and $j$ updates left, set $a=1$ if $j>0$ and either $j=n$ or $|Q_4(x)-h|>.60$, and zero otherwise. Set $h'=aQ_4(x)+(1-a)h$. For the transition kernel $P_{\rho,c}$ above and $V_{0,0}=0$,
\begin{align}
 V_{n,j}(x,h)&=(x-h')^2 \nonumber\\
 &\quad+\int V_{n-1,j-a}(u,h')P_{\rho,c}(du\mid x).
\end{align}
Compare $\mathbb E V_{T,K}(X,0)/T$ with $D_2$. Choosing the mechanism once per sequence instead produces a mixture of the two endpoint risks. The two designs have identical lag correlations and adjacent bivariate laws. For $\rho=.90$, $T=12$ and three paid updates, their numerical crossings in $c$ were about .614 (stepwise) and .587 (sequencewise), with no general monotonicity assumed.

With the natural trajectories in hand we can dispense with the model. Write $v_t=Q_4(x_t)-h_{t-1}$, $L=\mathbb E[(1-a_t)v_t^2]$ and $\chi=\mathbb E[(x_t-Q_4(x_t))(1-a_t)v_t]$, averaging over time and sequences. Squaring the reconstruction error gives
\begin{equation}
 D_C=D_4+L+2\chi,\qquad
 D_C<D_U \iff L+2\chi<D_2-D_4 .
\end{equation}
Here the two direct distortions are measured on the same messages. If only $L$ is known, the triangle and reverse triangle inequalities bound $D_C$ between $(\sqrt L-\sqrt{D_4})^2$ and $(\sqrt L+\sqrt{D_4})^2$.

\subsection{Link Phase and the failure of the two-statistic forecast}
\label{sec:linkphase}

The local plan specified a test before the new signal interventions. Its forecasts were frozen before the compressed evaluations. This was a development study without independent registration. The signal interventions ended after the P1--P3 timestamp and before the Round~1 design timestamp. Amendment A1 records the hold result as early directional support for P3. We keep these networks separate from the formal test.

The drift forecast (AR) sets $c=0$. The two-statistic forecast (RC) clips $c$ to $[0,1]$, defaults to drift when $|\rho|<.05$, and uses a .01 grid for $\rho$ bounded by $\pm.98$. Both assume stepwise mixing. Replay (M) runs the specified encoder and cache on uncompressed trajectories. For a scalar task the early study scaled the message risks by natural output variance to forecast absolute task gaps. The diagonal (D) and lower triangular (G) response fits additionally used stepwise natural outputs. G predicts the squared output displacement caused by the reconstruction errors, and D keeps only its contemporaneous coefficients.

\Desc{} (local plan). We first tested a known readout. Seven scores were ranked at each of 12 steps. Context and cue selected inversion, complementation or cyclic shift, with 14 forward and inverse queries per frame. Four correlations (.75, .89, .90, .95), twelve values of $c$ (tenths from 0 through 1 plus .68) and the two mixing conventions gave 96 conditions. Each used 16,384 new test sequences. The mean absolute error in estimating $c$ was .0064. Under paid timing, adding $c$ reduced the mean absolute error in the predicted accuracy difference from 6.291 to .377 percentage points. Direction hits rose from 83 to 95 of 96. Offline replay through the known rank readout got 96/96 with .141 points of error. With free timing, the corresponding magnitude errors were 3.705, .293 and .139 points, with all three methods correct on every sign.

The paid trigger beat $U$ in 85 conditions, yet $O$ won all 96 four-way comparisons. If the only information used was the observed test-set reconstruction ranking, its agreement with the task ranking was 55/96 for paid $C$ versus $U$. Forecasting the reconstruction ranking on separate natural records gave 54/96 task hits. These counts distinguish using a known readout, observing reconstruction on the test set, and predicting reconstruction before that test.

\Desc{} (local plan). We also revisited 48 unidirectional permutation GRU pairs, two variants for each of 24 seeds. Each had ten live transmissions and 20 bits per scalar. We tested the native link and five mixtures of reversible sign masks on the same weights. A dispersed mask flipped twice. A concentrated mask flipped at every boundary on $2/9$ of trials and never otherwise. The receiver inverted the shared mask. The uncompressed channel was unchanged. With free timing the mean accuracy advantage of triggering moved from $+.060$ to $-.200$ points between mask endpoints, even though all five clipped concentrations equaled one. M tracked the reversal and G predicted a gain throughout. With paid timing the mean loss shrank from 3.388 to 1.011 points. On the native free link, the reconstruction comparison favored the trigger in all 48 pairs, but only 27 gained accuracy. Each mask changes transmission structure on existing weights and supplies no new independent training seed.
For the scalar test, we trained 24 GRU and 24 LSTM pairs in each of five short signal tasks and two controls, retaining all 336 pairs. Each endpoint had ten units. We trained for 3,000 Adam steps on batches of 64. Each pair used disjoint sets of 8,192 calibration, 16,384 response-fitting, 8,192 prediction and 16,384 test sequences. Link Phase used a common scale over time for each channel. The main tasks were nonlinear channel equalization, NARMA10, Mackey--Glass, FIR5 and a synthetic Wiener--Hammerstein cascade. Mackey--Glass used windows from 256 histories per stage shared across networks. The unit for inference was a trained pair.

\Fail{} (local plan only). RC was to reduce the mean absolute error in the predicted trigger advantage relative to AR, with the lower 95\% limit on the reduction above zero. We divided each absolute error by natural output variance, averaged both timing conventions within each pair and resampled pairs 10,000 times within task and cell. Error rose from .14732 to .15693. The reduction was $-.00960$ with interval $[-.01181,-.00756]$. The raw statistic was outside its model range for 140/240 pairs. In 137 pairs the forecast used $c=0$ and coincided with AR.

\begin{table}[t]
\caption{Link Phase. Normalized absolute error in the predicted task advantage, averaged over both timing conventions}\label{tab:origlink}
\centering\footnotesize
\setlength{\tabcolsep}{2.1pt}
\begin{tabular*}{\columnwidth}{@{\extracolsep{\fill}}lrrrrr@{}}
\toprule
Task & AR & RC & M & D & G\\
\midrule
Channel &.0885&.0885&.0821&.0563&.0884\\
NARMA10 &.2361&.2382&.2641&.4152&.0913\\
Mackey--Glass &.0652&.1045&.0291&.0673&.0255\\
FIR5 &.1175&.1241&.0294&.3718&.0116\\
Cascade &.2293&.2294&.1861&.4788&.0568\\
\midrule
All &.1473&.1569&.1182&.2779&.0547\\
\bottomrule
\end{tabular*}
\par\smallskip\raggedright Each task contributes 48 pairs. Only the pooled AR--RC contrast had a local pass criterion. Comparisons with M, D and G are exploratory.
\end{table}

\Post{} G reduced the error relative to M by .06345, with a paired interval of $[.05370,.07383]$ (Table~\ref{tab:origlink}). Improved magnitude estimates often left the decision unchanged. With free timing, M and G each chose the best of $U,O,E,C$ in 233/240 pairs. The trigger beat $U$ in 39/48 Mackey--Glass and 4/48 FIR5 pairs and in none of the other three tasks. G lowered normalized MSE by 3.00\% relative to always using $U$. With flags, $U$ won all 240 four-way comparisons. When we added the two-bit residual code $R$, that code won 220/240 under either convention. G chose correctly in 238/240 and reduced normalized MSE by just .44\% relative to always using $R$. D also achieved 238/240. The retrospective application of formula v0.1 to these same 240 pairs appears in Appendix~\ref{sec:formula01}.

\Desc{} (local plan). The two controls had the same input correlation, .89, and gave the sender the target itself. One drifted and one held its value until renewal. Their learned messages had mean correlations .858 and .898 and mean concentrations .007 and .915. With three paid updates, the observed mean advantages over $U$ were $-.1694$ and $+.0366$. AR predicted $-.2036$ and $-.0924$, RC predicted $-.2020$ and $+.0471$, and G predicted $-.1630$ and $+.0431$. Across both controls AR got the sign right for 49/96 pairs, RC for 95/96, and M and G each for 96/96. Paid triggering beat $U$ for 0/48 drift pairs and 47/48 hold pairs. Against $R$ the corresponding counts were 0/48 and 45/48.

\Post{} Matching without replacement within the same cell and correlation grid point gave twelve drift--hold pairs of networks, seven GRU and five LSTM matches. Mean message correlations were .8830 and .8836, with maximum within-match difference .00672. Paid triggering beat $U$ in 0/12 and 11/12 and beat $R$ in 0/12 and 10/12. This comparison covers only the overlap and leaves other training differences uncontrolled.

\subsection{A counterexample with the same persistence and concentration}
\label{sec:fourblock}

\Post{} The following construction was derived after the permutation forecasts were locked. Choose four signs uniformly subject to product $+1$ with probability $\lambda$ and product $-1$ otherwise. Repeat each sign for three steps. Extend the 12-step word periodically, draw a uniform phase, and multiply the entire path by an independent amplitude $A$, equally likely to be $\sqrt{.8}$ or $\sqrt{1.2}$. The process is strictly stationary with mean zero and variance one. Every subset of three signs is uniformly distributed in both classes. Thus every joint law on up to three times is independent of $\lambda$. The flip probability is $1/6$, so $\rho=2/3$. The increment moments $4/6$ and $16(1.04)/6$ in~\eqref{eq:origconcentration} give $c=.54$.

Both amplitudes map to $q=Q_4(A)\simeq .94234$. With a negative product there are only two cyclic sign changes. The initial transmission and two further updates cover them. With positive product, two of eight words alternate. For every phase of each alternating word the cache has the wrong sign for three slots, adding $4Aq$ per affected slot. With the Link Phase trigger,
\begin{align}
 D_U&\simeq .183627,\nonumber\\
 D_C(\lambda)&=\mathbb E(A-q)^2+\lambda(2/8)(3/12)4\mathbb E[Aq]\nonumber\\
 &\simeq .012868+.234392\lambda .
\end{align}
Thus $C$ wins below $\lambda\simeq .728518$ and $U$ above it. The fixed parities give .325391 and .355565, so the four-way ranking also changes. The residual code gives .084530 at both endpoints and replaces $U$ as the competing winner when admitted. The probability of more than two changes is $\lambda/4$. In this family its threshold is 18.21\% against $U$ and 7.64\% against $R$. Four observations separated by three steps identify $\lambda$ through $\mathbb E[\operatorname{sgn}(X_1X_4X_7X_{10})]=2\lambda-1$. This sufficiency depends on knowing the block structure.

Taking $A$ half-normal gives standard normal one-time marginals. For $q=Q_4(A)\le .60$, the cache is zero until the last three forced updates. For larger $q$, the preceding sign argument applies. The resulting distortion is
\begin{align}
 D_C&= D_4+\tfrac{9}{12}\mathbb E[(2Aq-q^2)\mathbf 1_{\{q\le .60\}}]\nonumber\\
 &\quad+\tfrac{\lambda}{4}\mathbb E[Aq\mathbf 1_{\{q>.60\}}].
\end{align}
Its endpoints are .034026 and .273475, crossing $D_U=.117482$ at $\lambda\simeq .348533$. Here the raw concentration is 2.5, outside the mixture model.

\subsection{How many time points must a joint law cover?}
\label{sec:ordertheory}

\Post{} The subsequent Order K study generalized the counterexample. Define the information of order $d$ as every time-indexed joint law on up to $d$ distinct times, known exactly. An increment's fourth moment uses only two time points. The order also differs from the number of observed sequences. Let $T=4K$ for paid timing and $T=2K$ for free timing. Use the fixed .60 threshold, zero initial cache, Gaussian centroid codebooks and exactly $K$ updates as above. Each choice costs $2T$ bits.

\textit{Claim.} For every integer $K\ge1$, the smallest worst-case order that determines the strict reconstruction winner between $C$ and $U$ for stationary zero-mean unit-variance processes is $T$. It remains $T$ for the menu $U,O,E,C$. The claim concerns these encoders. Extra assumptions such as joint Gaussianity or a known first-order Markov structure can reduce the required order to two.

\textit{Proof.} Order $T$ suffices by integrating each encoder's loss over a complete word. For $K\ge2$, sample a fair sign word of length $T$ conditional on parity $\Pi=\prod_i s_i=\pm1$, then extend periodically with uniform phase. Call these laws $P_\pm$ and their average $P_0$. Omitting even one residue leaves a free sign to meet either constraint. The laws therefore agree below order $T$, including observations spanning several periods.

Put $q=Q_4(1)$, $a=Q_2(1)$, $B=(1-q)^2$, and $D=(1-a)^2$. A wrong sign adds $4q$ to $B$. The first transmission is certain. Let $m$ count flips among the first $T-1$ signs. Before the last slot the quota has been exhausted exactly when $m\ge K-1$, since forced updates run through the end. The last excess loss equals
\[
 2q\,\mathbf 1_{\{m\ge K-1\}}
   \bigl(1-(-1)^{K-1}s_1s_T\bigr).
\]
For any word function $f$, $\mathbb E_\pm f=\mathbb E_0 f\pm\mathbb E_0[f\Pi]$. All earlier losses have zero parity coefficient. The edge signs $u_i=s_i s_{i+1}$ are independent under $P_0$, and $s_1s_T\Pi=u_2u_4\cdots u_{T-2}$. Putting $n=(T-2)/2$, the generating polynomial of signed flip counts is $(1-x)^n(1+x)^n=(1-x^2)^n$. With $j=\lfloor(K-2)/2\rfloor$, the sum below $K-1$ flips is $\sum_{i=0}^j(-1)^i\binom{n}{i}=(-1)^j\binom{n-1}{j}$. Its negative gives the upper tail. Consequently
\begin{align}
 D_C(P_\pm)&=D_C(P_0)\pm A_{T,K},\nonumber\\
 A_{T,K}&=\frac{2q(-1)^{K-1+j}}{T2^{T-2}}\binom{n-1}{j}\ne0.
\end{align}

To make this difference straddle $D_U=D$, let $w$ be the mean wrong-sign fraction under $P_0$. Each next sign after exhaustion is fair, so $w\le1/2$. Construct $S$ by repeating an edge pattern with exactly $K-1$ flips per $T-1$ edges and integrating it from a fair initial sign with randomized phase. All changes are covered. An alternating process $H$ has wrong-sign fraction $w_H=\lceil(T-K)/2\rceil/T\ge1/4$. Set $\epsilon=1/16$, $b=(D-B)/(4q)\simeq .0682$, and $\beta=(b-\epsilon w)/w_H$. Since $\epsilon w\le1/32<b$ and $4b<1-\epsilon$, both mixtures
\[
 \mathcal P_\pm=\epsilon P_\pm+\beta H+(1-\epsilon-\beta)S
\]
have positive weights. Their lower-order laws still agree and $D_C(\mathcal P_\pm)-D_U(\mathcal P_\pm)=\pm\epsilon A_{T,K}$. Their flip probabilities $p$ are at least $(K-1)/(4K-1)\ge1/7$. Both $D_O=B+2qp$ and $D_E=B+(1-B)/T+2qp(1-2/T)$ exceed $D$ even at that lower bound.

For $K=1$, choose amplitude words in $\{.2,1.4\}^T$ uniformly conditional on an even or odd number of high entries, multiply by a common fair sign and randomize the phase. This preserves unit variance and lower-order agreement. Only the high codeword exceeds .60 in magnitude. The last-step term from an all-low word gives the difference of even and odd mean risks
\[
 \frac{(.2-Q_4(.2))^2-(.2-Q_4(1.4))^2}{T2^{T-1}}<0.
\]
For common calibration use alternating signs of magnitude .3 with probability $300/391$ and a constant sign of magnitude 2 otherwise, with fair starting signs. This mixture has unit variance. Write $a_0$ for its $C-U$ risk and $a_1$ for the parity average of that difference. Giving the parity component weight $-a_0/(a_1-a_0)$ centers the risks. For $T=4$ this weight is .065062 and the even, uniform and odd risks are .070246, .071375 and .072504. For $T=2$ the weight is .222804 and the risks are .034823, .065751 and .096679. The smaller fixed-parity risks are at least .196469 and .147198, respectively, to displayed precision. This completes the proof. \hfill$\square$
\emph{Normal marginals and mixing.} The same worst case persists with standard normal one-time marginals. For $A$ half-normal and $r=Q_4(A)$, let $F=\{r\le .60\}$, $p_F=\Pr(F)\simeq .398611$, $L_F=\mathbb E[r^2\mathbf 1_F]\simeq .0326994$ and $H_F=\mathbb E[r^2\mathbf 1_{F^c}]\simeq .957800$. A slow component uses a fixed amplitude, alternating signs on $F$ and a constant sign otherwise. A fast component always alternates. Both use a fair initial sign. By $\mathbb E[A\mid r]=r$, their trigger risks are
\begin{align}
 D_{C,s}&=D_4+(1-K/T)L_F,\nonumber\\
 D_{C,f}&=D_{C,s}+4w_HH_F.
\end{align}
The corresponding odd-schedule risks are $D_4+2L_F$ and $D_4+2L_F+2H_F$.

For $K\ge2$ multiply the original parity words by a common independent $A$. The low amplitudes give identical trigger risk. The high amplitudes give the previous nonzero offset with $H_F$ in place of $q$. For $K=1$, with probability $2p_F$ take the amplitude-parity construction, drawing the low and high amplitudes independently from their conditional half-normal laws once per word. Otherwise use a constant high amplitude from its conditional law and a fair sign. Each marginal is standard normal. For low and high centroids $r_L,r_H$, the even-class offset from the midpoint is $-2p_F\mathbb E[(r_L-r_H)^2]/(T2^T)$, by conditioning on the all-low word.

Let $D_{C,0}$ denote the new parity midpoint. Set $\epsilon=1/1024$ and mix the parity, fast and slow components with weights $\epsilon,\beta,1-\epsilon-\beta$, where
\[
 \beta=\frac{D_2-D_{C,s}-\epsilon(D_{C,0}-D_{C,s})}{4w_HH_F}.
\]
The codewords have magnitude below 3, so $D_{C,0}\le16$. The displayed constants give $0<\beta<1-\epsilon$ and
\begin{align}
 D_O&\ge(1-\epsilon)(D_4+2L_F)+2\beta H_F\nonumber\\
 &\ge D_2+(1+K/T)L_F-\epsilon(16+D_4+2L_F)>D_2.
\end{align}
Stationarity gives $D_E=(1+D_4)/T+(1-2/T)D_O>D_2$. The trigger risks straddle $D_2$.

Finally, restart each process independently at each boundary with probability $\delta>0$, drawing a fresh stationary copy on every block. Conditional on block boundaries the lower-order marginals still agree. Dependence across $n$ steps is bounded by the probability $(1-\delta)^n$ of no restart. Replacing $X_t$ by $\sqrt{1-\sigma^2}X_t+\sigma Z_t$ with independent standard Gaussian noise and $0<\sigma<1$ preserves these properties and gives smooth positive finite-dimensional densities. As $\delta,\sigma$ approach zero, the finite-frame risks converge to the original values. A restart within the frame has probability at most $(T-1)\delta$, quantizer boundaries have probability zero, and bounded caches and normal fourth moments ensure uniform integrability. Strict inequalities persist for sufficiently small positive parameters at each fixed $K$.

\subsection{Allowing a small error and screening networks for measurement}

The paid construction at $K=3$ has a one-sided gap of only $9.586\times10^{-6}$ per step. At $K=10$ it is $3.278\times10^{-11}$. An exact-order result alone says little about decision costs. Given observed marginals of order at most $d$, let $L_d,H_d$ be the infimum and supremum of $D_U-D_C$ over compatible laws. Choosing $C$ costs at most $[-L_d]_+$ above the better alternative and choosing $U$ costs at most $[H_d]_+$. The first sufficient order for deterministic choice at tolerance $\eta$ under exact bounds is
\begin{equation}
 d_\eta=\min\{d:\min([-L_d]_+,[H_d]_+)\le\eta\}.
\end{equation}
With a finite alphabet, constrain the word probabilities $\pi$ by $\pi\ge0$ and $A_d\pi=b$ for the stated marginals and normalization. The two endpoints are linear programs. Exact expectation of a loss difference $f$ for every unrestricted law requires $f$ to lie in the row space of $A_d$. Otherwise opposite small perturbations of an interior law along a null vector change that expectation. The centering step in the proof above was needed to change the winner as well.

\Post{} For the cyclic, globally sign-symmetric binary subclass we maximized the smaller opposing advantage over two laws sharing the same lower-order marginals. This linear program gives the worst excess MSE under deterministic choice. For 12 slots and tolerance .01, the minimum order was six for paid timing and eight for free timing. At tolerance .001 these rose to eight and ten. Both reached twelve for zero tolerance. Odd-order sign products vanish by symmetry. This numerical comparison concerns the binary model. In a sign-only diagnostic on the five signal tasks the free-timing winner agreed with that of the original messages in just 91/240 pairs.

For continuous trajectories we used a conservative bound. Retain the first $d-1$ observations jointly with each queried time $t$. Starting at the end of the known prefix, propagate all cache and quota states reachable by the 16 codewords during the missing slots. For each $t$, minimize and maximize the current loss over those states, then average and sum the bounds. Intersect successive intervals. The first order excluding zero with a $10^{-9}$ numerical margin is a sufficient order on the empirical law. The extrema at different times need not share a feasible history. This procedure can therefore overstate the minimum order.

\Post{} Reusing Link Phase weights, this procedure resolved free $C[6]$ versus $U$ below order twelve for 187/240 main-task pairs. The median sufficient order was eight. With paid $C[3]$, 208 pairs resolved at four and the remaining 32 at five. A low sufficient order identifies a reconstruction ranking only. Among the six native permutation GRUs resolved before all ten steps under free timing, one still had the wrong task ranking. For the paid controlled ranking task, 40 of the 51 early resolutions gave the wrong task choice.

\emph{Why even the full message law can fail.} Take a constant sign $X=\pm1$ as both message and target. Define two continuous odd receiver functions by interpolation at $1,q,a$ with values $(1,1,0)$ and $(1,0,1)$, respectively. Their natural messages, outputs and targets coincide. Triggering delivers $\pm q$ and uniform coding $\pm a$, reversing the task winner. A single probe at $q$ distinguishes these two specified receivers. No universal one-probe guarantee follows. More generally, if the natural target residual is $e$ and the output displacement is $u_\pi$, the excess task risk is $\mathbb E\|u_\pi\|^2+2\mathbb E\langle e,u_\pi\rangle$ with per-step normalization. G approximates only the first term.

\subsection{How the supplemental measurements were chosen}
\label{sec:orderprobe}

\Desc{} (local plan, previously seen networks). The Order K study used the 336 Link Phase pairs with fresh inputs. Within each task and cell, twelve even seeds calibrated the rule and twelve odd seeds tested it. The five primary tasks supplied 120 test pairs. For each timing convention we separately considered $U,C$, then added $O,E$, then $R$. Let $Y_{ab}$ be the task loss of scheme $a$ minus that of $b$ on 8,192 reference sequences divided by natural output variance. At cumulative sample counts $n=0,64,256,1024$, the estimate $\widehat Y_{ab,n}$ used G at zero and paired loss differences thereafter. Its scale was $.005+.25|\widehat Y_{ab,0}|$ at zero and the larger of the paired standard error and .00005 thereafter.

For each calibration pair form
\[
 S_i=\max_{n,a<b}\frac{|Y_{ab}-\widehat Y_{ab,n}|}{s_{ab,n}},
 \qquad q_*=\max_i S_i .
\]
Stop for $a$ if $\max_{b\ne a}(\widehat Y_{ab,n}+q_*s_{ab,n})<0$. Otherwise advance to the next node and, if needed, a separate 8,192-sequence verification. Under exchangeability of the calibration and test scores within a stratum, an incorrect early stop requires the test score to be the unique largest of thirteen. Its marginal probability is at most $1/13$ for that menu and reference. This does not bound error conditional on stopping, or against population risk. Earlier exposure to these networks and deterministic seeds limit empirical interpretation.

The choices on the odd seeds were fixed before their first reference labels. For the free binary comparison, 45 pairs required no probes, 19 stopped at 64, 22 at 256, 11 at 1,024, and 23 went to full verification. All six initial G errors on that reference fell in the last group. Full verification reads the reference winner by design.

\Post{} On a further 16,384-sequence reference, G hit 113/120 and the staged choices hit 119/120. Uniform division of the same total probe budget made two errors versus one for the staged rule. With four free-timing candidates, uniform division made none and the staged rule made one. The free binary rule averaged 1,917.3 additional sequences per pair. The initial cost of calibrating 120 networks was another 1,105,920 sequences. Estimated savings assume reusable calibration and count shared input sequences. For audit, all stages were actually evaluated.

\Post{} A separate screen needed no calibration networks. We fixed the list on all 240 main-task pairs before a further reference stream. For the 53 pairs requiring order twelve, use the earlier 8,192-sequence comparison. Elsewhere use M. On the fresh 16,384-sequence stream all eight M errors fell among those 53 pairs, 45 of which were Mackey--Glass and eight FIR5. Table~\ref{tab:origscreen} shows that ordering by either forecast margin worked equally well. The final direction-only diagnostic was added after seeing that stream. The one remaining disagreement also occurred with full verification, when a Mackey--Glass LSTM changed rank between reference samples. These observations motivated prospective testing of the screen in Round~1.

\begin{table}[t]
\caption{Post hoc selection of pairs for supplemental measurement. Free $C[6]$ versus $U$, five signal tasks}\label{tab:origscreen}
\centering\footnotesize
\setlength{\tabcolsep}{2pt}
\begin{tabular*}{\columnwidth}{@{\extracolsep{\fill}}lrr@{}}
\toprule
Rule & Paired sequences & Hits out of 240\\
\midrule
M only &0&232\\
Equal allocation &434,176&234\\
Mackey--Glass first &434,176&236\\
Order twelve &434,176&239\\
Smallest M margin &434,176&239\\
Smallest G margin &434,176&239\\
All pairs &1,966,080&239\\
M favors triggering &409,600&239\\
\bottomrule
\end{tabular*}
\end{table}

\section{Round One on 840 New Network Pairs}\label{sec:r1}

\Desc{} At 24 bits, the same 121 drifting pairs favored a trigger over uniform delivery when timing was free and favored uniform delivery when timing was charged. To separate the cost of timing from the shape of the message, we also varied how often the source changed while holding its lag-one correlation fixed.

\subsection{Training and scope of the test}

The design (v0.3, amended through A5) distinguished three sources of variation. All 26 groups used fresh seeds. Each group used either two ten-unit GRUs or two ten-unit LSTMs. We jointly trained the sender and receiver on the uncompressed link for 3,000 Adam updates~\cite{adam2015} with fresh batches of 64 sequences. The moment coefficients were .9 and .995, with bias correction and a cosine learning rate starting at .007 and approaching .0005.

\emph{Drift.} The 240 pairs in A repeated Track at $r=.94,.75$ and Mean4 at $r=.94$. The 160 pairs in B transferred the fitted rule to Track at $r=.85$ and Mean4 at $r=.75$. In both tasks a unit-variance Gaussian autoregression with coefficient $r$ is observed through independent unit-variance Gaussian noise. The sender sees this observation divided by $\sqrt{2}$. Track targets the current state. Mean4 targets the average of the most recent $\min(t,4)$ states. Training uses the causal conditional mean of the target, whereas evaluation scores the state or average itself.

\emph{Hold.} In H, a standard normal draw at the first step is replaced by an independent draw with probability $p$ at each subsequent step. The sender sees the value and a flag of one on each draw, including the first, and two zeros otherwise. The receiver must report the current value at every step. The three probabilities $.06,.15,.30$ each contributed 80 pairs. A pair qualified as hold-type if at least 60\% of adjacent changes in its time-standardized natural messages had absolute size below .1. This classification concerned the transmitted series. A network could instead pass the draw only once and leave storage to the receiver.

\emph{Mix.} In the 200 remaining pairs the sender sees the current value without noise at every step. Starting from a standard normal draw, the source takes a Gaussian autoregressive step with probability $1-c$. With probability $c$ it retains the previous state with probability $r$ and otherwise draws afresh. Both branches have conditional mean $rX_{t-1}$ and preserve the standard normal marginal. Thus the lag-one correlation stays at $r=.85$ while the path changes from continuous drift to occasional redraws. Each $c\in\{0,.25,.50,.75,1\}$ contributed 40 pairs. We distinguish this assigned mixing probability from the concentration measured on a learned message.

\Desc{} We retained all 840 pairs. No pair had a per-step message standard deviation below $10^{-12}$, and none had uncompressed validation MSE at or above the variance of the validation target. The analysis excluding pairs flagged by the latter check therefore coincided with the primary analysis. The natural records classified 238 of 240 H pairs, 79 of 200 Mix pairs and no drifting pair as hold-type. Table~\ref{tab:r1groups} reports each group.

\subsection{Persistence, quota and interval}

Write $\Delta_q=L_U-L_q$ for the difference of task MSEs, so positive values favor $q$. For P1 and P2, the persistence statistic $\rho$ in P1 and P2 denotes $\bar\rho$ in~\eqref{eq:origpersist} and averages the 11 adjacent Pearson correlations, each taken across sequences. P1 and P2 used only drifting pairs, $C[6]$ with free timing and a 24-bit budget. We applied the fit from the original 480 pairs unchanged.

\Pass{} \textbf{P1.} For $\widehat{\Delta}_{C[6]}=.15(\rho-.70)$, the pooled $R^2$ was .9059 against a minimum of .80. We used one minus the residual sum of squares divided by the total sum of squares about the observed mean. The separate values were .9342 in A and .7864 in B. The criterion applied to their union. \Desc{} Relative to each pair's $L_U$, the mean advantage was only $+0.5764\%$. The within-group associations in Table~\ref{tab:r1drift} were positive even in groups whose mean gain was negative.

\Pass{} \textbf{P2.} All 112 pairs below .63 lost and all 176 above .74 won. The registered rule required no exceptions for a full pass, allowed at most 2\% for a partial pass and abstained on the 112 pairs in $[.63,.74]$. Two wins on the high side were within two paired standard errors of zero. P2 counted their observed signs.

\Pass{} \textbf{P3.} At 24 bits the charged $C[3]$ beat U in 134/160 hold-type pairs from the two specified low-refresh settings. The pooled threshold was 80\%. The counts were 80/80 at $p=.06$ and 54/80 at $p=.15$. \Desc{} At $p=.30$ it won in 0/78 hold-type pairs and 0/2 others. The flexible \Cp{} had mean gains of $-.011391$ and $+.000540$ over U at 24 and 36 bits in that setting.

\Pass{} \textbf{P4.} In order of increasing budget (12, 24, 36 and 48 bits), the free six-update trigger beat U in 399/400, 236/400, 0/400 and 0/400 drifting pairs. The criterion required nonincreasing win fractions, at least 80\% at 12 bits and at most 10\% at 48 bits. Under this fixed quota the loss of temporal resolution outweighed the precision gain at the two higher budgets.

\Pass{} \textbf{P5.} For a periodic update every $m$ steps, each update carries $mb$ bits when $b$ bits per step are available on average. We used $m\in\{1,2,3,4,6\}$ with the first update at step one. Let $D_{mb}$ denote the measured standardized quantization MSE and let $\bar r_m$ average the natural message correlations at lags zero through $m-1$, with $r_0=1$. The interval rule minimizes
\begin{equation}
 \widehat E(m)=1-(1-D_{mb})(2\bar r_m-1),
 \label{eq:r1period}
\end{equation}
breaking ties toward smaller $m$. For a unit-variance source with a centroid quantizer, the reconstruction has second moment $1-D_{mb}$. Approximating its cross moment with the source $j$ steps later by $r_j(1-D_{mb})$ and averaging the squared difference gives~\eqref{eq:r1period}. The rule uses empirical lag correlations and distortions, with no fit to task losses. At each budget the mean task MSE across 840 pairs had to be no higher than that of \emph{every} common interval. It was strictly lower at 12 and 24 bits and tied $m=1$ at 36 and 48 bits (Table~\ref{tab:r1interval}).

\subsection{The price of timing and the shape of change}

\Pass{} \textbf{P6a and P6b.} At 24 bits, \Cf{} beat U in 167/167 drifting pairs with $\rho\geq .75$ (minimum 90\%). With one flag per step, \Cp{} lost to U in 354/354 drifting pairs with $\rho<.85$ at each of 24, 36 and 48 bits (minimum 95\% at each budget). \Desc{} The ranges overlap on $[.75,.85)$. All 121 pairs there changed ranking at 24 bits. The cost of the flags changes the available payload and hence the feasible allocations.

\Pass{} \textbf{P7a and P7b.} In Mix, the five group means of $\Delta_{\mathrm{Cp}}$ had to be nondecreasing at each budget, with a positive Spearman correlation between $c$ and gain whose 95\% interval excluded zero. All three trends met both requirements (Fig.~\ref{fig:r1mix} and Table~\ref{tab:r1mix}). The second prediction required at least 80\% losses at $c=0$ and at least 80\% wins at $c=1$ at 24 and 36 bits. The respective counts were 40/40 and 40/40 at 24 bits, then 40/40 and 38/40 at 36 bits.

\Desc{} Linear interpolation put the crossings at .751, .695 and .796. Only the 36-bit result met the ancillary expectation of a crossing between .50 and .75. At 48 bits the signs agreed with those at 24 bits, but the absolute gap at $c=.75$ grew. Replacing $c$ by the measured, unclipped message concentration yielded rank correlations of .8706, .8864 and .9015.

\begin{table}[!t]
\caption{Mix at fixed source correlation .85. Mean task MSE of U minus that of the charged trigger. Each column uses the same 200 pairs.}\label{tab:r1mix}
\centering\footnotesize
\setlength{\tabcolsep}{3.8pt}
\begin{tabular}{@{}lrrr@{}}
\toprule
$c$ & 24 bits & 36 bits & 48 bits\\
\midrule
0   &$-.051088$&$-.029286$&$-.016612$\\
.25 &$-.022139$&$-.012352$&$-.010798$\\
.50 &$-.011182$&$-.004509$&$-.003977$\\
.75 &$-.000110$&$+.001284$&$-.000335$\\
1   &$+.032787$&$+.014362$&$+.001469$\\
\midrule
Rank corr. &.9567&.9564&.9448\\
95\% low &.9480&.9378&.9328\\
95\% high &.9647&.9709&.9557\\
\bottomrule
\end{tabular}
\end{table}

\Pass{} \textbf{P8a and P8b.} With R added to the 24-bit comparison, it had the lowest task MSE among U, R and \Cp{} in 400/400 drifting pairs. In the specified hold-type subset (H1--H4 and M9--M10), \Cp{} beat R in 196/200. Both minima were 80\%. This restriction matters. Even where a trigger beats U, sending a residual at every step can still be better.

\subsection{Selecting a scheme from a natural trace}

\Pass{} \textbf{P9a.} We asked whether replay M could predict which of U, R and \Cp{} would minimize task MSE. Both recorded hit rates exceeded 85\%, with 760/770 at 24 bits and 769/779 at 36 bits. We excluded a pair from this criterion when the measured best and second-best task losses differed by at most two paired standard errors. All candidates shared 16,384 evaluation sequences, divided into 64 blocks. \Desc{} Counting every strict ranking instead gave 794/840 and 809/840. Further budgets and the linear response comparison appear in Table~\ref{tab:r1select}.

P9a tested the choice of \emph{scheme class}. For each allocation we froze the threshold using message error on stream 7. M then selected a paid allocation by message error on stream 1 and predicted the winner on stream 8. For actual transmission we selected the allocation by \emph{task} MSE on stream 1 after locking the forecasts. This procedure still requires calibration. \Post{} The two allocations agreed in 98.3\%, 96.9\% and 95.5\% of pairs at 24, 36 and 48 bits, respectively.

\Pass{} \textbf{P9b.} At 24 bits, the correlation-only proxy AR selected the better of \Cp{} and U in 247/440 H and Mix pairs. Adding concentration (RC) raised the count to 394/440, a gain of 33.41 percentage points against a minimum of 15. The test used all 440 pairs, including 24 indistinguishable cases. AR and RC used the fixed-threshold proxy for the paid trigger. This two-way comparison cannot establish that two statistics recover M's three-way ranking.

\Post{} Most of the accuracy was available from a simple classification. Choosing \Cp{} for a hold-type message and R otherwise achieved 93.1\%, 95.0\% and 85.5\% on distinguishable cases, against 74.5\%, 63.3\% and 57.0\% for always choosing R and 98.7\%, 98.7\% and 99.0\% for M. All 400 drifting pairs favored R at both 24 and 36 bits. Averaged over all pairs, M yielded only a small additional reduction in task loss over the two-line rule (Table~\ref{tab:r1simple}). Thus a gain in selection accuracy need not translate into a comparable gain in performance.

\subsection{Which pairs need a probe?}

Here both menus compared U with a fixed trigger at 24 bits. C6fix and C3fix used a zero cache, a threshold of .60 on standardized trajectories and four bits per update. We froze the measured sufficient order $d$ and the probe lists before any compressed transmission. Order indexes the certificate for a message ranking. P10 asked whether it could also locate errors in a \emph{task} ranking. The primary comparison used C6fix, M and all 840 pairs. The high-order group ($d=12$) contained 309 pairs, or 36.79\%, within the specified 5--60\% range. The 13 observed errors exceeded the minimum of five required to test their concentration.

\Fail{} \textbf{P10a.} The error rate below order 12 had to be at most 2\%, and at least 80\% of all natural prediction errors had to occur at order 12. The first condition held (3/531). The second failed (10/13, or 76.9\%). We retain the registered denominator even when the top two losses are close.

\Pass{} \textbf{P10b.} For each selected pair we ran both policies on 8,192 calibration sequences and used the one with lower task MSE. Other pairs retained the natural prediction. Probing only the high-order group gave 825 correct choices, compared with 826 for probing all pairs. The allowed shortfall was 1\% of the cohort, or 8.4 pairs. \Desc{} With no probes M scored 827, and probing a random subset of equal size gave 828. The result supports proximity to exhaustive measurement. We found no accuracy advantage for screening by order.

\Desc{} A separate stopping rule used even indices within each group to calibrate error bands and odd indices for testing. A decision could stop at 0, 64, 256 or 1,024 probes when the upper bound on the selected option's loss relative to the other became strictly negative. Early choices were locked before checking all test pairs on the 8,192-sequence reference. The free menu stopped early in 337/420 pairs and the paid menu in 361/420. Neither comparison yielded an observed early error against the reference or against stream 9. The reference counts are compatible with the stratum bounds of $1/21$ or $1/11$. They do not establish a zero error probability. The bound concerns the joint event of stopping early and erring relative to stream 91202. The denominators include the pairs that continued to full verification. No pass threshold was set in this round.

\subsection{Changes after training and extent of verification}

The primary scoring, task generation and transmission code remained unchanged after training. Two other code changes were recorded. A4 revised the numerical stopping test for the 5--8-bit Lloyd--Max codebooks after an iteration limit was reached. We made a new copy of the training inputs to reference the updated manifest, preserving every weight byte. After the links had run, the stopping procedure failed at its first data request. A5 separated the two analyses and corrected the stopping procedure. The primary scores were known before that procedure ran. Appendix~\ref{app:r1} gives the changes, checks and descriptive comparisons, including the event-count and first-difference baselines.

\section{Formula v0.1 and Round Two on 864 New Network Pairs}\label{sec:r2}

A useful test of a rule based on persistence and concentration requires signals between the two extremes. Five standard tasks had produced mostly drifting messages in the earlier experiments. We kept those tasks as a check on replication and added four families in which a long correlation time could arise in different ways. The new prediction rule and the criteria for evaluating it were fixed before training.

\subsection{Version 0.1 predicts from two message statistics}
\label{sec:formula01}
Can two links with the same lag-one correlation call for different codes?
A signal can change a little on nearly every step or stay fixed until a
large jump. These two patterns have different consequences for a residual
quantizer with a limited range and a trigger with a limited number of
updates. Version~0.1 models both possibilities. Its only inputs are the
pooled lag-one correlation $\rho$, the concentration of change $c$ clipped
to $[0,1]$, and the bit budget $B$.

The model mixes Gaussian drift with holding and redrawing a value.
Both components give the same autocorrelation at every lag. The model
assigns U the distortion of a unit Gaussian under direct quantization.
For R it tracks the mean squared reconstruction error separately through
the possible next steps. For \Cp{} it estimates the time at which the
sender exhausts its updates if it sends at every change of quantization
cell. The scheme with the smallest predicted message error wins.
Appendix~\ref{app:formula01} derives the scores and gives the numerical
conventions of the frozen predictor.

\Post{} We developed v0.1 after seeing Round~1. On its distinguishable
records, the formula selected the measured winner in 96.1\%, 96.7\%, and
97.1\% of cases at 24, 36, and 48 bits. An earlier set of five standard
signal tasks exposed a weakness. At 24 bits, v0.1 picked the better of
U and R in $217/240$ pairs. Always choosing R gave $220/240$. Setting
aside the 71 pairs where the two predictions differed by less than 5\%
of the smaller value left $167/169$ correct choices. Both the decision
to test a wider range of signals and the use of a 5\% abstention rule
in Round~2 followed these observations.

\subsection{What changed across the five families}

We trained 24 GRU pairs and 24 LSTM pairs at each of 18 settings. Each module had ten units. Each pair underwent 3,000 joint updates with batches of 64 sequences, using the full-precision link. Validation on 8,192 sequences from stream~0 determined the learning flag. No pair was marked degenerate or unlearned. All 864 entered the study. The labels S1--S5 below identify signal settings local to this benchmark. They are separate from the permutation study's S2 task family.

\emph{Standard tasks (S).} These 240 pairs repeated nonlinear channel equalization, NARMA10, Mackey--Glass prediction, FIR5 and Wiener--Hammerstein modeling, in that order. We changed the seeds and created a separate Mackey--Glass window bank for each stream. The earlier results on these tasks were known.

\emph{Oversampled equalization (O).} In O2, O3, O4 and O6, each symbol lasted $L=2,3,4,6$ steps, respectively, with an independent random phase per sequence. Holding a symbol fixed changes temporal dependence while retaining the channel of S1.

\emph{Denoising (D).} We adapted four Donoho--Johnstone signals~\cite{r2dj}. DB, DP, DH and DD denote Blocks, Bumps, HeaviSine and Doppler. We used 12-point windows with stride 16 from a standardized grid of 2,048 values. Independent Gaussian noise of standard deviation $1/7$ corrupted the input. The target was the clean window. Preliminary estimates of persistence and concentration on the \emph{targets} informed the selection of families O and D, including the stride for D. We had no trained messages for these new settings.

\emph{Electrocardiogram prediction (E).} We used the first stored channel of all 48 MIT-BIH Arrhythmia Database records~\cite{r2mit,r2mitpaper,r2phys}. It was MLII in 45 records and V5 in records 102, 104 and 114. We averaged successive groups of 10 or 30 samples at 360~Hz (E10 or E30), standardized each downsampled record and predicted the next sample. The training and evaluation pools had disjoint records. Records 201 and 202, from one participant, fell in different pools. The split therefore supports a recording-level comparison only. The objective was waveform prediction. We did not use diagnostic labels.

\emph{Sparse innovations (V).} Motivated by the sparse-process models of~\cite{unserI,unserII}, we held the autoregressive coefficient at $a=0.85$ and changed the probability of an innovation. With independent $b_t\sim\mathrm{Bernoulli}(p)$ and $g_t\sim\mathcal N(0,1)$ we generated
\begin{equation}
x_t=a x_{t-1}+b_tg_t\sqrt{(1-a^2)/p}.
\label{eq:r2v}
\end{equation}
V50, V20 and V05 used $p=0.50,0.20,0.05$, respectively. After 64 warm-up steps from zero, the network estimated 12 clean values from observations with the same additive noise level as in family D. Here $p$ controls the incidence of innovations while their unconditional variance stays fixed. On a step without an innovation the state still decays.

\subsection{Which choices enter each test}

We fixed all predictions before running the compressed link. For each pair and budget the primary menu comprised $U$, $R$ and \Cp{}. The 24-, 36- and 48-bit budgets gave 2,592 records. The two smallest task MSEs were distinguishable on 2,413 records under the paired two-standard-error rule. The formula (F1) abstained when its two lowest predicted errors differed by less than 5\% of the smaller one. A zero or nonfinite minimum also led to abstention. Of the distinguishable records, 618 were abstentions. The remaining 1,795 formed the pooled Q1 denominator. A record counts once per budget, so these fractions describe decisions on repeated measurements of the same networks.

F1 uses only persistence, change concentration and budget. Replay $M$ uses the actual messages. In this round both methods predicted the winning \emph{scheme}. The task evaluation still selected the configuration of \Cp{} by task error on the calibration data. The prediction and evaluation could consequently refer to different configurations within that scheme.

\subsection{Where prediction broke down}

\Fail{} \textbf{Q1.} The preregistered requirement was at least 90\% pooled accuracy and at least 80\% in every testable family. Pooled accuracy was 69.19\% (Table~\ref{tab:r2pool}). Four families were testable, exceeding the required minimum of three. In the ECG family abstentions exceeded half the distinguishable records. The family criterion was therefore unevaluable there. Its 63 decisions still contributed to pooled accuracy.

\Fail{} \textbf{Q2a and Q2b.} On the four new families, F1 had to match or exceed the better simple rule (Q2a) and beat it by at least five percentage points (Q2b). On the same 1,280 distinguishable decisions F1 was correct 731 times (57.1\%), the two-line rule 800 times (62.5\%) and always choosing $R$ 643 times (50.2\%). The difference from the better rule was $-5.39$ percentage points.

\Fail{} \textbf{Q3.} The criterion for $M$ was at least 95\% at \emph{each} budget across all five families. At 24, 36 and 48 bits, respectively, it achieved 747/832 (89.8\%), 624/797 (78.3\%) and 674/784 (86.0\%). This test included records on which F1 abstained. A tie in the replay prediction would have counted as a miss. None occurred.

\Desc{} The two extremes conceal the difficulty of the intermediate settings. F1 was correct on 99.2\% of its distinguishable decisions in S and on 133/134 in V05. Its performance deteriorated on oversampled equalization, Blocks, Bumps and V20 (Table~\ref{tab:r2task}). In O4, $U$ won 93 of 131 distinguishable comparisons. The two-line rule could choose a trigger or residual coding, so it missed every such win by direct uniform quantization. F1 could select $U$, yet it was correct on only 43/109 decisions in O4.

\Post{} M chose incorrectly on 368 of the 2,413 distinguishable records across all five families. For these errors, the median excess task MSE relative to the measured minimum was 7.5\% (interquartile range 3--17\%). For F1's 549 errors across the four new families, the median was 21\% (interquartile range 9--76\%). These summaries use different sets of errors and are unpaired.

\subsection{Which predictions survived}

\Pass{} \textbf{Q4.} In the standard tasks at 24 bits, both the fraction of raw F1 choices of \Cp{} and the fraction of strict task wins by \Cp{} had to be at most 5\%. Both were 0/240. This test kept all pairs, including abstentions and indistinguishable task comparisons.

\Pass{} \textbf{Q5a.} Across $L=2,3,4,6$, median message persistence had to rise strictly for each cell type. The GRU medians were 0.525, 0.698, 0.768 and 0.853. The LSTM medians were 0.476, 0.668, 0.729 and 0.812. At 36 bits the Spearman correlation between $L$ and the task MSE of $R$ minus that of \Cp{} had to reach 0.5 in each architecture. It reached 0.657 and 0.780, respectively, with 96 pairs each. This trend does not locate a crossover for an individual pair.

\Pass{} \textbf{Q5b.} As $p$ fell from 0.50 through 0.20 to 0.05, median concentration had to be nondecreasing with a strict endpoint difference in each architecture. The medians were 0.1659, 0.7368 and 1.0000 in GRUs and 0.2225, 1.0000 and 1.0000 in LSTMs. Before clipping, they were 0.1659, 0.7368 and 3.1036, and 0.2225, 1.1260 and 4.6883. The cap explains the LSTM tie.

\Pass{} \textbf{Q6.} After sealing the main scores, we calibrated the stopping rule within each setting and cell type on the 12 even-indexed pairs and tested it on the 12 odd-indexed pairs. In each of two 24-bit comparisons against $U$, at least half of 432 test pairs had to stop early and at most 21 could stop early and choose incorrectly. The error ceiling applied separately against the reserved reference (stream~91202) and the main evaluation (stream~9). The six-send fixed rule gave 361 early stops and no observed early errors. The three-send fixed rule gave 409 early stops and one early error. Both references identified the same error, an O4 LSTM that selected $U$ before any probe. The per-group probability bound of $1/13$ applies to the reserved reference. We read the full reference for every pair to verify the choices, so the stopping fractions do not measure computation saved in this study.

\Desc{} \textbf{Q7 and secondary menus.} Appendix~\ref{app:r2} reports the error of F1 relative to message replay by setting, architecture, budget and scheme. It also records rank correlations by family, the 12-bit comparisons and the menu with timing free. No pass criterion applied to those comparisons.

\subsection{Scope of the independent checks}

The audit recomputed the scores of all 864 pairs. It independently implemented the compressed links for all 768 non-ECG pairs, using the frozen input generators after checking them against separate implementations. The largest relative difference in task MSE was $6\times10^{-11}$. Amendment N2 restricted the ECG audit to training-pool waveforms, metadata and archived outputs. The audit verified the ECG scores from the archived block arrays. It did not independently regenerate the held-out ECG messages, compressed links or stopping probes. Appendix~\ref{app:r2} records the timing of N2 and the other procedural qualifications.

\section{Explaining the Misses and Revising the Predictor}\label{sec:revisions}
\subsection{Which choices did replay miss?}
\label{sec:r2miss}

\Post{} After the failed tests, X.~Yang asked whether factors omitted from the comparison could explain the errors. We examined the misses without first imposing a cutoff on the predicted gap. The analysis was exploratory and in sample. It covers the 768 non-ECG pairs in round two. In the original evaluation, replay $M$ missed 312 of 2,182 decisions for which the two lowest task errors could be distinguished.

\emph{The trigger configuration.} The task evaluation optimized the trigger configuration on calibration-task MSE. Replay optimized it on message MSE. Of the 2,182 distinguishable records, the allocations differed on 453 (about 21\%). Replay chose correctly on 89.6\% of records with the same allocation and on 70.9\% with different allocations. Among 130 cases in which the trigger won but replay selected another scheme, 97 had different allocations. This discrepancy arose from the design. We subsequently evaluated the trigger using the configuration selected by message replay. The additional task evaluations covered 472 records including unresolved cases. The median increase in the trigger's task MSE relative to the task-calibrated allocation was 11.5\%. The number of distinguishable outcomes changed to 2,191, and the number of misses fell from 312 to 241. The reduction of 71 is a net difference across analyses. It cannot be interpreted as a count of individually corrected decisions. Under these two scoring conventions the hit rate rose from 85.7\% to 89.0\% for $M$ and from 67.4\% to 69.4\% for v0.1. These retrospective rates refer to the non-ECG analysis. Q1 conditions on a decision and includes ECG.

\emph{Small differences.} For replay, we defined the margin $\gamma_M$ as the second-smallest predicted message MSE divided by the smallest, less one. Under the matched configuration, 218 misses occurred at $\gamma_M<0.20$. Replay was correct on 74.0\% of decisions in this range. At $\gamma_M\geq0.20$, which covered 1,351 decisions (62\%), accuracy reached 98.3\%. Mean excess task loss was 4.11\% below this cutoff and .30\% at or above it. Appendix~\ref{app:r2} reports the finer bins. We chose the 20\% cutoff after inspecting the round-two results and fixed it before round three.

\emph{Large differences.} Even with the same trigger configuration, 23 misses remained at $\gamma_M\geq0.20$. Of these, 18 occurred in oversampled equalization. In 16 of the 23, the disagreement was between U and R. Matching the trigger therefore left a separate question. When the predicted errors are far apart, how can the receiver still favor the scheme with greater message error? We return to this question after the prospective test.

\subsection{Version 0.2 retains a choice even for a close prediction}
\label{sec:formula02}
The failures in Round~2 raised two separate questions. Can we estimate
message distortion more accurately for a non-Gaussian signal? Even if
we can, how much evidence separates the two leading schemes? Version~0.2
(V2) returns a score for each scheme, the minimum-score choice, and the
relative margin
\begin{equation}
  \gamma = \frac{F_{(2)}}{F_{(1)}}-1 ,
  \qquad F_{(1)}\leq F_{(2)}\leq F_{(3)} ,
  \label{eq:v2margin}
\end{equation}
where the $F_{(i)}$ are the ordered predictions of message MSE.
A small margin flags a close choice. The flag leaves the recommendation
in place. The margin measures separation between scores. It does not
estimate the probability that the recommendation is correct.

V2 measures the quantization error of U directly on the natural messages.
For R it propagates a distribution of reconstruction errors from one
step to the next. It approximates the initial error by a Gaussian,
treats the next innovation as independent of the preceding error, and
uses the same 400 empirical innovation quantiles at every step.
For \Cp{} it replays the trigger on the recorded messages, retaining
the selected transmission count, bit depth and threshold for use on
the link. None of these calculations uses the receiver or the task
loss. Appendix~\ref{app:formula02} gives the recursion, the effect of
clipping the predictor coefficient, and the four data streams.

\subsection{Choosing the margin threshold on the development data}
\label{sec:v2development}
\Post{} We examined v0.2 on both completed rounds before specifying
the next test. Table~\ref{tab:v2development} pools 24, 36, and 48 bits
and excludes the ECG settings. Matching the trigger configurations
in Round~2 can change the task error of the trigger and can
also change whether the winner was distinguishable. Consequently the
two Round~2 analyses have different denominators. Round~1 has no
corresponding matched evaluation.

\begin{table}[t]
\centering
\caption{Development results for V2. All entries are post hoc and in
sample. The last two columns use $\gamma\geq 0.20$.}
\label{tab:v2development}
\footnotesize
\setlength{\tabcolsep}{3pt}
\begin{tabular}{@{}lrrr@{}}
\toprule
Evaluation & Correct overall & Correct at or above & Coverage\\
\midrule
Round 2, matched & $1{,}930/2{,}191$ & $1{,}272/1{,}297$ & 59\%\\
                 & 88.1\% & 98.1\% & \\
Round 1, original & $2{,}260/2{,}317$ & $2{,}141/2{,}151$ & 93\%\\
                  & 97.5\% & 99.5\% & \\
\bottomrule
\end{tabular}
\end{table}

\Post{} The fraction of distinguishable cases above the cut varied
substantially between rounds. On the matched Round~2 data, increasing
the cut from 10\% to 30\% raised accuracy in the retained group from
94.8\% to 98.8\%, while its share fell from 75\% to 47\%.
We selected 20\% after inspecting this trade-off and fixed it in the
Round~3 design before training. The predictor itself accepts a threshold
as an argument. The Round~3 design also specified how to evaluate the
cost of following its recommendation below the threshold.

\section{Round Three Tests Formula v0.2 on 1,296 New Network Pairs}
\label{sec:r3}

Does the gap between the two smallest predicted message errors tell us
when the choice will be reliable? We fixed the predictor, the 20\% gap
threshold and the decision criteria before training. We evaluated two
cohorts separately. Only the cohort with new tasks tested generalization
beyond the settings used to develop version 0.2 (V2).

\subsection{Cohorts and execution}

The primary cohort comprised 528 pairs in 11 new settings. The two
chaotic systems required one-step prediction. The other four families
required denoising of oscillatory autoregressions, first-order processes
with non-Gaussian innovations, random telegraph signals or piecewise
functions. Some changes were modest. B61 changed the parameters of a
sparse-innovation process, and Ramp and Cusp changed the test functions
in an existing windowing protocol. The replication cohort comprised
768 pairs in the 16 non-ECG settings of round two. We replaced the
network seeds, data streams and Mackey--Glass window bank. The ECG
settings remained outside the independent data audit under amendment N2
and were excluded by design. Appendix~\ref{app:r3} gives the generators
and results by setting.

Each setting used 24 GRU pairs and 24 LSTM pairs. Each module had ten
units. We trained through the unquantized scalar link for 3,000 updates
with batches of 64 sequences of length 12. All pairs completed training.
None met the degeneracy criterion or had validation MSE at least as
large as the target variance. We retained every pair.

Amendment R1 preceded data generation. It retained the two fixed
triggers in the software checks, linked the existing numerical checks
to the unchanged routines without rerunning them, and excluded incidental
outputs of the earlier routines from scoring. It also specified the
descriptive task loss per unit of message error. The registered comparison
used only U, R and \Cp{} with 24, 36 or 48 bits. This round did not test
early stopping.

For every pair and budget, the prediction record fixed the number of
transmissions, bits per transmission and threshold for \Cp{}. The
evaluated link used precisely this configuration on all 3,888 records.
The separately calibrated trigger that minimized task MSE on stream~1
entered only a descriptive comparison. Full replay M and V2 selected
identical trigger configurations throughout. For each pair we evaluated
all budgets and schemes on the same 16,384 sequences from stream~9.
We called the winner distinguishable when the two lowest task MSEs differed
by more than twice the paired standard error of their difference across
64 blocks of 256 sequences.

The audit reproduced all predictions from natural streams before the
compressed links ran. It used the frozen signal generators and formula
code with independently implemented forward passes and coding routines.
The subsequent audit independently evaluated all four link variants,
including the calibration comparator, and scored the predictions.
Across all 3,888 records, the winning scheme, resolution indicator and
hit indicator agreed exactly. The maximum relative discrepancy in task
MSE was $10^{-10}$. The audit checked the chosen calibration settings
and their errors without checking every candidate in the search.

\subsection{Registered tests}

A hit means selecting the scheme with the smallest measured task MSE.
A large gap means that the second smallest predicted message error is
at least 1.2 times the smallest. Otherwise we report a close call and
still make a choice. For T1 a family needed at least 30 distinguishable
large-gap records, with at least three eligible families required for
a cohort decision. All five new families and all four replication
families were eligible. Table~\ref{tab:r3tests} gives both decisions
for every criterion.

\Fail{} \emph{T1, new tasks.}
The large-gap hit rate missed both the pooled and family requirements.
All 63 misses came from the random telegraph family
(Table~\ref{tab:r3family}). When the probability of a sign change was
0.1 (G10), V2 hit on 15 of 74 records. At probability 0.3 (G30),
it hit on 65 of 69. The respective miss counts were 59 and four.
The audit reports that replay M and V2 made identical choices on the 143 records in the combined family, giving both a hit rate of 55.9\%.
In all 59 G10 misses, both predictors chose R, which minimized message
error. Of the seven misses at 24 bits, \Cp{} had the lowest task MSE in six and U in one. U had the lowest task MSE in all 39 misses at 36 bits and all 13 at 48 bits.
\Post{} Excluding G10 after observing the results leaves 1,023 hits in
1,027 distinguishable large-gap records in the primary cohort. This
comparison leaves the primary verdict unchanged.

\begin{figure}[!t]
\centering\includegraphics[width=.99\columnwidth]{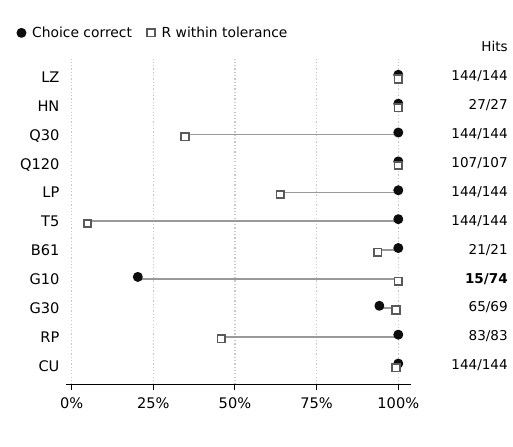}
\caption{Two distinct criteria on the new tasks. Circles show V2 hits among distinguishable large-gap records (counts at right). Squares show R estimates within a factor of 1.2 of replay among all records. T5 on the axis denotes Student's $t$ with five degrees of freedom. Source data are the by-setting scores in the Round~3 R1 Stage~3 package.}\label{fig:choice}
\end{figure}

\Fail{} \emph{T5, new tasks.}
The prediction record already documented this failure before any
compressed-link outcome was available. T5 compares the V2 estimate
of R's message MSE with its replay value. The accepted ratio lies in
$[1/1.2,1.2]$, including both endpoints. Only 76.5\% of new records
fell in that interval.
Four new settings fell below 85\% by this metric. The fractions within tolerance were 4.9\% for Student's $t$ (T5), 34.7\% for Q30, 45.8\% for Ramp and 63.9\% for Laplace. One replication setting, V05, also fell below 85\% (76/144). The large-gap choices were correct in all 144 cases apiece for Student's $t$, Q30 and Laplace (Fig.~\ref{fig:choice}).
\Desc{} The distinction between estimating a loss and choosing a scheme
is particularly clear for Student's $t$ innovations. Only 7 of 144
estimates met the numerical tolerance, yet all 144 choices had large
gaps and were correct. In G10, all 144 estimates met the tolerance,
yet V2 frequently selected the wrong scheme.

\Pass{} \emph{T2, T3a and T3b.}
Large gaps covered 75.5\% of distinguishable records on new tasks and 60.5\%
in replication. For the remaining 357 and 853 records, respectively,
we measured the selected task MSE relative to the best task MSE,
minus one. Mean costs were 6.5\% and 3.8\%. Retaining the two
highest-ranked options included the winner on 96.6\% and 95.9\%
of close calls. \Desc{} V2 chose the winner on 74.2\% and 76.4\%
of close calls, respectively. The median cost was zero in each cohort.
The 90th percentiles were 11.3\% and 9.6\%. A modest mean could
mask costly decisions in a single setting. For G10 the mean on
41 close calls was 41.3\%.

\Pass{} \emph{T4 and T6.}
Across distinguishable records, V2 and M hit on 89.4\% and 90.3\% of new
cases, respectively, and on 89.4\% and 90.1\% of replication cases.
The strongest simple comparator in each cohort was F1, version 0.1
forced to choose its minimum even where its original rule abstained.
F1, always choosing R, and choosing \Cp{} if the near-zero fraction
reached 0.60 and R otherwise scored 76.0\%, 72.3\% and 74.4\% on new
tasks. The corresponding replication rates were 70.3\%, 62.7\% and
69.9\%.

\Pass{} \emph{Replication.}
The replication cohort also met T1 and T5, completing all seven
requirements. The predictor thus met every criterion on fresh seeds in
these familiar settings. Two failures remain in the primary test. We kept
the trained pairs, settings, cutoffs and predictor fixed throughout.
All 1,296 pairs are now development data.

\section{When Does Message Error Mislead?}\label{sec:limits}
Two discrepancies call for different explanations. In one, a formula misestimates the distortion produced by a known encoder. In the other, replay measures distortion accurately and still selects the wrong encoder. The first can be investigated on recorded messages. The second requires information about the receiver. All mechanism analyses in this section are \emph{post hoc and in sample}. The separate descriptive quantity specified in amendment R1 is identified below.

\subsection{Why the residual formula underestimates distortion}
\Post{} We examined four pairs in each of 14 settings, varying one approximation at a time between replay and the formula. Both residual diagnostics used natural messages from streams 1, 2 and 8. We conducted them after fixing the prediction table and observing the T5 failure, before receiving the compressed-link results. The two samples comprised 56 and 108 pairs, respectively. The errors under investigation were underestimates. On Student's $t$, Laplace, sparse-innovation and Bernoulli--Gaussian inputs, replacing the empirical residual distribution by 400 quantiles accounted for almost all the discrepancy. Roughly the outer .2\% of changes lay beyond the representative points. Rare large innovations could drive the quantizer into overload. In the Student's $t$ setting the median ratio of predicted to replayed distortion was .67 overall and .79, .67 and .52 at two, three and four bits per step. In the low-frequency second-order process and Ramp, the stepwise independence approximation mattered most.

\Post{} A second in-sample comparison used four pairs in each of the 27 settings. Retaining all samples raised the proportion within a factor of 1.2 from 74\% to 91\% on new settings and from 96\% to 98\% on the replication settings. Adding one step of memory raised the former to 99\% but lowered the latter to 94\%. In Mackey--Glass (S3), the corresponding proportion fell from 100\% to 8\%. These subset rates have different denominators from criterion T5. Neither change was registered or tested on fresh data. Neither defines a new version of the predictor.

\subsection{Sensitivity to a perturbation at one step}
Section~\ref{sh:failure} reports the switch comparison and the observed boundary. The following diagnostic uses the same pooled large-gap replay sample as Table~\ref{tab:impact}.
\Post{} Could a designer measure a warning sign before committing to a codec? We perturbed a natural message at one step by one tenth of its natural scale and recorded the resulting change in the receiver's output. Repeating this across steps and sequences gives a sensitivity map $S$. We measured heterogeneity by $\operatorname{Var}(S)/\mathbb{E}[S]^2$. This requires additional receiver runs. It falls outside the message-only information set. Table~\ref{tab:warning} uses only the 1,021 pairs with at least one distinguishable record at a replay gap of 20\% or more. We counted each pair once and asked whether it had any misses on these records. We selected the bins after seeing the data.

\begin{table}[!t]
\centering
\caption{Sensitivity heterogeneity and at least one large-gap error. Post hoc, in sample. The unit is a network pair.}\label{tab:warning}
\footnotesize\setlength{\tabcolsep}{6pt}
\begin{tabular*}{.97\columnwidth}{@{\extracolsep{\fill}}lrrr@{}}
\toprule
Heterogeneity & Pairs & With a miss & Fraction\\
\midrule
$\leq .5$ & 761 & 9 & 1.2\%\\
$(.5,1]$ & 74 & 5 & 6.8\%\\
$(1,2]$ & 42 & 6 & 14.3\%\\
$(2,5]$ & 44 & 8 & 18.2\%\\
$>5$ & 100 & 46 & 46.0\%\\
\bottomrule
\end{tabular*}
\end{table}

\Post{} High heterogeneity also occurred in G30, where most large-gap choices were correct. Using the map to predict the relative damage of errors flagged 54 of M's 93 large-gap misses but did not discriminate reliably among cases within G10. Weighting errors by sensitivity increased the number of correct G10 decisions from 15 to 43 on the 74 G10 records with a large V2 gap while worsening performance on several other tasks. The in-sample comparisons establish neither a reliable warning threshold nor a correction.

\subsection{Controlled variation of switching frequency}
The prospective test on new networks appears in Section~\ref{sec:r4}. Appendix~\ref{app:r4} separates the registered tests from the descriptive comparisons by switching probability and noise level.

\section{Additional Discussion of the Earlier Studies}\label{sec:discussion}

\subsection{What counts as a gain?}
A good predictor of the winner can have little value if a single code already performs well. In the original direct-coding study, individualized selection reduced mean task loss by about .034\% relative to one choice per group. With a different charged menu, fitting delayed responses improved on contemporaneous gains by .325\% in a targeted replication on 80 pairs. This gain did not transfer to 400 further pairs. The controls and the unchanged denominators are given in Appendices~\ref{mainres}--\ref{fresh}. Similarly, in Round~1 a simple two-line rule captured much of the benefit of replay. Selection accuracy, excess loss and the cost of obtaining measurements answer separate questions.

The stopping experiments have a narrower use. In the first round the descriptive error counts were consistent with the stated bounds. In the second the rule passed the registered limits for both menus. These checks concern the joint event of an early decision and an error against the specified reference. They do not certify a zero conditional error rate, cover the three-way menu or resolve the G10 failure.

\subsection{Memory, timing and practical use}
On the main permutation task, one plausible explanation for greater damage in receiver-dependent networks is that the receiver must obtain the context over the link. In sender-dependent networks the sender might retain it for the final readout. We did not test this explanation or infer the labels without exchanges. A memory measure may predict susceptibility to compression while leaving the preferred policy unchanged. For the scalar tasks, the message itself is observable even when a unique assignment of memory is out of reach. We therefore treat the move from persistent to changing messages as a way to organize comparisons. The observed associations do not establish a causal chain from an internal location of memory to an optimal encoder.

\subsection{A change in the answer and a loss of accuracy}
Let $A$ and $A_q$ be the events that the original and modified answers are correct. The loss of accuracy is exactly
\begin{equation}
 \Pr(A)-\Pr(A_q)=\Pr(A\cap A_q^c)-\Pr(A^c\cap A_q).
\end{equation}
Even if the fraction of changed answers is known, it can include both directions and changes between wrong answers. S2 measures one direction of a particular donor exchange. A quantizer perturbs the receiver in a different way. Likewise, in~\eqref{eqdec} the squared output change leaves a term involving the target. This distinction links the two studies without assuming that their interventions are equivalent.

\subsection{Compression damage and policy choice}
\emph{Compression damage.} The exchange label separated more from less vulnerable networks in all three main-task architectures. S2-P1 failed in all three S2 architectures. Task, exchange time and readout changed together, so the S2 result cannot isolate which change mattered.

\emph{Policy choice.} In Stage CG, adding type to architecture changed $0/530$ choices under the recorded rule. Two small groups inherited a choice. The rule therefore stopped before a new-model comparison. The result leaves open what a different policy menu or decision rule would do.

Of 375 networks compared on the Stage B envelope, 345 were GRUs. At a preset threshold the gain survived in the 203 GRUs that met the budget, but only 212 of 530 networks were comparable. Stage C recovered coverage by changing the unit of transmission. The contrast between FBK-LSTM and LSTM against U2 depends on charging for locations. Width and feedback also differ, so this comparison cannot isolate a causal effect of feedback.

\subsection{Limits of the working-memory study}
The working-memory networks are small. Stage B did not evaluate vanilla RNNs. The small sign-test probabilities should be interpreted in light of cohort dependence. Traffic costs are simulated, the envelope uses accuracy to choose among settings, and calibrating thresholds from send counts still uses traffic from the evaluated model. Members of a cohort are partly dependent. One original prediction remains unresolved across cohorts. We report the main directional tests and the two primary-budget Stage C analyses. Additional descriptive breakdowns, including other budgets, precision schedules, joint necessity of frames, the reverse direction and S2 within-cell correlations, are outside the scope of this report.

\subsection{Receiver memory and policy choice}
An exchange measures the effect of replacing a particular prefix. A communication policy produces its own distribution of errors across time. A single exchange magnitude loses information about when an error entered the receiver, how long it persisted and how errors at separate times combined.

For example, if $e=\tilde z-z$ and there is no terminal override, the full linear displacement score is
\begin{equation}
 P_1(q)=T^{-1}\operatorname{tr}\!\left(G^\top G\,\rseE[ee^\top]\right).
\end{equation}
The receiver contributes inner products between its response columns. The policy supplies a second-moment matrix of message errors. The off-diagonal terms matter when errors at different times are correlated, as they can be with a held value. A scalar exchange score averages over a different perturbation distribution. A large response to one perturbation need not imply an advantage for a particular schedule.

Two practical consequences follow. First, score policies on their actual reconstructed sequences, including any terminal operation. Test the diagonal restriction and a single policy per group. In the targeted group, allowing delayed effects rescued odd-slot updates. In four transfer groups, uniform won every comparison. A high hit rate can obscure tiny task benefits or a constant winner. Second, report how silence is detected. An explicit per-step flag consumes half the scalar budget and much less of a wide vector budget. The scalar results do not revise the flag sensitivities in the vector experiment.

\subsection{What the original plan covered and what we tested}\label{sec:scope}
\emph{Tasks.} The plan listed five signal benchmarks and anticipated that four would admit comparisons with the permutation task. Separate studies examined nonlinear channel equalization, NARMA10, Mackey--Glass forecasting, five-tap finite impulse response filtering (FIR5) and a synthetic Wiener--Hammerstein cascade. None contributes evidence to Table~\ref{tab:rules}. The early scalar comparison in that table covered only Gaussian remote estimation. Link Phase and Round~2 now report the five signal tasks separately. Track~.94 and Track~.75 vary persistence, and Mean~.94 changes the target. With two cell families these give six groups within one benchmark.

\emph{Identification.} We originally sought to locate memory in the sender or receiver. We tested exchange forecasts and policy rankings. Neither establishes a unique division of labor.

\emph{Selective testing.} Every estimation pair faced all candidate policies. Selecting one group for replication did not screen individual networks. Separate simulations probed all networks for comparison but allowed a screening rule to use only selected probe results. The early comparison did not test a fixed probe budget. The subsequent Order K and Round~1 analyses address selective measurement on separate menus.

\subsection{Limits on interpretation}
Differences in inputs, readouts, quantizers and objectives preclude attributing the results to modularity or cell type alone. The original scalar estimation networks have a single learned route, short horizons, no feedback and training targets close to calibrated conditional means. The passive result does not extend directly to a final categorical choice, unobserved inputs to the receiver, shared noise, feedback or partially sampled biological activity.

All costs are simulated bits. Threshold computation, clocks, calibration, headers, channel loss, memory access and energy require separate accounting. The trigger protocols assume the selected update fits within its slot. On a fixed-width bus a stricter peak constraint could be decisive. The finite candidate menus leave out joint source--channel optimization.

Future tests should set practical loss margins before selecting groups. Individual thresholds with trial quotas on the vector task would directly address coverage.

\subsection{Reproducibility}
The initial remote estimation experiments include 480 initial pairs and two disjoint sets of 80 and 400 new pairs. Their records include weights, saved predictions, paired test blocks, a separate numerical implementation and the interval calculation for the counterexample. For these initial cohorts the local hashes support integrity checks. They do not supply independent timestamps. Stages C, CG and S2 are reported from their separate time-stamped working-memory records. The scalar experiments used newly trained networks.

\subsection{What the earlier experiments established}
\emph{What is visible?} Natural message changes helped identify necessary frames on permutations. The observations do not establish a unique division of labor.

\emph{What is predictable?} Natural messages and stepwise outputs ranked receiver-exchange effects accurately in the trained estimation pairs. Even an exact receiver response can leave the better policy unknown when the relationship to the target is hidden.

\emph{What improves communication?} With free timing, sending on change beat fixed-time delivery at the same precision in both studies. Against uniform delivery the outcome depended on the task and on what the link charged. Address costs reversed the elementwise comparison in ordinary LSTMs. The mean gain from individual schedule selection over a group policy was small. The gain over contemporaneous responses in one selected group did not transfer to the other five.

\section{Dated Records and Changes to the Protocol}\label{app:register}
The dates in Table~\ref{tab:hash} refer to the individual records. In each round a design preceded training and a second record froze predictions before compressed-link evaluation. Later amendments and audits retain their own dates. We developed the first formula after the first primary analysis and the second formula after the second round. Neither retrospective application constitutes an independent prediction. The records are e-mail timestamps with attachment digests, not a public preregistration repository.

The implementation and audit took place in separate sessions. The audits used independent forward, communication and scoring calculations within the scope documented for each round. They reused task generators to reproduce matched inputs and, where specified, the deposited formula routines. Independence applies to the checks described, not to every line of code. Verification against saved arrays differs from regenerating those arrays from weights.

\begin{table*}[!tp]
\centering
\caption{December 2026 records. The day and time are those of the e-mail in Pacific time. Each SHA-256 digest covers the named attachment, including its final line ending.}\label{tab:hash}
\setlength{\tabcolsep}{2pt}
\renewcommand{\arraystretch}{1.07}
\scriptsize
\begin{tabular*}{\textwidth}{@{\extracolsep{\fill}}lll@{}}
\toprule
Attachment filename & Day, time & SHA-256\\
\midrule
\texttt{RSE\_persistence\_prediction\_v1.txt} & 18 11:33 & \texttt{a412e211b3c0c99c589b0ab76530098c80d5f610b257c5e9a4a2044d110a40ec}\\
\texttt{RSE\_new\_network\_design\_v0.3.md} & 18 12:18 & \texttt{dd03b544914754144d7519246ba198ad4ab70c3632d7f4ae91b58dada7092233}\\
\texttt{RSE\_new\_network\_design\_v0.3\_amendment\_A1.md} & 18 13:04 & \texttt{bfef7c0eb5fd90c5ebb7286db5ec7e0e9b1742ebd6c6ca9a37abd842bfcb68bf}\\
\texttt{RSE\_new\_network\_design\_v0.3\_amendment\_A2.md} & 18 15:23 & \texttt{297097b6096a04c9bbe376e5e69337956465ba513489b9e639f83c720bedb3eb}\\
\texttt{RSE\_new\_network\_design\_v0.3\_amendment\_A3.md} & 18 19:27 & \texttt{eb62b35766eea3b53091e384abe6cb3e79bd58ed124b688c2676101d3000aca8}\\
\texttt{RSE\_new\_network\_design\_v0.3\_amendment\_A4.md} & 18 21:10 & \texttt{bf53987cdbd3853cfce35c00d8c79d55fbb6c65b90525c9643e2b609dc8a08fc}\\
\texttt{RSE\_new\_network\_second\_stamp\_record.md} & 19 00:24 & \texttt{cb67d4f8bb34ffee88b53fa56f7f87f077573c795b23fa127acb1657192c8e52}\\
\texttt{RSE\_new\_network\_design\_v0.3\_amendment\_A5.md} & 19 00:59 & \texttt{838baf26a9a2fff53e46b4bd90413314537d87c054fef012207c54f566a079e9}\\
\texttt{RSE\_new\_network\_stage3\_audit\_record.md} & 19 01:51 & \texttt{ea42dcfd6ceafc5d9a641453242c19012b78bd7b4424279f263ebf75a2ee46bb}\\
\texttt{RSE\_scheme\_boundary\_formulas\_v0.1.md} & 19 02:08 & \texttt{cad7a8ef363edd9046dd6e5e359d7c756d005100be1f5e04b47f35d44c4971f1}\\
\texttt{RSE\_scheme\_boundary\_formulas\_v0.1.py} & 19 02:08 & \texttt{80539dce1e019eddf8c4b6419f8c6d4c0bcacf8ca142787b268e36096b0d683b}\\
\texttt{RSE\_new\_network\_stage3B\_audit\_record.md} & 19 02:35 & \texttt{ea187fe3e24128aef6698427b691826da602ded14642191654ad847e4a515d90}\\
\texttt{RSE\_new\_task\_design\_v0.2.md} & 19 02:58 & \texttt{9e0307ecca3dd26606a4186f242198eedb6e6f27e688abfedd8fb8830c6674dd}\\
\texttt{RSE\_new\_task\_design\_v0.2\_amendment\_N1.md} & 19 07:57 & \texttt{a132891682a486a3f1376a51ad85792d2346891d3c0a134658e46d589a12373a}\\
\texttt{RSE\_new\_task\_stage0\_part1\_audit\_record.md} & 19 08:29 & \texttt{a8303b3ab5a80936d2331c522a6fba65fcab5d788f7277e41468f8d1004b96e9}\\
\texttt{RSE\_new\_task\_design\_v0.2\_amendment\_N2.md} & 19 08:51 & \texttt{ea472f59821d720f343561ed6f732cb55dde30a713f6098c0597cde18f6a7999}\\
\texttt{RSE\_new\_task\_stage0\_part2\_audit\_record.md} & 19 09:12 & \texttt{1e114f2c48568f881ec42dd6ccd9cac4fa72a60e39acbe2133c094d77c2fc88c}\\
\texttt{RSE\_new\_task\_stage1\_audit\_record.md} & 19 09:31 & \texttt{e8a904c49e629892acda788b53656c735b4918a63ecdac72d60dc6730500170d}\\
\texttt{RSE\_new\_task\_second\_stamp\_record.md} & 19 11:43 & \texttt{f53450e2e156d59d4bccb1249a5b643a5d161b895fcff513d30e4a3221b616cd}\\
\texttt{RSE\_new\_task\_stage3\_result\_record.md} & 19 11:58 & \texttt{7e285a2a7a51557fd292f1c943279f6a67d447b4e5432cdc8963a81fc5918eed}\\
\texttt{RSE\_new\_task\_final\_record.md} & 19 12:31 & \texttt{0030a22d23f225054bfd8284f3aabbc5cb13225be95bd1301f5b0a786bde47ba}\\
\texttt{RSE\_scheme\_boundary\_formulas\_v0.2.md} & 19 14:11 & \texttt{ceb419a05cea64f76c5e952d71ae3d06ea6daa3da1740dde42ed22992832b936}\\
\texttt{RSE\_scheme\_boundary\_formulas\_v0.2.py} & 19 14:11 & \texttt{94e303e576a93d18b299e091d9b13976557ec0cc6992383cef11c6c38498da8f}\\
\texttt{RSE\_round3\_design\_v0.1.md} & 19 14:18 & \texttt{0aedb9858d7026b3bb2b8fb78ed92ed5d76e35e15335d28304d39efeee01fb4c}\\
\texttt{RSE\_round3\_design\_v0.1\_amendment\_R1.md} & 19 14:29 & \texttt{4f5e89eaf78f5a6c667eae6839923ed4779a1f092495cd0990a8bf287c01f487}\\
\texttt{RSE\_round3\_stage0\_audit\_record.md} & 19 14:47 & \texttt{b4c7b3424e5519e49e4c492040d9f70e1c87929f478420123178fbb2ee878f10}\\
\texttt{RSE\_round3\_stage1\_audit\_record.md} & 19 15:13 & \texttt{86ade9dd864cb80135453ffb3958c8d6ca3f4b6e10b0117a3c7504b2e02158fe}\\
\texttt{RSE\_round3\_second\_stamp\_record.md} & 19 15:54 & \texttt{38e83f7dcb927ba3959ebc3b0bbbce05662316e4c895e0baf231c23f0a31f155}\\
\texttt{RSE\_round3\_result\_record.md} & 19 17:53 & \texttt{44bc947239a496b137a931062966978cd123fba74a806404243d7043b78353ea}\\
\midrule
\texttt{RSE\_scheme\_boundary\_formulas\_v0.3.md} & 20 14:06 & \texttt{79ab2f4df56134e6b12c442e0538f9ffd513e6ecdf3b988a7623dca856b4cf01}\\
\texttt{RSE\_round5\_design\_v0.1.md} & 20 14:06 & \texttt{bdc209e1a733f30ceca180ca89a879b6a9a63e84df330c9acf6403923032e9b3}\\
\texttt{RSE\_round5\_design\_v0.1\_amendment\_Z1.md} & 20 14:41 & \texttt{d3e985706ed3b499e9c703eada69327b93faf700885a70e314f6d48e3f6cc7f3}\\
\texttt{RSE\_round5\_stage0\_audit\_record.md} & 20 15:02 & \texttt{14a787a6639bf01db7803b29484a589e14a09beb361850306f352d351dacd00a}\\
\texttt{RSE\_round5\_stage1\_audit\_record.md} & 20 18:24 & \texttt{7e5682ca1540495ccc56e6d58e987428a594e6f04ff265d96336029503a19076}\\
\texttt{RSE\_round5\_second\_stamp\_record.md} & 20 19:14 & \texttt{8a4e52b81b317e92e1d69a6d653d53859291a3a308f17817f2d9ea06600d9d4d}\\
\texttt{RSE\_round5\_result\_record.md} & 20 19:46 & \texttt{ad1a1cd7cbc141a8ab628bd7e30f093ff2aae2190809a5f587fc94aa9f5ce62a}\\
\bottomrule
\end{tabular*}
\end{table*}

\emph{Round 1.} A1 changed the hold settings and added a transition family. A2 added the test of selective measurement. A3 resolved implementation choices and narrowed the statement about prior budgets. A4 and A5 changed the frozen code after training. The main scores were available before the separate stopping analysis. Appendix~\ref{app:r1} gives the scope of the changes and partial regeneration of the links.

\emph{Round 2.} N1 adapted the workflow to the new roster. N2 extended the deadline for the ECG component after the original omission condition had been met. The restriction on access to post-training ECG data limited the independent audit. Appendix~\ref{app:r2} specifies the split, timing and exceptions.

\emph{Round 3.} R1 clarified the distinction between implementation checks and research conditions, reuse of earlier numerical checks, incidental outputs from unchanged routines and the descriptive impact ratios. We used the configuration fixed by prediction for the measured trigger. The earlier task-calibrated alternative remained descriptive. No change followed the known numerical failure of T5. The settings, including the complete replication panel, are reported below.

\emph{Round 5.} Formula v0.3 and the design shared a time stamp. Z1 preceded training. The second time stamp fixed the predictions before evaluation. Appendix~\ref{app:r5} documents the checks and their limits.

\emph{A separate retrospective proposal.} Section~8 of the first-round design also proposed a check on earlier 80-dimensional permutation messages. It asked whether a larger mean correlation across consecutive frames predicted a greater C4 advantage over U2 within an architecture and whether that correlation was higher for FBK-LSTM than for LSTM. The group outcomes were already known. We have the plan but no results for this check, and assign it no verdict.

\section{Round One by Setting and Budget}\label{app:r1}

\subsection{Natural records and the 24-bit comparison}
\Desc{} Table~\ref{tab:r1groups} separates the input parameter from the median persistence of the message. For example, the two cells in Track .94 saw the same source law but produced different median message correlations. The scheme counts use all pairs. The two early-stop columns each use half of each group. This distinction also separates the calibrated \Cp{} comparison from the fixed-rule stopping experiment.

\begin{table*}[!tp]
\caption{Round one, descriptive results by group. The setting gives $r$ for Track and Mean4, $p$ for Hold and $c$ for Mix. Hold-type counts refer to natural messages. Winners minimize measured task MSE at 24 bits. Early stops concern the fixed six- or three-update trigger versus U on the test half of each group.}\label{tab:r1groups}
\centering\footnotesize
\begin{tabular*}{.98\textwidth}{@{\extracolsep{\fill}}lllrrrrrrrr@{}}
\toprule
& & & & \multicolumn{2}{c}{Natural messages} & \multicolumn{3}{c}{Winners among $N$} & \multicolumn{2}{c}{Early stops among $N/2$}\\
\cmidrule(lr){5-6}\cmidrule(lr){7-9}\cmidrule(l){10-11}
Group & Setting & Cell & $N$ & Median $\rho$ & Hold-type & U & R & \Cp{} & C6fix & C3fix\\
\midrule
A1 & Track 0.94 & GRU & 40 & 0.799911 & 0 & 0 & 40 & 0 & 14 & 20 \\
A2 & Track 0.94 & LSTM & 40 & 0.692203 & 0 & 0 & 40 & 0 & 5 & 20 \\
A3 & Track 0.75 & GRU & 40 & 0.619313 & 0 & 0 & 40 & 0 & 18 & 20 \\
A4 & Track 0.75 & LSTM & 40 & 0.511082 & 0 & 0 & 40 & 0 & 19 & 20 \\
A5 & Mean4 0.94 & GRU & 40 & 0.867178 & 0 & 0 & 40 & 0 & 16 & 19 \\
A6 & Mean4 0.94 & LSTM & 40 & 0.792503 & 0 & 0 & 40 & 0 & 13 & 20 \\
\midrule
B1 & Track 0.85 & GRU & 40 & 0.720644 & 0 & 0 & 40 & 0 & 2 & 20 \\
B2 & Track 0.85 & LSTM & 40 & 0.586535 & 0 & 0 & 40 & 0 & 19 & 20 \\
B3 & Mean4 0.75 & GRU & 40 & 0.821542 & 0 & 0 & 40 & 0 & 7 & 20 \\
B4 & Mean4 0.75 & LSTM & 40 & 0.740544 & 0 & 0 & 40 & 0 & 4 & 20 \\
\midrule
H1 & Hold 0.06 & GRU & 40 & 0.938212 & 40 & 0 & 0 & 40 & 20 & 20 \\
H2 & Hold 0.06 & LSTM & 40 & 0.925543 & 40 & 0 & 0 & 40 & 20 & 20 \\
H3 & Hold 0.15 & GRU & 40 & 0.850785 & 40 & 0 & 1 & 39 & 20 & 3 \\
H4 & Hold 0.15 & LSTM & 40 & 0.826088 & 40 & 0 & 2 & 38 & 20 & 2 \\
H5 & Hold 0.3 & GRU & 40 & 0.701282 & 39 & 18 & 22 & 0 & 20 & 20 \\
H6 & Hold 0.3 & LSTM & 40 & 0.668701 & 39 & 8 & 32 & 0 & 20 & 20 \\
\midrule
M1 & Mix 0.0 & GRU & 20 & 0.835058 & 0 & 0 & 20 & 0 & 10 & 10 \\
M2 & Mix 0.0 & LSTM & 20 & 0.796392 & 0 & 0 & 20 & 0 & 10 & 10 \\
M3 & Mix 0.25 & GRU & 20 & 0.866684 & 0 & 0 & 20 & 0 & 10 & 10 \\
M4 & Mix 0.25 & LSTM & 20 & 0.835773 & 0 & 0 & 20 & 0 & 10 & 10 \\
M5 & Mix 0.5 & GRU & 20 & 0.861339 & 0 & 0 & 20 & 0 & 10 & 10 \\
M6 & Mix 0.5 & LSTM & 20 & 0.834856 & 0 & 0 & 20 & 0 & 10 & 9 \\
M7 & Mix 0.75 & GRU & 20 & 0.873787 & 19 & 0 & 20 & 0 & 10 & 0 \\
M8 & Mix 0.75 & LSTM & 20 & 0.849620 & 20 & 0 & 20 & 0 & 10 & 1 \\
M9 & Mix 1.0 & GRU & 20 & 0.877164 & 20 & 0 & 1 & 19 & 10 & 7 \\
M10 & Mix 1.0 & LSTM & 20 & 0.856045 & 20 & 0 & 0 & 20 & 10 & 10 \\
\bottomrule
\end{tabular*}
\end{table*}

\Desc{} The drift associations in Table~\ref{tab:r1drift} use a within-group percentile bootstrap with 10,000 resamples of pairs. The same stratified procedure for Mix gave 95\% intervals of $[.8494,.8924]$, $[.8596,.9105]$ and $[.8815,.9206]$ for the associations with measured concentration at 24, 36 and 48 bits. In the drift sample the fitted crossings of $C[6]$ and U with increasing $\rho$ were .424695, .717111, .901621 and .952175 at 12, 24, 36 and 48 bits. The outer two were extrapolations. The 36-bit fitted crossing fell inside the sampled range even though no pair won.

\begin{table}[!t]
\caption{Descriptive drift results for P1. Spearman correlation of message persistence and free six-update gain. The final column averages the gain divided by the pair's U loss.}\label{tab:r1drift}
\centering\footnotesize
\setlength{\tabcolsep}{4pt}
\begin{tabular}{@{}lrrr@{}}
\toprule
Group & Corr. & 95\% interval & Rel. gain\\
\midrule
A1 & 0.9887 & [0.9614, 0.9962] & $+4.232\%$ \\
A2 & 0.9238 & [0.8136, 0.9681] & $-0.115\%$ \\
A3 & 0.9447 & [0.8539, 0.9789] & $-3.911\%$ \\
A4 & 0.9163 & [0.8328, 0.9502] & $-8.152\%$ \\
A5 & 0.9719 & [0.9282, 0.9872] & $+9.826\%$ \\
A6 & 0.9186 & [0.8136, 0.9645] & $+6.094\%$ \\
B1 & 0.9659 & [0.9141, 0.9838] & $-0.243\%$ \\
B2 & 0.8887 & [0.7572, 0.9496] & $-5.876\%$ \\
B3 & 0.8925 & [0.7394, 0.9663] & $+3.329\%$ \\
B4 & 0.8724 & [0.7450, 0.9421] & $+0.578\%$ \\
\bottomrule
\end{tabular}
\end{table}

\subsection{Losses, intervals and competing predictors}

\Desc{} Table~\ref{tab:r1interval} includes all common intervals and the individually selected interval. The table also distinguishes the mean loss of a fixed class from the mean of per-pair logarithmic gains. These two summaries can rank policies differently. For the charged trigger, mean gains over U in dB were positive at all three applicable budgets even though its arithmetic mean MSE was higher.

\begin{table*}[!t]
\caption{Round one. Mean task MSE over 840 pairs at equal bit budgets. Panel A gives P5 and the descriptive exact-match count. Panel B reports mean MSE and mean per-pair dB gain over U. The M row uses the stream-8 choice of class.}\label{tab:r1interval}
\centering\footnotesize
\begin{tabular*}{.97\textwidth}{@{\extracolsep{\fill}}lrrrrrrr@{}}
\toprule
A. Bits & Selected & $m=1$ & $m=2$ & $m=3$ & $m=4$ & $m=6$ & Exact matches\\
\midrule
12 & .346549 & .417504 & .353609 & .424878 & .528628 & .734518 & 749/840\\
24 & .222981 & .227178 & .286541 & .408538 & .525549 & .734434 & 822/840\\
36 & .166684 & .166684 & .281393 & .408263 & .525472 & .734434 & 840/840\\
48 & .148848 & .148848 & .281061 & .408248 & .525472 & .734434 & 840/840\\
\bottomrule
\end{tabular*}
\par\smallskip
\begin{tabular*}{.97\textwidth}{@{\extracolsep{\fill}}lrrrrrrrr@{}}
\toprule
B. Policy & \multicolumn{2}{c}{12 bits} & \multicolumn{2}{c}{24 bits} & \multicolumn{2}{c}{36 bits} & \multicolumn{2}{c}{48 bits}\\
\cmidrule(lr){2-3}\cmidrule(lr){4-5}\cmidrule(lr){6-7}\cmidrule(l){8-9}
 & MSE & dB & MSE & dB & MSE & dB & MSE & dB\\
\midrule
U & .417504 & 0 & .227178 & 0 & .166684 & 0 & .148848 & 0\\
R & .318327 & $+1.358$ & .204595 & $+.726$ & .168575 & $-.302$ & .155052 & $-1.590$\\
\Cf{} & .243054 & $+3.506$ & .172952 & $+3.638$ & .153568 & $+3.014$ & .146536 & $+1.588$\\
\Cp{} & --- & --- & .243054 & $+.260$ & .172952 & $+.628$ & .153829 & $+.031$\\
$C[6]$ & .257224 & $+2.769$ & .184023 & $+3.240$ & .176607 & $+1.705$ & .176207 & $-1.138$\\
$C[3]$ & --- & --- & .327480 & $-1.181$ & --- & --- & --- & ---\\
M selection & .3183679 & --- & .1950092 & --- & .1575066 & --- & .1469407 & ---\\
\bottomrule
\end{tabular*}
\end{table*}

\Desc{} The unquantized mean task MSE on stream 1 was .14212849. For each pair we computed $10\log_{10}(L_U/L_{\mathrm{Cp}})$, then repeated the calculation after subtracting the pair's unquantized loss from both terms. The latter averages were $-.83174$, $-.99389$ and $-2.68616$ dB at 24, 36 and 48 bits. When either adjusted term was nonpositive, we omitted that logarithm alone. This affected 35 pairs at 48 bits and none at 24 or 36 bits.

\Desc{} The two-way P9b comparison gave M and G 428/440 correct decisions each. Excluding indistinguishable pairs gave AR 239/416, RC 386/416, M 414/416 and G 414/416. Table~\ref{tab:r1select} reports the distinct choice among scheme classes.

\begin{table}[!t]
\caption{Round one selection counts. Only M on distinguishable cases at 24 and 36 bits carried the P9a threshold. G uses natural outputs. At 12 bits only U and R were available.}\label{tab:r1select}
\centering\footnotesize
\setlength{\tabcolsep}{4pt}
\begin{tabular}{@{}lrrrr@{}}
\toprule
 & \multicolumn{2}{c}{All 840} & \multicolumn{2}{c}{Distinguishable}\\
\cmidrule(lr){2-3}\cmidrule(l){4-5}
Bits & M & G & M & G\\
\midrule
12&839&840&839/840&840/840\\
24&794&814&760/770&768/770\\
36&809&804&769/779&767/779\\
48&812&812&760/768&760/768\\
\bottomrule
\end{tabular}
\end{table}

\subsection{Howe event-count baselines and difference coding}

\Desc{} Our two adaptations of the event-count idea used the 24-bit budget. We found a threshold $\theta_k$ on four-bit standardized traces with a zero cache and no quota when estimating the event count. We sought a mean of $k$ events and otherwise used the smallest threshold with mean at most $k$. Because a change in the threshold also changes the cache, total counts need not be monotone. The approved implementation searched exact breakpoints.

For $k=6,3$, respectively, the correlations of $-\theta_k$ with the tuned trigger's measured gain were .96104 and .80925, compared with .76706 and .90457 for $\rho$. The corresponding areas under the receiver operating characteristic curve were .99642 and .99143 for $-\theta_k$, and .98624 and .91347 for $\rho$. In the second adaptation we deployed the threshold with the quota and forced final updates restored. Its mean MSE was .1943763 versus .1840226 for tuned $C[6]$, and .3507614 versus .3274796 for tuned $C[3]$. Identifying which pairs favor an update scheme and choosing a threshold for transmission are different decisions.

\Desc{} D2 quantized the standardized message minus the previous reconstruction at two bits per step, starting at zero. Its scales were set sequentially on calibration traces in closed loop. Its mean task MSE was .2127985. The free $C[6]$ beat D2 in 400 pairs and lost in 440. The charged $C[3]$ beat D2 in 170 and lost in 670. The rank correlation of persistence with $L_{\mathrm{D2}}-L_{C[6]}$ was .485736.

\subsection{Probe allocation and stopping}

\Desc{} Table~\ref{tab:r1probe} compares allocations. Matching the order list by size gave 309 free-menu pairs and 188 paid-menu pairs. The gap lists used the smallest absolute forecast gaps, with G normalized by natural output variance. The direction rule probed all predicted trigger wins. Equal allocation spread the order list's total number of sequences over all pairs. The order and gap lists differed by one correct choice under M on the free menu, within the ancillary 1\% expectation. The paid menu had no registered pass criterion. At 24 bits, C6fix and C3fix had mean MSEs of .191895 and .395502, respectively. All three paid-menu errors of M without probing occurred at order 12. Removing indistinguishable cases on the free menu left one error among 524 lower-order pairs and five of six errors at order 12. This sensitivity analysis does not alter the P10a decision.

\begin{table}[!t]
\caption{Round one probe allocation. Numbers correct among 840 pairs for each fixed-trigger comparison with U. The primary P10 tests used the free menu and M.}\label{tab:r1probe}
\centering\footnotesize
\setlength{\tabcolsep}{4pt}
\begin{tabular}{@{}lrrrr@{}}
\toprule
 & \multicolumn{2}{c}{C6fix} & \multicolumn{2}{c}{C3fix}\\
\cmidrule(lr){2-3}\cmidrule(l){4-5}
Allocation & M & G & M & G\\
\midrule
None &827&827&837&835\\
Order &825&821&834&833\\
M gap &826&826&833&834\\
G gap &826&826&833&834\\
Random &828&829&834&832\\
Direction &826&828&834&834\\
Equal &819&819&832&832\\
All &826&826&833&833\\
\bottomrule
\end{tabular}
\end{table}

\Desc{} At 0, 64, 256 and 1,024 probe sequences the numbers stopping were 192, 45, 34 and 66 on the free menu and 287, 9, 22 and 43 on the paid menu. The remaining 83 and 59 decisions required full verification. Counting 8,192 sequences for those decisions yields nominal workloads of 22.1\% and 15.5\% of exhaustive probing. We also evaluated the reference on all early stops to check the rule, so these percentages describe a prospective workload. \Post{} Among the continued decisions, choosing by the full reference still disagreed with stream 9 in seven free and three paid cases.

\subsection{Amendments and verification}

A1 replaced the original Hold probabilities $.05,.10,.25$ after earlier work had covered similar conditions, and added Mix. A2 recorded the pre-existing Order K study and specified the probe test. A3 limited the claim of previously untested budgets to the twelve-step scalar link. Other budgets had already been studied on the permutation networks. A3 also restricted AR and RC to their existing binary proxies and specified the fixed rules for P10. The design's separate proposal to examine persistence in earlier vector models was outside the prospective scoring.

After training, the original Lloyd--Max iteration reached its limit. A4 retained the initial values and updates, accepting a maximum change below $5\times10^{-14}$ or, at iteration 300,000, below $10^{-9}$. The 5- and 6-bit codebooks stopped by the original tolerance. The 7- and 8-bit codebooks used the second test. An earlier ideal-model reference table contained a less converged eight-bit codebook. It supplied motivation only. The training input copy updated the manifest reference without changing weights.

After the compressed runs, the stopping code requested an incomplete block. A5 obtained 4,096 sequences on stream 91201 and retained the first 1,024, passed arrays with the required leading dimension to the unchanged stopping formula, and required locking choices before obtaining the reference for every test pair. The primary scores became available before this separate stopping analysis ran. The formula, nodes and primary decision criteria were unchanged.

The audit independently rescored all registered decisions from saved results. It used the same task generators for matched inputs and separate forward and coding implementations to check every sixth pair (140 pairs covering all 26 groups). The maximum absolute discrepancy across 6,020 comparisons was $1.8\times10^{-11}$. This check did not cover the other 700 transmission runs or the two event-count baselines. The audit checked only the no-probe, order and full-probe methods among the eight allocation strategies. A separate reconstruction of the stopping decisions from the saved probe arrays matched all 840 locked decisions. The underlying probe and reference arrays were not regenerated from weights.

\section{Round Two by Setting and Budget}\label{app:r2}

\subsection{Task generation and data separation}

We numbered the settings from zero in the order of Table~\ref{tab:r2task}. For setting $i$ and within-group index $j=0,\ldots,23$, the network seed was $261219000000+1000g+j$, where $g=2i$ for GRU and $2i+1$ for LSTM. The data key comprised 917628, this seed and the stream number. For S3, a bank for each stream contained 256 histories with 512 windows per history. Each network sampled with replacement. The bank key comprised 261219 and the stream number, with 100 reserved for training. Stream~0 supplied validation.

For oversampled equalization, independent equiprobable symbols $a_k$ took values in $\{-3,-1,1,3\}$. Each sequence drew $\phi$ uniformly from $\{0,\ldots,L-1\}$. We set $s_j=a_{\lfloor(j+\phi)/L\rfloor}$ for $j=0,\ldots,20$. The ten-tap channel, nonlinear distortion and noise level were those of S1. We divided both the noisy input and the target $s_7,\ldots,s_{18}$ by $\sqrt{5}$.

For the denoising settings, we evaluated the four functions at $t_i=i/2048$, $i=1,\ldots,2048$. For Blocks and Bumps the knots were
\[
\begin{split}
u={}&(.10,.13,.15,.23,.25,.40,\\
    &\phantom{(}.44,.65,.76,.78,.81).
\end{split}
\]
Blocks sums $h_j[1+\operatorname{sgn}(t-u_j)]/2$ with heights
\[
\begin{split}
h={}&(4,-5,3,-4,5,-4.2,\\
    &\phantom{(}2.1,4.3,-3.1,2.1,-4.2).
\end{split}
\]
Our Bumps implementation sums $q_j(1+|t-u_j|/w_j)^{-4}$ with
\[
\begin{split}
q={}&(4,5,3,4,5,4.2,2.1,4.3,3.1,5.1,4.2),\\
w={}&(.005,.005,.006,.01,.01,.03,\\
    &\phantom{(}.01,.01,.005,.008,.005).
\end{split}
\]
HeaviSine was $4\sin(4\pi t)-\operatorname{sgn}(t-.3)-\operatorname{sgn}(.72-t)$ and Doppler was $\sqrt{t(1-t)}\sin(2.1\pi/(t+.05))$. Each function was centered and scaled to unit variance over its grid. We sampled the starting index uniformly from the valid windows.

For ECG we sorted the record identifiers and assigned the odd \emph{positions} to training, including validation and software checks. For each of the remaining 24 records, we formed seven consecutive equal segments after downsampling and recordwise standardization. In order, they supplied streams 1, 2, 7, 8, 9, 91201 and 91202. We discarded incomplete averaging groups and unused trailing samples. We sampled a record uniformly, then a valid starting index uniformly. A window of 13 values had to lie wholly in its segment. The input comprised its first 12 values and the target its last 12. The segments share the normalization of the parent record.

\subsection{Amendments and verification}

N1 preceded training. It changed the roster and the software that routed tasks, preserved the numerical routines, separated ECG acquisition from the other tasks and specified what to do about ties, abstentions, untestable families and clipped concentration. It also defined the descriptive tables and the lock on test choices before reference access.

The original ECG exclusion condition in N1 had already been met when N2 changed the deadline. At 08:45 Pacific time on December 19, 2026, the 768 non-ECG pairs had been delivered for checking and the ECG files were still unavailable. The non-ECG training and validation results were known. No study-stream forecasts or compressed scores were available, and ECG training had not begun. N2 extended the cutoff to 23:59 that day. The recorded data manifest was complete at 08:57:02. We retained the ECG family. The auditor independently checked the training-side decoder and validation results. The held-out waveform restriction and its consequences are described in Appendix~\ref{sec:r2}.

The execution workspace was restored from archived files between prediction and scoring. The registered hashes matched the release records, and the 6,912 rows of predictions agreed with their counterparts in the scored table. The audit used the locked formula file to verify the predictions from natural statistics. Independent scoring from the stored ECG blocks subsequently resolved an initial gap in the checks of paired standard errors. The audit verified the non-ECG links without retraining the networks.

\subsection{Detailed results}

\Desc{} Table~\ref{tab:r2task} separates the settings underlying Q1--Q3 and Q6. The two columns for each stopping comparison report the GRU and LSTM counts separately. For the six-send comparison, 132, 42, 115 and 72 pairs stopped with 0, 64, 256 and 1,024 probe sequences, respectively. The other 71 used the full 8,192-sequence reference. The corresponding five counts for the three-send comparison were 317, 23, 37, 32 and 23. Of the choices deferred to the reference, 9 and 5 disagreed with stream~9 in the two comparisons. These deferred choices fall outside Q6.

\Desc{} Table~\ref{tab:r2menu} includes both timing conventions. At 12 paid bits the trigger has no payload. The two-line rule is inapplicable to hold-type pairs on that menu. For free timing, F1 used the charged trigger formula with 12 extra bits. We retained negative correlations at the predictor input. For the 19 pairs with negative correlation, the numbers of distinct task winners at 12, 24, 36 and 48 bits were 19, 17, 17 and 14 with timing charged and 14, 2, 9 and 8 with timing free. None of these sets contained an F1 decision after abstentions.

\Desc{} Q7 concerns errors on the message itself. For each scheme we compared the F1 estimate $F$ with the replay distortion $D$ using $d=(F-D)/D$. Each method used its own selected split for \Cp{}. All cells in Tables~\ref{tab:r2dev12} and~\ref{tab:r2dev36} contained 24 pairs, with no zero replay errors. Table~\ref{tab:r2rank} gives the associated rank correlations. In the sparse family these correlations were negative for \Cp{} at all three primary budgets, even though V05 alone gave a high hit rate for the winning scheme.

\begin{table*}[!t]
\caption{Round two by setting. Paid task winners and prediction hits at 24, 36 and 48 bits pooled, with early stops at 24 bits.}
\label{tab:r2task}
\centering\footnotesize
\setlength{\tabcolsep}{4.4pt}
\begin{tabular}{@{}lrrrrrrrrrrrr@{}}
\toprule
& & \multicolumn{3}{c}{Task wins} & \multicolumn{4}{c}{Correct choices} & \multicolumn{2}{c}{Six sends} & \multicolumn{2}{c}{Three sends}\\
\cmidrule(lr){3-5}\cmidrule(lr){6-9}\cmidrule(lr){10-11}\cmidrule(lr){12-13}
Setting & Resolved & U & R & \Cp{} & F1 & M & Two-line & Always R & GRU & LSTM & GRU & LSTM\\
\midrule
S1 & 123 & 36 & 86 & 1 & 12/13 & 102 & 86 & 86 & 12 & 12 & 12 & 12\\
S2 & 109 & 6 & 103 & 0 & 70/71 & 106 & 103 & 103 & 12 & 12 & 12 & 12\\
S3 & 144 & 4 & 140 & 0 & 141/143 & 141 & 140 & 140 & 9 & 9 & 12 & 12\\
S4 & 144 & 0 & 144 & 0 & 144/144 & 144 & 144 & 144 & 5 & 11 & 12 & 12\\
S5 & 144 & 0 & 144 & 0 & 144/144 & 144 & 144 & 144 & 12 & 12 & 12 & 12\\
O2 & 144 & 64 & 69 & 11 & 47/113 & 120 & 69 & 69 & 12 & 11 & 12 & 12\\
O3 & 140 & 76 & 51 & 13 & 22/109 & 105 & 51 & 51 & 11 & 11 & 12 & 12\\
O4 & 131 & 93 & 9 & 29 & 43/109 & 83 & 9 & 9 & 10 & 9 & 12 & 12\\
O6 & 134 & 89 & 1 & 44 & 29/94 & 96 & 15 & 1 & 12 & 11 & 12 & 12\\
DB & 133 & 99 & 5 & 29 & 22/83 & 109 & 29 & 5 & 12 & 12 & 8 & 10\\
DP & 127 & 5 & 61 & 61 & 5/65 & 39 & 59 & 61 & 12 & 12 & 12 & 12\\
DH & 144 & 0 & 144 & 0 & 144/144 & 144 & 144 & 144 & 12 & 12 & 11 & 5\\
DD & 144 & 1 & 143 & 0 & 132/140 & 143 & 143 & 143 & 12 & 10 & 12 & 12\\
E10 & 91 & 10 & 81 & 0 & 2/27 & 39 & 81 & 81 & 0 & 0 & 12 & 12\\
E30 & 140 & 6 & 134 & 0 & 0/36 & 136 & 134 & 134 & 2 & 0 & 12 & 12\\
V50 & 144 & 0 & 144 & 0 & 123/127 & 144 & 144 & 144 & 12 & 12 & 12 & 12\\
V20 & 135 & 49 & 74 & 12 & 29/99 & 110 & 74 & 74 & 12 & 12 & 4 & 11\\
V05 & 142 & 0 & 2 & 140 & 133/134 & 140 & 140 & 2 & 12 & 12 & 12 & 12\\
\bottomrule
\end{tabular}
\par\smallskip\begin{minipage}{.97\linewidth}\footnotesize Resolved comparisons have a distinguishable task winner. F1 reports hits over decisions after abstentions. The other rules use all resolved comparisons. Each early-stop column has 12 test pairs per row. The only early error occurred in O4, LSTM, three sends, against both references.\end{minipage}
\end{table*}

\begin{table*}[!t]
\caption{Round two by menu. Correct decisions over eligible records.}
\label{tab:r2menu}
\centering\footnotesize
\setlength{\tabcolsep}{5.25pt}
\begin{tabular}{@{}lrrrrrrr@{}}
\toprule
Timing & Bits & Resolved & F1 & M & G & Two-line & Always R\\
\midrule
Paid & 12 & 848 & 385/627 & 693/848 & 713/848 & 503/746 & 556/848\\
Paid & 24 & 832 & 381/584 & 747/832 & 765/832 & 588/832 & 541/832\\
Paid & 36 & 797 & 422/591 & 624/797 & 640/797 & 569/797 & 505/797\\
Paid & 48 & 784 & 439/620 & 674/784 & 684/784 & 552/784 & 489/784\\
Free & 12 & 803 & 591/658 & -- & -- & 274/803 & 171/803\\
Free & 24 & 745 & 553/631 & -- & -- & 371/745 & 274/745\\
Free & 36 & 760 & 639/689 & -- & -- & 513/760 & 410/760\\
Free & 48 & 722 & 525/549 & -- & -- & 562/722 & 470/722\\
\bottomrule
\end{tabular}
\par\smallskip\begin{minipage}{.97\linewidth}\footnotesize Each row starts with 864 pairs. G uses the estimated linear response. Dashes indicate methods omitted from this menu. The 12-bit rows and the free-timing menu were descriptive only.\end{minipage}
\end{table*}

\begin{table*}[!t]
\caption{Q7. Spearman correlations of formula and replay message errors, by family and budget.}
\label{tab:r2rank}
\centering\footnotesize
\setlength{\tabcolsep}{5.25pt}
\begin{tabular}{@{}lrrrrrrrr@{}}
\toprule
 & & \multicolumn{4}{c}{R} & \multicolumn{3}{c}{\Cp{}}\\
\cmidrule(lr){3-6}\cmidrule(lr){7-9}
Family & Pairs & 12 & 24 & 36 & 48 & 24 & 36 & 48\\
\midrule
S & 240 & $0.4778$ & $0.4746$ & $0.8700$ & $0.9483$ & $0.5656$ & $0.1146$ & $0.6022$\\
O & 192 & $0.4195$ & $0.6684$ & $0.8999$ & $0.8899$ & $0.6886$ & $0.6690$ & $0.7593$\\
D & 192 & $0.9842$ & $0.9427$ & $0.8150$ & $0.7489$ & $0.9749$ & $0.8945$ & $0.7056$\\
E & 96 & $0.4251$ & $-0.4747$ & $-0.4157$ & $-0.3702$ & $0.1804$ & $0.3194$ & $0.3685$\\
V & 144 & $0.8187$ & $0.8645$ & $0.8708$ & $0.7920$ & $-0.2609$ & $-0.6035$ & $-0.7043$\\
\bottomrule
\end{tabular}
\par\smallskip\begin{minipage}{.97\linewidth}\footnotesize For U the predictor is constant at a given budget, so all rank correlations for U are undefined. The charged trigger is unavailable at 12 bits.\end{minipage}
\end{table*}

\begin{table*}[!t]
\caption{Q7 at 12 and 24 bits. Median signed relative deviation / median absolute relative deviation (24 pairs per cell).}
\label{tab:r2dev12}
\centering\footnotesize
\setlength{\tabcolsep}{4pt}
\begin{tabular}{@{}llrrrrr@{}}
\toprule
 & & \multicolumn{2}{c}{12 bits} & \multicolumn{3}{c}{24 bits}\\
\cmidrule(lr){3-4}\cmidrule(lr){5-7}
Setting & Cell & U & R & U & R & \Cp{}\\
\midrule
S1 & GRU & $0.3300/0.3300$ & $0.3671/0.3671$ & $0.4332/0.4332$ & $0.7011/0.7011$ & $0.3155/0.3155$\\
S1 & LSTM & $0.4866/0.4866$ & $0.4994/0.4994$ & $0.7070/0.7070$ & $0.7668/0.7668$ & $0.4430/0.4430$\\
S2 & GRU & $0.2414/0.2414$ & $0.3099/0.3099$ & $0.2475/0.2475$ & $0.3156/0.3156$ & $0.2402/0.2402$\\
S2 & LSTM & $0.3204/0.3204$ & $0.3475/0.3475$ & $0.3492/0.3492$ & $0.4063/0.4063$ & $0.3188/0.3188$\\
S3 & GRU & $0.3286/0.3286$ & $0.1026/0.1026$ & $0.1683/0.1683$ & $0.1128/0.1128$ & $0.1469/0.1469$\\
S3 & LSTM & $0.3012/0.3012$ & $0.1562/0.1562$ & $0.1883/0.1883$ & $0.1112/0.1112$ & $0.0552/0.1010$\\
S4 & GRU & $-0.0249/0.0249$ & $-0.1694/0.1694$ & $-0.0417/0.0417$ & $-0.1341/0.1341$ & $-0.1459/0.1459$\\
S4 & LSTM & $-0.0444/0.0444$ & $-0.1185/0.1185$ & $-0.0865/0.0865$ & $-0.1011/0.1011$ & $-0.0862/0.0862$\\
S5 & GRU & $0.1864/0.1864$ & $0.1806/0.1806$ & $0.2653/0.2653$ & $0.2505/0.2505$ & $0.3551/0.3551$\\
S5 & LSTM & $0.2445/0.2445$ & $0.2070/0.2070$ & $0.2799/0.2799$ & $0.2248/0.2248$ & $0.2514/0.2514$\\
O2 & GRU & $0.5559/0.5559$ & $0.2826/0.2826$ & $1.1879/1.1879$ & $0.2589/0.2589$ & $1.0696/1.0696$\\
O2 & LSTM & $0.6036/0.6036$ & $0.2159/0.2159$ & $1.2983/1.2983$ & $0.1568/0.1568$ & $1.8515/1.8515$\\
O3 & GRU & $0.5074/0.5074$ & $0.0220/0.0314$ & $1.6620/1.6620$ & $0.1688/0.1688$ & $1.9291/1.9291$\\
O3 & LSTM & $0.4369/0.4369$ & $-0.0072/0.0334$ & $1.4118/1.4118$ & $0.1020/0.1020$ & $1.9602/1.9602$\\
O4 & GRU & $0.4344/0.4344$ & $-0.0532/0.0574$ & $1.6803/1.6803$ & $0.0668/0.0668$ & $1.8109/1.8109$\\
O4 & LSTM & $0.5535/0.5535$ & $-0.0240/0.0275$ & $1.2173/1.2173$ & $0.0587/0.0587$ & $1.5686/1.5686$\\
O6 & GRU & $0.4580/0.4580$ & $-0.1448/0.1448$ & $2.1502/2.1502$ & $-0.0877/0.0921$ & $1.9911/1.9911$\\
O6 & LSTM & $0.4430/0.4430$ & $-0.0797/0.0797$ & $1.5399/1.5399$ & $-0.0275/0.0341$ & $1.3773/1.3773$\\
DB & GRU & $0.2492/0.2492$ & $-0.1458/0.1458$ & $0.3894/0.3894$ & $-0.1198/0.1198$ & $0.3026/0.3026$\\
DB & LSTM & $0.0786/0.0850$ & $-0.1462/0.1462$ & $0.3554/0.3554$ & $-0.1253/0.1253$ & $0.2758/0.2758$\\
DP & GRU & $-0.3713/0.3713$ & $-0.4216/0.4216$ & $-0.5573/0.5573$ & $-0.5625/0.5625$ & $-0.4693/0.4693$\\
DP & LSTM & $-0.3032/0.3032$ & $-0.3758/0.3758$ & $-0.4931/0.4931$ & $-0.4733/0.4733$ & $-0.4207/0.4207$\\
DH & GRU & $0.4712/0.4712$ & $0.2204/0.2204$ & $0.4390/0.4390$ & $0.0535/0.0699$ & $-0.1269/0.1269$\\
DH & LSTM & $0.3514/0.3514$ & $0.2017/0.2017$ & $0.4497/0.4497$ & $0.1114/0.1114$ & $-0.1228/0.1228$\\
DD & GRU & $0.4863/0.4863$ & $0.0997/0.0997$ & $0.3308/0.3308$ & $0.0739/0.0739$ & $-0.3048/0.3048$\\
DD & LSTM & $0.3935/0.3935$ & $0.0808/0.0808$ & $0.2565/0.2565$ & $0.0720/0.0720$ & $-0.3186/0.3186$\\
E10 & GRU & $-0.2846/0.2846$ & $-0.2521/0.2521$ & $-0.4248/0.4248$ & $-0.4321/0.4321$ & $-0.4447/0.4447$\\
E10 & LSTM & $-0.4209/0.4209$ & $-0.4502/0.4502$ & $-0.5814/0.5814$ & $-0.5848/0.5848$ & $0.0634/0.1630$\\
E30 & GRU & $-0.2105/0.2105$ & $-0.1689/0.1689$ & $-0.4216/0.4216$ & $-0.3603/0.3603$ & $-0.2936/0.2936$\\
E30 & LSTM & $-0.1944/0.1944$ & $-0.1569/0.1569$ & $-0.4111/0.4111$ & $-0.3368/0.3368$ & $-0.3371/0.3371$\\
V50 & GRU & $-0.1079/0.1079$ & $-0.1984/0.1984$ & $-0.1621/0.1621$ & $-0.2259/0.2259$ & $-0.1262/0.1262$\\
V50 & LSTM & $-0.1184/0.1184$ & $-0.1615/0.1615$ & $-0.1911/0.1911$ & $-0.2131/0.2131$ & $-0.1343/0.1343$\\
V20 & GRU & $-0.2863/0.2863$ & $-0.2537/0.2537$ & $-0.3682/0.3682$ & $-0.2783/0.2783$ & $-0.2356/0.2356$\\
V20 & LSTM & $-0.3206/0.3206$ & $-0.2086/0.2086$ & $-0.4226/0.4226$ & $-0.2573/0.2573$ & $-0.4372/0.4372$\\
V05 & GRU & $-0.5560/0.5560$ & $-0.4860/0.4860$ & $-0.6714/0.6714$ & $-0.5819/0.5819$ & $-0.7163/0.7163$\\
V05 & LSTM & $-0.5793/0.5793$ & $-0.4732/0.4732$ & $-0.7051/0.7051$ & $-0.6104/0.6104$ & $-0.6134/0.6134$\\
\bottomrule
\end{tabular}
\par\smallskip\begin{minipage}{.97\linewidth}\footnotesize Values are fractions. A negative first entry indicates underestimation of the replay distortion. Each scheme uses its own reference distortion.\end{minipage}
\end{table*}

\begin{table*}[!t]
\caption{Q7 at 36 and 48 bits. Median signed relative deviation / median absolute relative deviation (24 pairs per cell).}
\label{tab:r2dev36}
\centering\footnotesize
\setlength{\tabcolsep}{4pt}
\begin{tabular}{@{}llrrrrrr@{}}
\toprule
 & & \multicolumn{3}{c}{36 bits} & \multicolumn{3}{c}{48 bits}\\
\cmidrule(lr){3-5}\cmidrule(lr){6-8}
Setting & Cell & U & R & \Cp{} & U & R & \Cp{}\\
\midrule
S1 & GRU & $0.2076/0.2076$ & $0.2736/0.2736$ & $0.3530/0.3530$ & $0.1845/0.1845$ & $0.1775/0.1775$ & $0.3128/0.3128$\\
S1 & LSTM & $0.2115/0.2115$ & $0.2128/0.2128$ & $0.5627/0.5627$ & $0.1837/0.1837$ & $0.1872/0.1872$ & $0.3839/0.3839$\\
S2 & GRU & $0.1225/0.1225$ & $0.1170/0.1170$ & $0.2295/0.2295$ & $0.1389/0.1389$ & $0.1703/0.1703$ & $0.1941/0.1941$\\
S2 & LSTM & $0.1422/0.1422$ & $0.1289/0.1289$ & $0.2985/0.2985$ & $0.1639/0.1639$ & $0.1754/0.1754$ & $0.3372/0.3372$\\
S3 & GRU & $0.1858/0.1858$ & $0.0449/0.0532$ & $0.1382/0.1451$ & $0.1601/0.1601$ & $0.1689/0.1689$ & $0.2650/0.2650$\\
S3 & LSTM & $0.1674/0.1674$ & $0.0354/0.0354$ & $0.0621/0.0747$ & $0.1397/0.1397$ & $0.1438/0.1438$ & $0.2374/0.2374$\\
S4 & GRU & $-0.0533/0.0533$ & $-0.0700/0.0700$ & $-0.1274/0.1274$ & $-0.0668/0.0668$ & $-0.0008/0.0167$ & $-0.1669/0.1669$\\
S4 & LSTM & $-0.1213/0.1213$ & $-0.0607/0.0607$ & $-0.0388/0.0617$ & $-0.1615/0.1615$ & $-0.0220/0.0241$ & $-0.1815/0.1815$\\
S5 & GRU & $0.1560/0.1560$ & $0.1597/0.1597$ & $0.2536/0.2536$ & $0.1377/0.1377$ & $0.1438/0.1438$ & $0.1097/0.1097$\\
S5 & LSTM & $0.1503/0.1503$ & $0.1597/0.1597$ & $0.2504/0.2504$ & $0.1434/0.1434$ & $0.1404/0.1404$ & $0.1526/0.1526$\\
O2 & GRU & $0.2554/0.2554$ & $0.4237/0.4237$ & $1.1684/1.1684$ & $0.1859/0.1859$ & $0.3658/0.3658$ & $0.4413/0.4413$\\
O2 & LSTM & $0.5031/0.5031$ & $0.4616/0.4616$ & $1.3445/1.3445$ & $0.1692/0.1692$ & $0.3543/0.3543$ & $0.6087/0.6087$\\
O3 & GRU & $0.4115/0.4115$ & $0.3585/0.3585$ & $0.5545/0.5545$ & $0.1816/0.1816$ & $1.0949/1.0949$ & $-0.0402/0.0884$\\
O3 & LSTM & $0.3320/0.3320$ & $0.2965/0.2965$ & $0.4028/0.4028$ & $0.1752/0.1873$ & $0.8291/0.8291$ & $-0.1334/0.1819$\\
O4 & GRU & $0.3290/0.3290$ & $0.1979/0.1979$ & $0.2978/0.3044$ & $0.1997/0.1997$ & $0.6216/0.6216$ & $-0.1752/0.1752$\\
O4 & LSTM & $0.2678/0.2678$ & $0.1349/0.1349$ & $0.2042/0.2134$ & $0.1998/0.1998$ & $0.4916/0.4916$ & $-0.2333/0.2333$\\
O6 & GRU & $0.4392/0.4392$ & $-0.0010/0.0429$ & $0.2705/0.2993$ & $0.1442/0.1442$ & $0.1279/0.1279$ & $-0.0673/0.2199$\\
O6 & LSTM & $0.5005/0.5005$ & $-0.0158/0.0394$ & $0.1511/0.3147$ & $0.1443/0.1531$ & $0.1110/0.1553$ & $-0.3111/0.3999$\\
DB & GRU & $0.1462/0.1462$ & $-0.0295/0.0295$ & $0.1227/0.2123$ & $0.0514/0.0514$ & $0.2400/0.2400$ & $0.0261/0.2318$\\
DB & LSTM & $0.1719/0.1719$ & $-0.0772/0.0772$ & $-0.0785/0.2547$ & $0.0559/0.1067$ & $0.1163/0.1636$ & $-0.3657/0.3657$\\
DP & GRU & $-0.7895/0.7895$ & $-0.7283/0.7283$ & $-0.7416/0.7416$ & $-0.8749/0.8749$ & $-0.8568/0.8568$ & $-0.8470/0.8470$\\
DP & LSTM & $-0.7393/0.7393$ & $-0.6604/0.6604$ & $-0.6949/0.6949$ & $-0.8281/0.8281$ & $-0.7990/0.7990$ & $-0.8166/0.8166$\\
DH & GRU & $0.1164/0.1164$ & $-0.1581/0.1581$ & $-0.0743/0.0907$ & $0.2193/0.2193$ & $-0.2323/0.2323$ & $0.0416/0.0687$\\
DH & LSTM & $0.0841/0.0841$ & $-0.1712/0.1712$ & $-0.0242/0.0882$ & $0.1666/0.1666$ & $-0.2591/0.2591$ & $0.0221/0.0264$\\
DD & GRU & $0.0859/0.0859$ & $0.2132/0.2132$ & $-0.4606/0.4606$ & $0.1845/0.1845$ & $0.7818/0.7818$ & $-0.3069/0.3069$\\
DD & LSTM & $0.1101/0.1101$ & $0.2179/0.2179$ & $-0.4322/0.4322$ & $0.1550/0.1550$ & $0.8053/0.8053$ & $-0.2683/0.2683$\\
E10 & GRU & $-0.6011/0.6011$ & $-0.6265/0.6265$ & $-0.6423/0.6423$ & $-0.7601/0.7601$ & $-0.7837/0.7837$ & $-0.7680/0.7680$\\
E10 & LSTM & $-0.7339/0.7339$ & $-0.7359/0.7359$ & $-0.2776/0.2776$ & $-0.8407/0.8407$ & $-0.8469/0.8469$ & $-0.5538/0.5538$\\
E30 & GRU & $-0.6105/0.6105$ & $-0.5613/0.5613$ & $-0.5260/0.5260$ & $-0.7853/0.7853$ & $-0.7416/0.7416$ & $-0.6996/0.7630$\\
E30 & LSTM & $-0.6102/0.6102$ & $-0.5123/0.5123$ & $-0.5646/0.5646$ & $-0.7890/0.7890$ & $-0.6936/0.6936$ & $-0.7145/0.7145$\\
V50 & GRU & $-0.2172/0.2172$ & $-0.2073/0.2073$ & $-0.0898/0.0898$ & $-0.2772/0.2772$ & $-0.0767/0.0767$ & $0.0662/0.0672$\\
V50 & LSTM & $-0.2596/0.2596$ & $-0.2246/0.2246$ & $-0.1535/0.1535$ & $-0.3378/0.3378$ & $-0.1743/0.1743$ & $-0.0476/0.0537$\\
V20 & GRU & $-0.4862/0.4862$ & $-0.3094/0.3094$ & $-0.5011/0.5011$ & $-0.6137/0.6137$ & $-0.3190/0.3190$ & $-0.6934/0.6934$\\
V20 & LSTM & $-0.5658/0.5658$ & $-0.3603/0.3603$ & $-0.7854/0.7854$ & $-0.7090/0.7090$ & $-0.4684/0.4684$ & $-0.9080/0.9080$\\
V05 & GRU & $-0.7968/0.7968$ & $-0.6576/0.6576$ & $-0.9005/0.9005$ & $-0.8939/0.8939$ & $-0.7227/0.7227$ & $-0.9789/0.9789$\\
V05 & LSTM & $-0.8341/0.8341$ & $-0.7349/0.7349$ & $-0.9083/0.9083$ & $-0.9236/0.9236$ & $-0.8273/0.8273$ & $-0.9660/0.9660$\\
\bottomrule
\end{tabular}
\par\smallskip\begin{minipage}{.97\linewidth}\footnotesize Values are fractions. A negative first entry indicates underestimation of the replay distortion. Each scheme uses its own reference distortion.\end{minipage}
\end{table*}

\subsection{Matched allocations and the cost of a miss}
\Post{} The retrospective analysis excluded ECG and did not abstain. Under the original allocation rule, replay and the linear-response predictor G chose different schemes in only 42 of the 2,182 distinguishable records. G hit on 86.8\% under that rule and 90.0\% using the trigger allocation from replay in the evaluation. The matched evaluation used this same reference for all predictors. It did not deploy a separate allocation implied by each formula.

\Post{} Under the matched evaluation, the hit rate of replay increased from 31\% to 63\% on Bumps, from 63\% to 73\% on O4 and from 72\% to 82\% on O6. Mean excess task loss fell from 3.0\% to 1.8\% overall. The dependence on the replay margin appears in Table~\ref{tab:r2missbins}. Records share networks across budgets, so we report counts without treating each record as an independent trial.
\begin{table}[!t]
\centering
\caption{Round two, matched configuration. Replay margin and task choice on non-ECG pairs. Post hoc, in sample.}\label{tab:r2missbins}
\footnotesize
\begin{tabular*}{.93\columnwidth}{@{\extracolsep{\fill}}lrr@{}}
\toprule
Margin (\%) & Records & Replay hit rate (\%)\\
\midrule
Below 5 & 276 & 58.7\\
5 to 10 & 210 & 81.4\\
10 to 20 & 354 & 81.6\\
20 to 50 & 571 & 96.1\\
Above 50 & 780 & 99.9\\
\bottomrule
\end{tabular*}
\end{table}

\Post{} Relative to U, the median excess task loss per unit of message error was .99 for R (quartiles .91 and 1.09) and 1.04 for the trigger (.96 and 1.14). The R ratio reached 1.33 for O4 and 1.39 for O6, and the trigger ratio was .83 for Bumps. On a base-two logarithmic scale, the reported standard deviation of the R ratio was .43 within settings and .26 between settings. In a separate comparison using the original configuration, a linear response adjustment left the O4 ratio at 1.33 and changed the Bumps ratio from .78 to .80.

\Post{} We examined concentration in time, serial dependence, overlap with large changes, position within the sequence and alignment with message values. The reported within-setting rank correlations with damage were no larger than .27. The largest 5\% of errors accounted for 59\% of total error under R and 21\% under U. In the original comparison, only 16 of 2,182 records had a natural loss above 5\% of the target variance. Replay hit rates were 86.6\% for GRUs and 84.8\% for LSTMs. These checks did not establish an explanation for the oversampled equalization exceptions.

\section{Round Three Generators and Results by Setting}
\label{app:r3}

\subsection{Data generation}

The replication settings follow round two. We index them in the order
S1, S2, S3, S4, S5, O2, O3, O4, O6, DB, DP, DH, DD, V50, V20, V05,
followed by LZ, HN, Q30, Q120, LP, T5, B61, G10, G30, RP and CU.
These are signal task codes. The code T5 in this list denotes Student's
$t$ innovations, whereas criterion T5 assesses numerical accuracy.
For index $i$ starting at zero, cell indicator $c=0$ for GRU and $1$
for LSTM, and $j=0,\ldots,23$, the seed was
$261220000000+1000(2i+c)+j$. Stream $d$ used the key
$[917628,\mathrm{seed},d]$. Window banks used $[261220,d]$ for
Mackey--Glass, with a third entry of 1 for Lorenz or 2 for H\'enon.
The bank indices for training and validation were 100 and 0.

\emph{Chaotic prediction.}
Each stream supplied a bank of 256 histories with 512 windows
per history. We sampled windows with replacement. Inputs and targets
were the first and last 12 entries of each 13-value window.
For Lorenz (LZ) we integrated
\[
 \dot{x}=10(y-x),\quad \dot{y}=x(28-z)-y,\quad
 \dot{z}=xy-\tfrac83 z
\]
by fourth-order Runge--Kutta with step 0.01. Independent standard
normal offsets perturbed the initial state $(1,1,21)$. We discarded
2,000 steps, then recorded 524 values of $x/8$ at intervals of ten
steps. For H\'enon (HN) the recursion was
$x_{n+1}=1-1.4x_n^2+0.3x_{n-1}$. We drew both initial values
independently and uniformly on $(-0.1,0.1)$, discarded 1,000 steps
and retained 524 consecutive values of $(x-0.25)/0.7$.

\emph{Autoregressive denoising.}
Each process started at zero with 64 burn-in steps. The 12 observations
contained independent Gaussian noise of standard deviation $1/7$.
Targets were clean states. For Q30 and Q120 we used
\begin{align*}
 z_t&=a_1z_{t-1}+a_2z_{t-2}+s g_t,\\
 a_1&=2r\cos\omega,\qquad a_2=-r^2,\qquad r=0.9,\\
 s^2&=\frac{(1+a_2)\big[(1-a_2)^2-a_1^2\big]}{1-a_2},
\end{align*}
with standard normal $g_t$ and angular frequencies $\pi/6$ and
$2\pi/3$, respectively. For LP, T5 and B61, set
$z_t=\rho z_{t-1}+\sqrt{1-\rho^2}\,v_t$. LP and T5 used $\rho=0.85$
and, respectively, standard Laplace draws divided by $\sqrt{2}$ and
Student's $t$ draws with five degrees of freedom multiplied by
$\sqrt{3/5}$. B61 used $\rho=0.6$ and $v_t=b_tg_t/\sqrt{0.1}$, with
an independent Bernoulli indicator $b_t$ of probability 0.1.

\emph{Telegraph and piecewise denoising.}
The telegraph state began at either sign of unity with equal
probability. It changed sign independently at each subsequent step
with probability 0.1 (G10) or 0.3 (G30). The observation noise was
Gaussian with standard deviation 0.5. The Ramp (RP) and Cusp (CU)
functions were $t-\mathbf{1}\{t\geq0.37\}$ and $\sqrt{|t-0.37|}$
on $t=i/2048$ for $i=1,\ldots,2048$. We centered and standardized
each full grid, sampled a uniform starting index from zero through
$2048-11\cdot16-1$ in the zero-based array, and took 12 values at
stride 16 with independent Gaussian noise of standard deviation $1/7$.
Targets in both families were the noise-free sequences.

\subsection{Setting and threshold summaries}

\Desc{} Table~\ref{tab:r3settings} gives the registered descriptive
breakdown. Family thresholds applied to the pooled family records.
Individual settings could supply very few large-gap cases. For
example, the six distinguishable large-gap records in S1 all yielded hits.
In oversampled equalization, O3 and O4 yielded 60/67 and 42/52.
Table~\ref{tab:r3lines} shows the two additional prespecified cutoffs.
Increasing the cutoff to 30\% still left primary-cohort accuracy
below 95\%.

\begin{table*}[t]
\centering
\caption{Round three by setting at the registered 20\% gap. Each setting has 144 records}
\label{tab:r3settings}
\footnotesize
\setlength{\tabcolsep}{2pt}
\begin{tabular*}{\textwidth}{@{\extracolsep{\fill}}lrrrrrrrrrrr@{}}
\toprule
Setting & Distinct & Large-gap hits & Cost (\%) & Top two & V2 & M & F1 & R & TWO & T5 & T6 (pp)\\
\midrule
\multicolumn{12}{@{}l}{\emph{New tasks}} \\
LZ & 144 & 144/144 & --- & --- & 144 & 144 & 144 & 144 & 144 & 144 & 0.0 \\
HN & 139 & 27/27 & 1.8 & 112/112 & 112 & 119 & 99 & 98 & 98 & 144 & 9.4 \\
Q30 & 144 & 144/144 & --- & --- & 144 & 144 & 144 & 144 & 144 & 50 & 0.0 \\
Q120 & 143 & 107/107 & 0.0 & 36/36 & 143 & 143 & 143 & 143 & 143 & 144 & 0.0 \\
LP & 144 & 144/144 & --- & --- & 144 & 144 & 131 & 144 & 144 & 92 & 0.0 \\
T5 & 144 & 144/144 & --- & --- & 144 & 144 & 101 & 144 & 144 & 7 & 0.0 \\
B61 & 128 & 21/21 & 2.6 & 100/107 & 101 & 112 & 30 & 19 & 58 & 135 & 33.6 \\
G10 & 115 & 15/74 & 41.3 & 36/41 & 33 & 29 & 19 & 3 & 11 & 144 & 12.2 \\
G30 & 76 & 65/69 & 0.0 & 7/7 & 72 & 72 & 71 & 71 & 71 & 143 & 1.3 \\
RP & 137 & 83/83 & 2.4 & 54/54 & 122 & 122 & 82 & 0 & 83 & 66 & 28.5 \\
CU & 144 & 144/144 & --- & --- & 144 & 144 & 144 & 144 & 45 & 143 & 0.0 \\
\midrule
\multicolumn{12}{@{}l}{\emph{Replication}} \\
S1 & 117 & 6/6 & 0.4 & 111/111 & 102 & 101 & 80 & 80 & 80 & 144 & 18.8 \\
S2 & 113 & 27/27 & 0.0 & 86/86 & 113 & 112 & 113 & 113 & 113 & 144 & 0.0 \\
S3 & 142 & 129/129 & 1.4 & 13/13 & 139 & 139 & 140 & 141 & 141 & 144 & -1.4 \\
S4 & 144 & 144/144 & --- & --- & 144 & 144 & 144 & 144 & 144 & 144 & 0.0 \\
S5 & 144 & 117/117 & 0.0 & 27/27 & 144 & 144 & 144 & 144 & 144 & 144 & 0.0 \\
O2 & 138 & 79/82 & 8.6 & 49/56 & 117 & 118 & 67 & 70 & 70 & 144 & 34.1 \\
O3 & 137 & 60/67 & 8.9 & 69/70 & 106 & 108 & 47 & 45 & 45 & 144 & 43.1 \\
O4 & 139 & 42/52 & 9.6 & 84/87 & 108 & 108 & 70 & 15 & 15 & 144 & 27.3 \\
O6 & 126 & 54/56 & 3.0 & 69/70 & 107 & 108 & 45 & 3 & 9 & 135 & 49.2 \\
DB & 132 & 52/55 & 5.9 & 72/77 & 99 & 105 & 54 & 5 & 25 & 144 & 34.1 \\
DP & 132 & 9/10 & 2.6 & 113/122 & 81 & 86 & 36 & 92 & 91 & 144 & -8.3 \\
DH & 144 & 144/144 & --- & --- & 144 & 144 & 144 & 144 & 138 & 134 & 0.0 \\
DD & 144 & 135/135 & 1.4 & 9/9 & 143 & 144 & 135 & 144 & 144 & 124 & -0.7 \\
V50 & 144 & 144/144 & --- & --- & 144 & 144 & 132 & 144 & 144 & 141 & 0.0 \\
V20 & 124 & 45/46 & 2.4 & 69/78 & 103 & 103 & 36 & 69 & 69 & 143 & 27.4 \\
V05 & 141 & 93/94 & 0.6 & 47/47 & 138 & 138 & 133 & 3 & 138 & 76 & 0.0 \\
\bottomrule
\end{tabular*}
\par\smallskip
\begin{minipage}{.98\textwidth}\footnotesize
\Desc{} Large-gap hits give V2 hits over distinguishable large-gap records. Cost is the mean relative excess task MSE on
distinguishable close calls. Top two gives the count with the measured winner among the two lowest predictions over the
number of distinguishable close calls. Dashes indicate none. The five method columns give hit counts among all distinguishable
records. R always selects residual coding. TWO uses the near-zero fraction. T5 counts estimates within the
registered factor among all 144 records. T6 is V2's hit rate minus the largest of the three simple rule rates in
each row. The registered cohort test compares methods after pooling records.
\end{minipage}
\end{table*}

\begin{table}[t]
\centering
\caption{Round three at the additional descriptive cutoffs}
\label{tab:r3lines}
\footnotesize
\setlength{\tabcolsep}{1pt}
\begin{tabular*}{\columnwidth}{@{\extracolsep{\fill}}lrrrrr@{}}
\toprule
Cohort & Cut & Hits & Share & Cost & Top two \\
\midrule
New & 10 & 1,173/1,251 & 85.8 & 10.17 & 96.1 \\
New & 30 & 903/959 & 65.8 & 4.97 & 97.2 \\
Replication & 10 & 1,594/1,680 & 77.7 & 4.44 & 95.8 \\
Replication & 30 & 1,025/1,034 & 47.8 & 3.59 & 96.5 \\
\bottomrule
\end{tabular*}
\par\smallskip
\begin{minipage}{\columnwidth}\footnotesize
\Desc{} Cut, share, cost and top-two coverage are percentages. Hits and share refer to distinguishable
large-gap cases. Cost and coverage refer to distinguishable close calls.
\end{minipage}
\end{table}

\Desc{} Table~\ref{tab:r3ratios} compares the two configurations of
the paid trigger and summarizes the task losses per unit of message
error specified in R1. The distribution for the calibrated trigger
extends below one. Across the two cohorts, the audit reported a
median task MSE ratio of 1.000 and a tenth percentile of 0.938.

\begin{table}[t]
\centering
\caption{Round three ratios and task losses per unit of message error}
\label{tab:r3ratios}
\footnotesize
\setlength{\tabcolsep}{2pt}
\begin{tabular*}{\columnwidth}{@{\extracolsep{\fill}}lrrrr@{}}
\toprule
 & \multicolumn{2}{c}{New tasks} & \multicolumn{2}{c}{Replication}\\
\cmidrule(lr){2-3}\cmidrule(lr){4-5}
Quantity & Mean & Median & Mean & Median \\
\midrule
U, V2 / M & 1.0004 & 0.99988 & 1.0006 & 1.0002 \\
Calibrated / fixed & 0.99374 & 1 & 0.96882 & 1 \\
$h_{\rm U}$ & 1.034 & 0.85459 & 0.82677 & 0.78580 \\
$h_{\rm R}$ & 1.0423 & 0.88075 & 0.86707 & 0.80560 \\
$h_{C_p}$ & 1.0357 & 0.90326 & 0.84557 & 0.84295 \\
$h_{\rm R}/h_{\rm U}$ & 1.4106 & 1.0106 & 1.1699 & 0.99085 \\
$h_{C_p}/h_{\rm U}$ & 1.2352 & 1.0422 & 1.0934 & 1.0433 \\
$h_{C_p}/h_{\rm R}$ & 1.0159 & 1.0270 & 1.0527 & 1.0345 \\
\bottomrule
\end{tabular*}
\par\smallskip
\begin{minipage}{\columnwidth}\footnotesize
\Desc{} The first row compares U message MSE estimates. The second compares task MSE with the trigger selected
by calibration to task MSE with the trigger fixed at prediction. For scheme $s$, $h_s$ equals its stream~9 task
MSE minus natural stream~1 task MSE, divided by its stream~8 replay message MSE. We summarize recordwise ratios
over distinguishable records. No denominator was zero.
\end{minipage}
\end{table}

\subsection{Impact across settings}
\label{app:impactdetail}
\Desc{} The impact measure in~\eqref{eq:impact} uses observed losses. Table~\ref{tab:allimpact} includes all 144 records at each setting, including unresolved choices. In G10, increasing the budget reduced the median from 8.03 through 5.27 to 2.08. The middle value concerns 36 bits alone. Its agreement to two decimals with the median on 115 distinguishable records pooled over budgets is incidental.
\begin{table}[!t]
\centering
\caption{Median $h_{\rm R}/h_{\rm U}$ over all records by setting. The three column pairs form a single list.}\label{tab:allimpact}
\footnotesize
\begin{tabular*}{.97\columnwidth}{@{\extracolsep{\fill}}lrlrlr@{}}
\toprule
Setting & Ratio & Setting & Ratio & Setting & Ratio\\
\midrule
G10 & 4.73 & CU & 1.06 & S1 & .97\\
O4 & 1.37 & Q120 & 1.03 & V05 & .97\\
G30 & 1.24 & Q30 & 1.02 & LP & .96\\
DH & 1.24 & HN & 1.02 & T5 & .95\\
O6 & 1.21 & DP & 1.01 & V50 & .92\\
RP & 1.21 & S2 & 1.00 & DB & .91\\
O3 & 1.15 & B61 & .99 & S3 & .90\\
O2 & 1.08 & DD & .98 & V20 & .90\\
S5 & 1.06 & S4 & .97 & LZ & .81\\
\bottomrule
\end{tabular*}
\end{table}

\Post{} Using the margin of replay M for both cohorts, with a lower bound of 20\%, the 93 misses on distinguishable records occurred in G10 (62), O4 (9), O3 (8), O2 (3), O6 (2), DB (2), G30 (2), S3 (1), DP (1), V20 (1), V05 (1) and B61 (1). The primary T1 analysis instead used the V2 margin, and kept the cohorts separate.

\section{Version 0.1 from correlation and concentration}
\label{app:formula01}
The formulas in this appendix specify the predictor fixed after Round~1
and before training for Round~2. They predict standardized message MSE.
We use $G_b$ throughout for the distortion of a unit normal variable
under a $b$-bit Lloyd--Max quantizer $Q_b$, reserving $D_b$ for a
measured distortion in Appendix~\ref{app:formula02}. The sequence length
is $T=12$ and $b=B/T$ for the per-step codes.

\subsection{A model with identical correlations and different increments}
Start with $z_1\sim\mathcal N(0,1)$. At each subsequent time draw a
transition independently of past choices. With probability $1-c$, use
\begin{equation}
 z_t=\rho z_{t-1}+\sqrt{1-\rho^2}\,w_t ,
 \qquad w_t\sim\mathcal N(0,1).
\end{equation}
With probability $c$, keep $z_{t-1}$ with probability $\rho$ and
otherwise draw a fresh standard normal. All fresh draws are independent.
Here $0\leq\rho\leq1$. This construction uses the measured concentration
as a mixing weight. It is a model for evaluating candidate codes and
makes no distributional identification claim about a learned message.

Every transition preserves the standard normal marginal. Both the
Gaussian step and the hold-or-redraw step have conditional mean
$\rho z_{t-1}$. Iteration gives
$\mathbb E[z_t\mid z_{t-j}]=\rho^j z_{t-j}$ and hence autocorrelation
$\rho^j$ for every $c$. For $Z\sim\mathcal N(0,1)$ the centroid property
gives $\mathbb E[Z\mid Q_n(Z)]=Q_n(Z)$. Multiplying by $Q_n(Z)$ and
taking expectations gives
\begin{equation}
 \mathbb E[ZQ_n(Z)]=\mathbb E[Q_n(Z)^2]=1-G_n .
\end{equation}
Expanding the square for a value sent at a fixed time gives
\begin{align}
 \mathbb E[(z_t-Q_n(z_{t-j}))^2]
 &=1+(1-G_n)-2\rho^j(1-G_n) \notag\\
 &=G_n+2(1-G_n)(1-\rho^j).
 \label{eq:fformstale}
\end{align}
This identity holds at fixed lag. Conditioning on an update that
exhausts a quota can change the distribution of the stored value.

\subsection{Direct and residual quantization}
The score for U is $F_U=G_b$, exact for this model's marginal.
For $b=1,\ldots,8$ the values in the derivation record, in order,
are $0.363380$, $0.117482$, $0.034548$, $0.009501$, $0.002505$,
$0.000644$, $0.000163$, and $0.000041$.

To distinguish the scale used by R from its actual error, write
$h_t$ for the reconstructed value, $\epsilon_t=z_t-h_t$ for the
reconstruction error, and $v_t$ for the coder's nominal input variance.
For the unclipped model, $v_1=1$, $h_1=Q_b(z_1)$, and
\begin{align}
 v_t&=1-\rho^2+\rho^2 G_b v_{t-1}, \notag\\
 x_t&=z_t-\rho h_{t-1}
     =(z_t-\rho z_{t-1})+\rho\epsilon_{t-1}, \notag\\
 h_t&=\rho h_{t-1}+\sqrt{v_t}\,Q_b(x_t/\sqrt{v_t}).
 \label{eq:fresidual}
\end{align}
The innovation $z_t-\rho z_{t-1}$ has the following conditional
variances $a_i$ given the type of transition, before conditioning on
any particular $z_{t-1}$.
\begin{center}
\footnotesize
\begin{tabular}{@{}lcc@{}}
\toprule
Transition & Weight $w_i$ & Variance $a_i$\\
\midrule
Gaussian drift & $1-c$ & $1-\rho^2$\\
Hold & $c\rho$ & $(1-\rho)^2$\\
Redraw & $c(1-\rho)$ & $1+\rho^2$\\
\bottomrule
\end{tabular}
\end{center}
The last two variances follow by taking the second moment of
$(1-\rho)z_{t-1}$ and of a fresh draw minus $\rho z_{t-1}$.
Their mixture with the drift step satisfies
$\sum_i w_i a_i=1-\rho^2$.

For $X\sim\mathcal N(0,s^2)$ define
$g_b(s)=\mathbb E[(X-Q_b(X))^2]$ using the codebook designed for
unit variance. In a cell with reproduction value $q$ and edges
$\ell,u$, write $L=\ell/s$, $H=u/s$, and
$P=\Phi(H)-\Phi(L)$. Integrating $(X-q)^2$ over that cell gives
\begin{align}
 &s^2[P+L\phi(L)-H\phi(H)] \notag\\
 &\quad -2qs[\phi(L)-\phi(H)]+q^2P ,
\end{align}
where $\phi,\Phi$ are the standard normal density and distribution
function. Terms of the form $x\phi(x)$ vanish at infinite endpoints.
Summing over cells gives $g_b(s)$, with $g_b(1)=G_b$.

Version~0.1 neglects dependence between the previous error and the
innovation within a component and approximates the resulting input
by a Gaussian in each component. Starting with $E_1=G_b$, it sets
\begin{align}
 E_t&=v_t\sum_i w_i
    g_b\!\left(\sqrt{\frac{a_i+\rho^2 E_{t-1}}{v_t}}\right),
    \qquad t=2,\ldots,T, \notag\\
 F_R&=T^{-1}\sum_{t=1}^T E_t .
 \label{eq:f1mixture}
\end{align}
For pure drift this recursion reduces to $E_t=G_bv_t$ by induction.
Its steady-state ratio to $F_U$ is
$(1-\rho^2)/(1-\rho^2G_b)$. For two bits per step the derivation
record gives about $0.30$ at $\rho=0.85$ and $0.67$ at $\rho=0.60$.
These are consequences of the Gaussian approximation. Even for a
Gaussian source, the quantization error in~\eqref{eq:fresidual} need
not be Gaussian. The reduction is exact for the score recursion and
does not establish exact distortion for a finite-level feedback code.

\subsection{A zero-threshold approximation to the paid trigger}
Consider $k$ transmissions, each of $n$ bits. The model sends the first
value, then sends each change of quantization cell while updates remain.
Let $\kappa_n(r)$ denote the probability that two standard normal
variables with joint Gaussian law and correlation $r$ occupy the same
cell. If $\mathcal I_n$ is the set of cell intervals and
$d=\sqrt{1-r^2}$, then for $|r|<1$,
\begin{align}
 \kappa_n(r)
   &=\sum_{(\ell,u]\in\mathcal I_n}\int_\ell^u\phi(x)
     \left[\Phi\!\left(\frac{u-rx}{d}\right)\right. \notag\\[-2pt]
   &\hspace{38mm}\left.-\Phi\!\left(\frac{\ell-rx}{d}\right)\right]\,dx .
\end{align}
The recorded independent-draw values at $n=2,3,4$ are approximately
$0.280,0.152,0.079$. A hold contributes no changes, a redraw contributes
with probability $1-\kappa_n(0)$, and a drift step contributes with
probability $1-\kappa_n(\rho)$. Thus the change probability is
\begin{equation}
 p_e=c(1-\rho)[1-\kappa_n(0)]+(1-c)[1-\kappa_n(\rho)].
\end{equation}
Approximate the change indicators by independent Bernoulli trials.
For $k\geq2$ the last available transmission occurs at time $s$ if
there are $k-2$ changes during steps $2$ through $s-1$ and a change
at $s$. This yields
\begin{equation}
 P_k(s)=\binom{s-2}{k-2}p_e^{k-1}(1-p_e)^{s-k},
 \qquad k\leq s\leq T .
\end{equation}
For $k=1$ all the mass is at $s=1$. For larger $k$ the quota may
outlast the sequence. In that case the receiver always holds the
current quantized value and incurs only the baseline error.

Applying~\eqref{eq:fformstale} after exhaustion gives the score
\begin{align}
 A_k&=\sum_{s=k}^T P_k(s)\sum_{j=1}^{T-s}(1-\rho^j),\notag\\
 F_C(k,n)&=G_n+\frac{2(1-G_n)}{T}A_k,\notag\\
 F_{C_p}(B)&=\min_{k}F_C\bigl(k,n(k)\bigr), \notag\\
 n(k)&=\min\{8,\lfloor(B-T)/k\rfloor\}.
 \label{eq:ftrigger}
\end{align}
The code tests $1\leq k\leq11$ with $n(k)\geq1$. For $c=1$,
$1-\rho^j$ is the probability of at least one redraw in $j$ steps.
The score assumes a zero threshold, independent changes, and the
unconditional stale-value distortion at the random exhaustion time.
Tuning on a separate sample can change the ranking.

When timing is free, the same payload menu is available at $B$ bits as
at $B+12$ bits with paid timing. On that common menu,
$F_{C_f}(B)=F_{C_p}(B+12)$. An additional choice of $k=12$ in a free
menu need not preserve this equality.
\Post{} In the Round~1 comparison reported with v0.1, mean task MSE
was $0.243054$ for both free 12-bit and paid 24-bit transmission,
and $0.172952$ for both free 24-bit and paid 36-bit transmission.
The free 36-bit and paid 48-bit means differed slightly.

\subsection{Implementation conventions}
The frozen v0.1 program takes the first minimum in the order U, R,
\Cp{}, omitting the paid trigger at $B=12$. It uses the raw measured
correlation as its input. In~\eqref{eq:f1mixture} the component
weights and the hold variance use $|\rho|$, and the feedback magnitude
in the nominal scale and the propagated error is capped at $0.99$.
The trigger uses signed $\rho$ and rounds the correlation in its drift
cell integral to three decimal places. That integral uses 4,001
equally spaced points from $-8$ to $8$ and a conditional variance
floor of $10^{-12}$. For a negative input correlation this numerical
rule extends outside the probability model of the hold step.
The Round~2 amendment retained the computed choices in the analysis.

\subsection{Development checks before Round 2}
\Post{} All comparisons in this subsection used data available before
Round~2. The idealized check used 60,000 sequences per point, with a
tuned threshold. It covered eight redraw probabilities
$p=1-\rho$ from 0.03 to 0.40 and seven mixture weights from 0 to 1
at $\rho=0.85$, each at 24, 36, and 48 bits. The predicted and
simulated winners agreed at $43/45$ points. At $p=0.25$, 24 bits,
the formula selected U and the simulation slightly favored \Cp{}.
At $c=0.5$, 36 bits, U and R differed by less than 2\%.
The median relative discrepancies were 2.9\% for R and 3.2\% for \Cp{}.

\Post{} Under rare redraws, the formula underestimated R distortion
by about 35\% at $p=0.03$ and 20\% at $p=0.06$. Both cases favored
\Cp{} by a wide margin. At 24 bits the formula overestimated \Cp{}
distortion by about 18\% at $c=0.75$ and 12\% at $p=0.25$.
The overestimate reached about 34\% on pure drift at 48 bits.
The fitted thresholds in these examples were positive.
Table~\ref{tab:f1boundary} distinguishes the three-way choice from
the separate pairwise comparison with U.

\begin{table}[t]
\centering
\caption{Post hoc crossover estimates for v0.1. The hold model favors
the trigger below $p^*$, the mixture above $c^*$ at $\rho=0.85$.}
\label{tab:f1boundary}
\footnotesize
\setlength{\tabcolsep}{4pt}
\begin{tabular}{@{}llrrr@{}}
\toprule
Comparison & Source & 24 bits & 36 bits & 48 bits\\
\midrule
$p^*$, three-way & Formula & 0.23 & 0.32 & 0.32\\
                 & Simulation & 0.28 & 0.37 & 0.38\\
$c^*$, three-way & Formula & 0.84 & 0.69 & 0.73\\
                 & Simulation & 0.76 & 0.63 & 0.64\\
$c^*$, \Cp{} vs.\ U & Formula & 0.79 & 0.69 & 0.73\\
                     & Round 1 & 0.751 & 0.695 & 0.796\\
\bottomrule
\end{tabular}
\end{table}

\Post{} On the 840 Round~1 pairs, group means of the measured $c$
ranged from 0.01 to 0.04 on drift and from 0.96 to 1.00 on holding.
For task weights $0,0.25,0.50,0.75,1$ the corresponding means were
$0.00,0.25,0.49,0.65,0.83$ for GRUs and
$0.01,0.33,0.62,0.83,0.96$ for LSTMs. Thus the source parameter
and the statistic of the learned messages can differ systematically.

\Post{} Against replay on Round~1, the rank correlations of v0.1
scores were $0.96$--$0.99$ for R and $0.98$--$0.99$ for \Cp{}.
The median score-to-replay ratios for those schemes ranged from
$0.92$ to $1.04$. The ratios for U were $0.91$--$0.95$.
At 24 bits, errors included 11 pairs in group M8 (task weight $0.75$,
predicted \Cp{}, measured R), eight in H6 and six in M9.
On holding tasks, \Cp{} won at $p=0.15$ and lost at $p=0.30$
at 24 bits, with a near tie at $p=0.30$ at 36 bits.
The separate check on the 240 previously trained Link Phase pairs
in Appendix~\ref{sec:formula01} found a median discrepancy of about
22\% in error magnitude. These comparisons concern a restricted menu.
They supply no sequential rate--distortion bound.

\section{Version 0.2 from empirical quantization and innovations}
\label{app:formula02}
We fixed the following predictor after Rounds~1 and 2. The procedure
uses four disjoint sets of natural messages. Stream~1 supplies the
per-step means $\mu_t$ and scales $\sigma_t$ and selects a trigger
configuration. For every stream use $z_t=(m_t-\mu_t)/\sigma_t$.
Stream~2 supplies $\rho$, the Pearson correlation of all adjacent
standardized pairs pooled over time and sequences, and the empirical
quantities below. Stream~7 supplies candidate-specific thresholds.
Stream~8 supplies the reported trigger error. All scores average over
sequences and steps in standardized units.

\subsection{Direct quantization on stream 2}
For $b=1,\ldots,8$, define
\begin{equation}
 D_b=\frac{1}{TN}\sum_{i=1}^N\sum_{t=1}^{T}
       [z_{ti}-Q_b(z_{ti})]^2 ,
 \qquad F_U(B)=D_{B/T}.
\end{equation}
Here $N$ is the stream~2 sample count. This is the empirical distortion
on that sample. No Gaussian marginal approximation is needed. A
separate sample can give a different value.

\subsection{Distribution of the residual coder's error}
Let $e_t=z_t-\rho z_{t-1}$ for $t=2,\ldots,T$. Pool these innovations
on stream~2, measure their standard deviation $s_e$, and store the
quantiles $u_i$ of $e_t/s_e$ at probabilities $(i+1/2)/400$ for
$i=0,\ldots,399$. The coder uses $r$ equal to $\rho$ clipped to
$[-0.99,0.99]$. The first step has $v_1=1$ and $h_1=Q_b(z_1)$.
For later steps the coder uses
\begin{align}
 v_t&=1-r^2+r^2G_bv_{t-1},\qquad s_t=\sqrt{v_t},\notag\\
 x_t&=z_t-rh_{t-1},\qquad h_t=rh_{t-1}+s_t Q_b(x_t/s_t).
\end{align}
The Gaussian codebook distortion $G_b$ determines the coder's scale
even when its actual input is far from Gaussian. Substituting
$h_{t-1}=z_{t-1}-\epsilon_{t-1}$ yields the identities
\begin{align}
 x_t&=e_t+r\epsilon_{t-1}+(\rho-r)z_{t-1},\notag\\
 \epsilon_t&=x_t-s_tQ_b(x_t/s_t).
 \label{eq:f2exact}
\end{align}
When clipping is active, V2 omits $(\rho-r)z_{t-1}$ in its forecast.
Without clipping, it would suffice to know the joint distribution of
$e_t$ and $\epsilon_{t-1}$ to compute the next error distribution.

V2 initializes $\epsilon_1$ as a centered Gaussian with variance $D_b$,
using the pooled direct distortion for the first step. At every
subsequent step it pairs the previous error independently with an
innovation from the same empirical distribution, represented by the
400 values $s_eu_i$. This approximation discards dependence on both
the previous error and the step index. The recursion retains the
distribution of the resulting errors, including those large enough
to overload the quantizer.

For reproducibility, let $J=12{,}800$. Initialize the error vector at
the $J$ equal-probability midpoint quantiles of $\mathcal N(0,D_b)$,
permuted in the fixed order of the v0.2 program. Tile the 400
innovation representatives 32 times to form $a_1,\ldots,a_J$.
A fixed permutation $\pi_t$ for each step pairs the representatives
with the current error vector. The program uses Fisher--Yates
permutations driven by its own 64-bit linear congruential generator.
For $t\geq2$ the computation is
\begin{align}
 \widetilde x_{tj}&=a_{\pi_t(j)}+r\widetilde\epsilon_{t-1,j},\notag\\
 \widetilde\epsilon_{tj}
   &=\widetilde x_{tj}-s_tQ_b(\widetilde x_{tj}/s_t),\notag\\
 F_R(B)&=\frac{1}{T}\left[D_b+
         \sum_{t=2}^T\frac{1}{J}\sum_{j=1}^J
             \widetilde\epsilon_{tj}^{\,2}\right].
 \label{eq:f2prop}
\end{align}
The first term uses $D_b$ directly. Once the natural messages are
fixed, the computation is deterministic.

\subsection{Replaying the paid trigger}
For each $(k,n(k))$ in~\eqref{eq:ftrigger}, quantize each natural
message and return to the original message units,
$q_t=\mu_t+\sigma_t Q_n(z_t)$. The cache starts at $H_0=0$.
If $l_t$ updates remain before step $t$, send when $l_t>0$ and
either $|q_t-H_{t-1}|>\theta$ or $l_t=T-t+1$. On a send replace
the cache by $q_t$ and decrement the remaining count. Otherwise keep
the cache and count unchanged. This exhausts exactly $k$ updates.

For a stream $s$, denote the mean of
$[(H_t-m_t)/\sigma_t]^2$ by $E_s(k,\theta)$. Choose
\begin{align}
 \theta_k&\in\arg\min_{\theta\in\Theta} E_7(k,\theta),\notag\\
 \Theta&=\left\{0,\tfrac14,\ldots,3\right\}
          \sqrt{T^{-1}\sum_t\sigma_t^2},\notag\\
 k^*&\in\arg\min_{k}E_1(k,\theta_k),\notag\\
 F_{C_p}(B)&=E_8(k^*,\theta_{k^*}).
\end{align}
The first minimization uses 13 thresholds, taking the first minimum
in increasing order. The second favors larger $k$ on ties. Report
the selected configuration with the three scores, the minimum-score
scheme in the order U, R, \Cp{}, and the margin
in~\eqref{eq:v2margin}. In Round~3 the evaluated trigger used this
same configuration.

\subsection{Exploratory checks on the development data}
\Post{} We considered three analytic approximations to \Cp{} based on
every change of cell, the measured time of the $j$th change, and a
recursion with a threshold. Across these approaches the proportion
within a factor of 1.2 of replay ranged from 47\% to 73\%. The actual
trigger tunes a threshold. Time variation in the change process might
also matter, although we did not isolate its effect. V2 therefore
uses replay for this component. The program retains a zero-threshold
estimate for reference only.

\Post{} An implementation check regenerated streams 1, 2, 7, and 8
with an independent forward pass for one pair per non-ECG setting in
Round~2, eight GRU and eight LSTM pairs. Relative discrepancies in slot
means, scales, $\rho$, and $D_b$ were at most $10^{-10}$. The trigger
replay scores agreed within $10^{-11}$ in relative terms and all 48
configurations and thresholds matched. The remaining development
comparisons used stored statistics. Table~\ref{tab:v2full}
separates the original scoring convention from the later matched
comparison.

\begin{table*}[t]
\centering
\caption{Post hoc development comparisons. All rows pool the three
paid budgets and use distinguishable outcomes. Excess is the mean
relative increase in task MSE from following V2 over the measured
minimum. The last two columns use the same records in each row.}
\label{tab:v2full}
\footnotesize
\begin{tabular}{@{}llrrrrr@{}}
\toprule
Round & Trigger evaluated & V2 correct & V2 accuracy & V2 excess
 & v0.1 accuracy & Replay accuracy\\
\midrule
2 & Matched to replay & $1{,}930/2{,}191$ & 88.1\% & 1.89\% & 69.4\% & 89.0\%\\
2 & Original & $1{,}853/2{,}182$ & 84.9\% & 3.10\% & 67.4\% & 85.7\%\\
1 & Original & $2{,}260/2{,}317$ & 97.5\% & 0.31\% & 96.6\% & 98.8\%\\
\bottomrule
\end{tabular}
\end{table*}

\begin{table}[t]
\centering
\caption{Post hoc margin analysis of V2. Coverage is the fraction
with $\gamma$ at or above the indicated cut. Accuracy is conditional
on the margin group. The Round~2 comparison excludes ECG.}
\label{tab:v2margins}
\footnotesize
\setlength{\tabcolsep}{3pt}
\begin{tabular}{@{}lrrrr@{}}
\toprule
Evaluation & Cut & Coverage & At or above & Below\\
\midrule
Round 2, matched & 10\% & 75\% & 94.8\% & 67.5\%\\
 & 20\% & 59\% & 98.1\% & 73.6\%\\
 & 30\% & 47\% & 98.8\% & 78.6\%\\
Round 1, original & 10\% & 97\% & 99.0\% & 56.2\%\\
 & 20\% & 93\% & 99.5\% & 71.7\%\\
 & 30\% & 87\% & 99.9\% & 82.1\%\\
\bottomrule
\end{tabular}
\end{table}

\Post{} Table~\ref{tab:v2margins} gives all three exploratory cuts.
For R, V2 fell within a factor of 1.2 of replay on 95.5\% of records
in Round~2 and 94.7\% in Round~1. An earlier approximation propagating
only the variance gave 80.9\% and 74.8\%, respectively. On Doppler,
the median V2 overestimate ranged from 4\% to 14\%. In the four
oversampled equalization settings the median task loss per unit of
message error for R was 1.1 to 1.4 times that for U. This observation
does not explain the mechanism behind those misses.

\section{Testing the Rules in Scalar Remote Estimation}\label{rse}
\subsection{What the forecaster observes}
The scalar link is one-way. A sender emits a scalar $M_t$ at each of $T$ steps. A deterministic receiver with a common initial state reads only these messages and outputs $y_t$. There is no feedback. A causal policy $q$ maps unmodified message prefixes to channel inputs and specified output operations, producing $y^q_t$. The passive record contains paired values $(M_t,y_t)$ for every step. The forecaster knows the candidate protocols. It does not observe the physical state, the sensor sequence, network weights, hidden states or per-trial target errors. In particular a stepwise estimate carries more information than a single final choice. This setting differs from the dual readout and additional inputs in Appendix~\ref{wm}.

We first ask whether the fitted response predicts the output change under an exchange. We then compare policies by their actual task losses. These tests use the same receiver but score different quantities.

\subsection{One benchmark with three settings}
Each segment starts independently with $X_1\sim{\cal N}(0,1)$ and evolves as $X_{t+1}=rX_t+\sqrt{1-r^2}\,\xi_{t+1}$, where the innovations and the independent sensor noise in $Y_t=X_t+N_t$ are standard normal. Track~.94 and Track~.75 use $X^*_t=X_t$ with the indicated $r$. Mean~.94 uses $r=.94$ and the average of the last $\min(4,t)$ true states. Every segment has 12 steps. The given sensor input is $Y_t/\sqrt2$.

Each pair consists of two ten-unit GRUs or two ten-unit LSTMs with independent scalar affine readouts. The receiver sees the sender's scalar alone. All recurrent states start at zero. The pair trains end to end without link distortion or memory-location constraints. We retained all 80 seeds in each task and cell combination, 480 pairs in total. Equal width gives different parameter counts across cell families. Both modules optimize a joint loss.

The training target is $f_t=\rseE[X^*_t\mid Y_{1:t}]$ from Gaussian regression. Replacing $X^*_t$ by $f_t$ subtracts the irreducible sensor error from the population training loss. Evaluation uses the actual state or window average. We trained each pair with Adam~\cite{adam2015} for 3,000 updates on fresh batches of 64 sequences. Moment coefficients were .9 and .995, with a cosine learning rate from .007 toward .0005 and bias correction. Median validation errors against $f_t$ ranged from $1.50\times10^{-5}$ to $7.75\times10^{-5}$ across groups.

\subsection{Predicting an exchange before intervention}
Write $z_t=(M_t-\mu_t)/\sigma_t$ with $\sigma_t>0$. Fit a lower triangular matrix $G$ using causal linear regression of $y_t$ on $z_{1:t}$, with an intercept in each row. For independent donor and recipient trajectories, define
\begin{equation}
 V_k=\frac{\rseE\|G_{k+1:T,1:k}(z^D-z^R)_{1:k}\|_2^2}{T-k},
 \quad V=\frac{V_3+V_6+V_9}{3}. \label{eqv}
\end{equation}
Here $D$ and $R$ index donor and recipient. The score $V$ predicts the mean squared change in future outputs when the receiver's state is replaced. We use donor prefixes and recipient suffixes to forecast the exchange. Appendix~\ref{thm} gives conditions for exact replay.

For each pair we used disjoint streams of 8,192 uncompressed sequences to calibrate per-step means and standard deviations, 16,384 to fit $G$, and 32,768 to score the candidate protocols offline and estimate $V$. Centered least squares adds $10^{-6}I$ to each row's empirical predictor covariance. We stored forecasts before evaluating the changed link on 65,536 fresh paired sequences. The state exchanges used a further 8,192 natural sequences with adjacent pairs as mutual donors, after steps 3, 6 and 9. Sender exchanges keep the recipient's subsequent observations. Receiver exchanges keep its subsequent messages. We average the future squared output difference within each cut, then equally over cuts. Call the receiver measurement $R_{\rm swap}$ and the sender measurement $S_{\rm swap}$. Neither enters the passive score.

\subsection{Predicting a policy ranking}
Let $X^*_t$ be the target at step $t$. Equip square-integrable scalar trajectories with $\rseip{u}{v}=T^{-1}\sum_t\rseE[u_t v_t]$ and $\rsenorm{u}^2=\rseip{u}{u}$. For each schedule define the actual displacement $d_q=y^q-y$ and its forecast $\hat d_q$. We compare
\begin{equation}
 R_q=\rsenorm{y^q-X^*}^2,\qquad P_q=\rsenorm{\hat d_q}^2 .
\end{equation}
Here $R_q$ measures the error relative to the task target, whereas $P_q$ predicts movement away from the unmodified output. The forecaster can score that movement without observing the target.

Uniform ($U$) sends two bits every step. First ($F$) and late ($L'$) send two bits through step 11, upgraded to four bits at step 1 or 11 respectively. They skip step 12 and output $r$ times the previous estimate. All three cost 24 payload bits. In this early study $F$ denotes the first-step upgrade, distinct from the interval family $F[m]$.

Each candidate acts on the same natural sender messages. Direct coding applies a nearest-level Lloyd--Max quantizer designed for a standard Gaussian~\cite{max1960,lloyd1982} to $z_t$. The receiver reverses the time-specific scaling. The numerical experiments use converged centroids, with the rounded levels in Appendix~\ref{sec:construction} used only for the certified construction. For the $U,F,L'$ menu the last two schedules retain the same terminal forecast $r y^q_{11}$ even for the window task, where its optimality is not assumed.

For the reconstructed tape $\tilde z^q$, let $K_0$ retain only the diagonal of $G$ and set $K_1=G$. We compute
\begin{equation}
 \hat d_{q,i}=K_i(\tilde z^q-z),\qquad P_i(q)=\rsenorm{\hat d_{q,i}}^2,\quad i=0,1 .
\end{equation}
For the two schedules skipping step 12 the last displacement is replaced by $r(y_{11}+\hat d_{q,i,11})-y_{12}$. This uses only available stepwise outputs and the known policy. The forecast of $\Delta=R_{L'}-R_F$ is $P_i(L')-P_i(F)$. Positive favors first. Among three options the rule takes the smallest score. $P_0$ and $P_1$ use the same simulated errors and diagonal gains. Their difference isolates the use of the fitted off-diagonal response in this procedure. They require no intervention labels.

\rselead{Predictive coding sensitivity.}Jinan \emph{et al.}~\cite{jinan} code the estimation error of a source sample. Here we code the prediction error of the learned message. Let $\alpha_t$ be the lag-one correlation of adjacent natural standardized messages ending at $t$, clipped to $[-.999,.999]$. Set $v_1=1$, $p_1=0$. At later steps use $p_t=\alpha_t\tilde z_{t-1}$ and $v_t=1-\alpha_t^2+\alpha_t^2 D_{b_{t-1}}v_{t-1}$, where $D_b$ is standard Gaussian quantization MSE. Reconstruct
$\tilde z_t=p_t+\sqrt{v_t}Q_{b_t}((z_t-p_t)/\sqrt{v_t})$. With noiseless delivery, the sender reproduces the receiver's reconstruction locally without feedback. We evaluate one feasible predictor without optimizing over codes.

\subsection{Testing a scalar exchange score after adjustment}
We also evaluated a different forecast trained on the intervention outcomes of 64 earlier pairs. Its response variable was the continuous gap $\Delta$. The control $A$ used the 12 diagonal gains (with common sign normalized by the first), their squares, the product of gains 1 and 11, the diagonal gap forecast and its square, local reconstruction error at steps 1 and 11 at both bit depths, and mean adjacent-message correlation. $AV$ additionally used $V,V^2$. Each standardized ridge fit used an intercept and a leave-one-out choice from $10^{-3},10^{-2},\ldots,10^3$. Another 128 earlier pairs checked reproduction of stored predictions. The earlier 192 are outside the 480. Every new forecast used frozen coefficients. Refitting the ridge penalty when adding a variable tests the fitted procedures, without identifying a causal contribution of that variable.

The local plan specified twelve paired assessments for direct coding, six within-group Spearman correlations and six changes in squared prediction error. For the bootstrap~\cite{efron1979}, we resampled 80 whole pairs within each group 32,000 times. The percentile intervals use Bonferroni tail probabilities $.025/12$ and $1-.025/12$. These intervals condition on the earlier fit.  Additional policy comparisons and omission analyses are descriptive. Aggregate means weight the six equal-size groups equally. Sampling units are trained pairs. Monte Carlo sequences estimate each pair's outcomes.

\section{Exchange Predictions and Schedule Rankings}\label{mainres}
\begin{figure*}[t]
\centering\includegraphics[width=\textwidth]{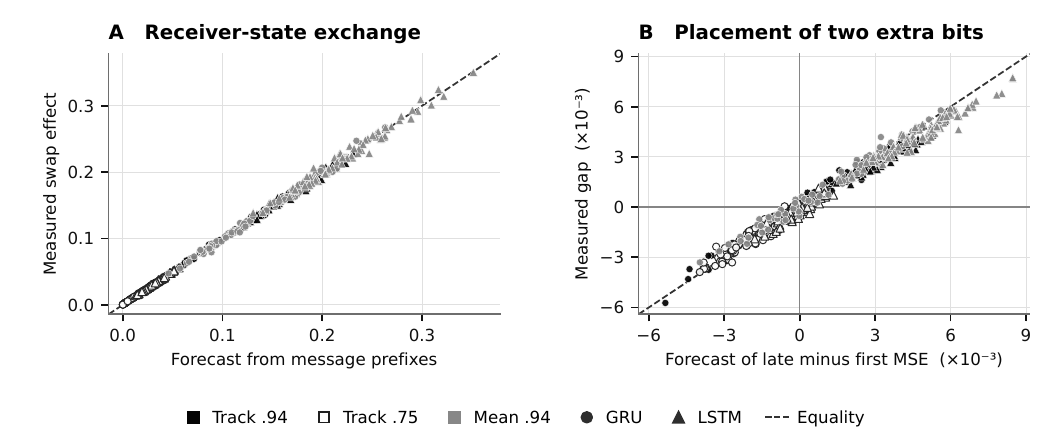}
\caption{Independent intervention checks for 480 trained pairs. A shows the forecast of receiver exchange from natural prefixes and the observed future output displacement. B shows the full-history direct-code prediction of the task gap. Points near the axes can change the selected schedule for very little change in loss. Correlations in Table~\ref{primary} are computed separately within each task and cell family.}\label{figpred}
\end{figure*}
\begin{table}[t]
\caption{Receiver exchange and incremental prediction}\label{primary}
\begin{rsetablebody}
\begin{tabular*}{\linewidth}{@{\extracolsep{\fill}}llrr@{}}
\toprule Task & Cell & $\rho_S(V,R_{\rm swap})$ & Reduction in \% [interval]\\\midrule
Track~.94 & GRU & .998 & $13.1$ [$-0.9,23.9$]\\
 & LSTM & .988 & $45.6$ [$20.1,61.9$]\\
Track~.75 & GRU & .999 & $2.0$ [$-2.3,5.4$]\\
 & LSTM & .998 & $-40.8$ [$-50.3,-32.9$]\\
Mean~.94 & GRU & .996 & $-8.6$ [$-21.9,1.5$]\\
 & LSTM & .982 & $-107.7$ [$-253.1,-26.8$]\\\bottomrule
\end{tabular*}
\rsetabnote{The last column reports the percentage reduction in prediction MSE from $A$ to $AV$ with multiplicity-adjusted bootstrap intervals. Negative values indicate worse prediction.}
\end{rsetablebody}
\end{table}

\subsection{The exchange is easier to forecast than its value}
\Desc{} (Local plan.) We compared actual receiver-state replacement with replay of the donor prefix followed by the original suffix for every pair and cut. The maximum discrepancy was below $10^{-10}$. The observed swap effects tracked $V$ closely within each group (Fig.~\ref{figpred}A, Table~\ref{primary}). The adjusted lower correlation limits were all at least .950. Mean receiver shares $R_{\rm swap}/(R_{\rm swap}+S_{\rm swap})$ ranged from .351 to .920 across groups. That share summarizes two operational interventions. It cannot by itself locate a stored representation.

\Desc{} (Local plan.) For the prespecified reference group, Track~.94 GRU, adding $V$ to $A$ reduced prediction MSE by 13.1\%. The ordinary 95\% interval was $[3.6,20.8]\%$ and the adjusted interval crossed zero. Only Track~.94 LSTM showed an adjusted improvement. Two LSTM groups deteriorated. In a further comparison adding $V,V^2$ after including the full-minus-diagonal forecast correction and its square increased test prediction error in all six groups. A scalar receiver exchange effect did not provide a reliable general correction.

\subsection{Choosing a schedule without intervention labels}
\begin{table}[t]
\caption{Direct coding by group, 80 pairs per row}\label{three}
\begin{rsetablebody}[.82\columnwidth]
\begin{tabular*}{\linewidth}{@{\extracolsep{\fill}}llrrrrr@{}}
\toprule Task & Cell & $U$ & $F$ & $L'$ & $P_0$ & $P_1$\\\midrule
Track~.94 & GRU &43&10&27&56&55\\
 & LSTM &7&73&0&7&73\\
Track~.75 & GRU &80&0&0&80&80\\
 & LSTM &80&0&0&80&80\\
Mean~.94 & GRU &0&52&28&73&77\\
 & LSTM &0&80&0&80&80\\\midrule
All & &210&215&55&376&445\\\bottomrule
\end{tabular*}
\rsetabnote{The three middle counts give measured winners. The right columns count correct three-way choices.}
\end{rsetablebody}
\end{table}

\Post{} In the two-way direct comparison the diagonal rule correctly ranked first and late 437/480 times. The full response did so 463/480 times (Fig.~\ref{figpred}B). When uniform delivery was admitted, the counts were 376 and 445 (Table~\ref{three}). A hindsight choice of one minimum-average-loss policy per group obtained 408 correct. Several groups have nearly constant winners. Of the 69 additional correct selections over $P_0$, 66 came from Track~.94 LSTM, where $P_1$ always picked first and $P_0$ always picked uniform. That is a group-level shift. In Track~.94 GRU $P_1$ got one fewer correct despite a slightly smaller average task loss.

\Post{} The hit rate rose by 14.38 percentage points. An exploratory paired bootstrap stratified by group gave a 95\% interval of $[10.83,17.92]$ points. Omitting Track~.94 LSTM after inspection reduced this to $3/400$, or 0.75 points $[-2.75,4.25]$. The corresponding mean loss reduction fell from $.0001111$ to $.0000112$ $[-.0000030,.0000259]$. These conditional, descriptive intervals use 32,000 resamples of pairs and treat each measured winner as fixed.

\begin{table}[t]
\caption{Task risk and hits for three schedules}\label{value}
\begin{rsetablebody}[.82\columnwidth]
\begin{tabular*}{\linewidth}{@{\extracolsep{\fill}}lrrrr@{}}
\toprule &\multicolumn{2}{c}{Direct}&\multicolumn{2}{c}{Residual}\\
\cmidrule(lr){2-3}\cmidrule(l){4-5}
Choice & Hits & MSE & Hits & MSE\\\midrule
Group fixed &408&.352827&443&.328969\\\midrule
Diagonal $P_0$ &376&.352819&435&.328976\\
History $P_1$ &445&.352708&451&.328957\\\midrule
Per-pair best &480&.352689&480&.328936\\\bottomrule
\end{tabular*}
\rsetabnote{\emph{Group fixed} chooses a single schedule per group using its evaluation results. \emph{Per-pair best} also uses the evaluation outcomes.}
\end{rsetablebody}
\end{table}
The direct-code improvement of $P_1$ over the group-fixed policy averaged $.000120$, about .034\% of task MSE (Table~\ref{value}). Of 270 pairs where leaving uniform helped, $P_1$ kept uniform in three, chose the better alternative in 264 and chose the other beneficial alternative in three. It changed unnecessarily in 29 of 210 pairs. These are signs of simulated differences with no minimum practical margin. They do not establish a false-negative guarantee.

Under residual coding first beat late in all 480 pairs. Either rule got every binary comparison right by choosing first. The binary test then carries no information about between-pair selection. The residual three-way improvement over the group-fixed policy was only about .0034\%.

\section{Testing the Change Trigger Under a Strict Budget}\label{bridge}
The three schedules above fix the transmission times. We next tested the change trigger of~\eqref{eq:rule} in scalar estimation. The one-way link permits offline evaluation on natural tapes. This extension was designed after the preceding results. It uses the same 480 pairs on new sequences. It does not retest the original working-memory networks.

\subsection{Policies and timing information}
Every sequence has 24 bits under its stated convention. $U$ sends two bits each step. $O$ and $E$ send four bits at odd or even steps. On silence the receiver consumes the held raw value, initially zero, and still makes its recurrent update. None of these trigger experiments overrides the last output.

Let $C^{[k]}$ send a four-bit reconstruction when its distance from the held raw value exceeds a threshold and quota remains. It sends unconditionally if the remaining quota equals the number of remaining steps. The superscript counts transmissions. $C^{[6]}$ pays only payload and assumes timing is free. $C^{[3]}$ pays twelve one-bit flags, even when a decision is forced, and twelve payload bits. Fixed schedules require no flags. Reducing the quota changes the policy as well as its accounting.

In a second, exploratory protocol, divide the sequence into six adjacent pairs. At the odd slot the sender chooses to transmit now if the threshold is crossed, otherwise at the next slot. It needs no future observation. $B_3$ charges one decision bit per pair plus three payload bits per update. The corresponding $B_4$ uses four bits per update with free timing. Thus $B_3$ preserves six updates under the full 24-bit charge. Comparing $B_3$ and $B_4$ holds the timing rule family fixed, while changing precision also affects the trigger values.

For each policy and network we choose the threshold on 4,096 fresh natural trajectories by minimizing mean squared message reconstruction error standardized by the recipient step's natural message SD. Candidates are $j/4$ times the root mean square of the twelve SDs for $j=0,\ldots,12$, with ties going to the smaller threshold. We freeze the rule and score $P_0,P_1$ on 8,192 additional natural trajectories. The check uses 16,384 new paired trajectories per network. The two $B$ protocols use separate streams from the two $C$ protocols. The four possible choices for each comparison are $U,O,E$ and the specified adaptive rule in that tie order. The forecasts use only passive signals, the earlier natural fit and protocol information.

\begin{table}[t]
\caption{Exact-budget comparisons}\label{quota}
\begin{rsetablebody}[.97\columnwidth]
\begin{tabular*}{\linewidth}{@{\extracolsep{\fill}}lrrrrrr@{}}
\toprule Rule & Timing bits & vs.\ $U$ & vs.\ parity & Best & $P_0$ & $P_1$\\\midrule
$C^{[6]}$ &0&275&480&275&447&447\\
$C^{[3]}$ &12&0&0&0&451&470\\
$B_4$ &0&118&480&118&434&453\\
$B_3$ &6&60&462&45&441&464\\\bottomrule
\end{tabular*}
\rsetabnote{Counts are out of 480. The two middle columns count adaptive wins against uniform and against the better of the two fixed parities. Best counts overall adaptive winners. The last columns give four-way forecast hits.}
\end{rsetablebody}
\end{table}
\subsection{When timing changes the answer}
\Post{} With free timing, the six-update trigger beat both fixed parities in all 480 pairs but beat uniform in 275 (Table~\ref{quota}). It won 76 and 35 times in the two Track~.94 groups, five and zero in Track~.75, and 80 and 79 in Mean~.94, respectively in GRU and LSTM order. Its mean loss, $.353933$, was close to uniform's $.354190$. The full rule chose the trigger 308 times, finding all 275 wins and making 33 unnecessary changes. The diagonal rule and the history rule both scored 447 hits. Their mean risks were $.344492$ and $.344494$, versus $.344755$ for one hindsight choice per group. Most of the benefit relative to uniform is already available from differences between groups.

With a flag every step, $C^{[3]}$ never beat uniform. Its mean loss rose to $.496645$. The 470 correct full-history selections here are choices between uniform and fixed alternatives. The forecaster never selected $C^{[3]}$. With a timing bit per pair and three-bit messages, $B_3$ beat uniform 60 times, including 46 in Mean~.94 GRU. It won the full comparison 45 times. The history rule selected it 46 times and found 38 of those 45 wins. Overall four-way hits increased from 441 to 464. Mean task MSE fell from $.353272$ to $.353098$, versus $.354202$ for uniform and $.353058$ for the per-pair hindsight reference. These are comparisons of particular implementable protocols. The first flag convention is conservative. A more efficient code or a different channel can alter the conclusions.

\subsection{Audit on fresh trajectories}
\Post{} We repeated the original three-way direct test on the new quota-study trajectories, keeping all original scores fixed. Here only, $F,L'$ again use the step-12 forecast. Winner counts were 216 uniform, 214 first and 50 late. $P_0$ got 380 and $P_1$ got 437 correct. The linear displacement evaluated on the same traces picked 443 winners and the actual squared output displacement picked 451. Both latter numbers use the evaluation trajectories. The latter also requires intervening. Neither is an independent forecasting result. This check varies the Monte Carlo sample and retains the trained pairs.

\section{Does the Gain Transfer to New Networks?}\label{fresh}
\subsection{A task with different winners}
The previous comparison leaves a concern. If all networks of a given kind prefer the same schedule, a selector can look accurate without anticipating individual differences. We chose Mean~.94 GRU because $U$, $O$ and $B_3$ all won in the original 80 pairs (33, 16 and 31 times). This choice was informed by the outcomes. For this group we recorded the protocol before training another 80 independent pairs. The weights, sensor streams and all scores were new. We kept the same training procedure, per-pair calibration and charged menu $\{U,O,E,B_3\}$. The menu uses exactly 24 bits including the six timing decisions for $B_3$. All four policies shared 16,384 fresh test sequences per pair after the forecasts were saved.

The single primary contrast was mean task loss under the diagonal selector minus mean loss under the history selector. The local rule required the lower endpoint of a two-sided 95\% percentile bootstrap interval to be positive. We used 32,000 whole-pair resamples. This is a targeted replication within a selected group. It has a separate record from the earlier twelve assessments.

\begin{table}[t]
\caption{New Mean~.94 GRU pairs}\label{newtab}
\begin{rsetablebody}
\begin{tabular*}{\linewidth}{@{\extracolsep{\fill}}lrrr@{}}
\toprule Rule & Correct / 80 & Task MSE & Above best\\\midrule
Uniform $U$ &34&.259933&.006622\\
Fixed odd $O$ &20&.259814&.006503\\
Fixed even $E$ &0&.297145&.043833\\
Always $B_3$ &26&.257551&.004240\\\midrule
Diagonal $P_0$ &48&.254298&.000986\\
Shared response &61&.253501&.000189\\
Individual $P_1$ &63&.253470&.000158\\
Per-pair best &80&.253312&.000000\\\bottomrule
\end{tabular*}
\rsetabnote{Rows report selection policies. The fixed $B_3$ policy minimized mean loss in the previous group. The shared response was added after this test.}
\end{rsetablebody}
\end{table}
\Pass{} (Local plan.) The primary loss reduction was $.000827$ with interval $[.000399,.001319]$, or .325\% of the diagonal selector's risk (Table~\ref{newtab}). It met the stated criterion. The history selector improved on the diagonal choice in 29 pairs, tied in 40 and lost in 11. Mean loss fell by 1.58\% relative to always using the previously selected $B_3$ policy. A separate NumPy implementation recomputed every test block of these four policies with maximum absolute discrepancy below $10^{-12}$.

The diagonal rule correctly selected 48 winners and the full rule 63. The former never selected the odd schedule. The latter correctly identified 17 of the 20 odd-schedule wins (Table~\ref{matrix}). Of 46 pairs where changing from uniform was beneficial, the full rule stayed with uniform once. The diagonal rule missed 14. Among the other 34 pairs, the full rule made six unnecessary changes and the diagonal rule made none. The gain in sensitivity traded against false alarms.

\begin{table}[t]
\caption{Individual history selector in the new 80 pairs}\label{matrix}
\begin{rsetablebody}[.82\columnwidth]
\begin{tabular*}{\linewidth}{@{\extracolsep{\fill}}lrrrr@{}}
\toprule Measured & $U$ & $O$ & $B_3$ & Total\\\midrule
$U$ &\textbf{28}&3&3&34\\
$O$ &0&\textbf{17}&3&20\\
$B_3$ &1&7&\textbf{18}&26\\\midrule
Total &29&27&24&80\\\bottomrule
\end{tabular*}
\rsetabnote{Rows give the best measured schedule and columns the prediction. The even schedule was neither best nor predicted.}
\end{rsetablebody}
\end{table}

\subsection{How much history must be individual?}
\Post{} A better score from the full matrix could reflect a common pattern of delayed influence. We tested this possibility after the primary evaluation. For each column $j$ let $d_{ij}=G^{(i)}_{jj}$ in earlier pair $i$. Using only the 80 earlier natural response matrices in this group, form
\begin{equation}
 H^{\rm sh}_{tj}=\frac{\sum_i G^{(i)}_{tj}d_{ij}}{\sum_i d_{ij}^2},
 \qquad K^{\rm sh}_{tj}=H^{\rm sh}_{tj}G^{\rm new}_{jj}.
\end{equation}
The diagonal and natural reconstruction errors stay specific to the new pair. Each column's relative profile over time is shared. The control needs prior natural data from the group. It uses no intervention outcomes for fitting.

The shared profile got 61/80 correct. It agreed with $P_1$ in 72 cases and lost only $.000031$ in average MSE, with descriptive 95\% paired bootstrap interval $[-.000012,.000084]$. The measured best and runner-up were more than 1.96 paired Monte Carlo standard errors apart in 38 cases, using 64 blocks of 256 sequences. Both temporal rules got all 38 correct and the diagonal rule got 30. This outcome-based subset describes numerical separation only. An extra exchange check using separate sets of 8,192 records for prediction and intervention gave $\rho_S(V,R_{\rm swap})=.995$. High exchange predictability thus coexists with little established advantage of fitting a separate delay profile to each pair.

\subsection{Transfer to the other five groups}
After seeing the targeted replication, we recorded a separate secondary check in the other five groups. Each used 80 more training seeds, identical charged schedules and the same sequence counts. The 400 pairs share no seeds with the first 480 or the targeted 80. Forecasts were saved before the new interventions. The shared-profile analysis again used the corresponding earlier group's natural matrices and was exploratory.
\begin{table}[t]
\caption{New pairs outside the selected group}\label{panel}
\begin{rsetablebody}[.97\columnwidth]
\begin{tabular*}{\linewidth}{@{\extracolsep{\fill}}lrrrrr@{}}
\toprule Group & $U$ best & $P_0$ & $H$ & $P_1$ & Change\\\midrule
Track~.94 GRU &73&76&68&73&$-28.5$\\
Track~.94 LSTM &80&80&80&80&$0$\\
Track~.75 GRU &80&80&80&80&$0$\\
Track~.75 LSTM &80&80&80&80&$0$\\
Mean~.94 LSTM &80&80&75&76&$-164.1$\\
\midrule
All five groups &393&396&383&389&$-38.5$\\
\bottomrule
\end{tabular*}
\rsetabnote{The columns show uniform winners and correct four-way predictions. $H$ is the shared response control. The last column is the mean task MSE of $P_0$ minus that of $P_1$, in millionths.}
\end{rsetablebody}
\end{table}
\begin{table*}[!t]
\caption{Rules from the permutation study and their replication in scalar remote estimation}\label{tab:rules}
\centering
\begin{minipage}{.99\textwidth}
\footnotesize
\setlength{\tabcolsep}{4pt}
\renewcommand{\arraystretch}{1.10}
\begin{tabular*}{\linewidth}{@{\extracolsep{\fill}}>{\raggedright\arraybackslash}p{.345\linewidth}>{\raggedright\arraybackslash}p{.157\linewidth}>{\raggedright\arraybackslash}p{.452\linewidth}@{}}
\toprule
Permutation finding & Scalar status & Closest scalar comparison and its limits\\
\midrule
\multicolumn{3}{@{}l}{\emph{Equal payload and timing}}\\[1pt]
C4 beat uniform two-bit delivery in 372/375 comparable models (P-B1).
& Partly replicated & With timing free, $C^{[6]}$ beat $U$ in 275/480 pairs. Results varied by group, down to zero wins in one group (Table~\ref{quota}).\\[3pt]
C4 beat fixed-time four-bit delivery in 368/375 comparable models.
& Replicated & At the same precision and with free timing, $C^{[6]}$ beat the better fixed parity in all 480 pairs (Table~\ref{quota}).\\[3pt]
With flag costs, C4 still beat uniform delivery in 367/371 comparable models.
& Not replicated & With a flag per step, $C^{[3]}$ never beat $U$. Charging for twelve flags leaves capacity for only three updates.\\[3pt]
At one setting, charging for locations changed the ordinary LSTM result against U2 from 93/98 E4 wins to 23/98 (Stage C).
& Partly replicated & Timing costs also changed the winner. The trigger went from 275 wins over $U$ to zero as the quota fell. A scalar has no element addresses, so this tests a related cost only.\\[3pt]
The C8 comparison at $1/8$ was unresolved. Preset C4 covered 212/530 models and retained an advantage only in eligible GRUs.
& Not tested & Neither the higher-precision contrast nor coverage under one preset threshold per group was repeated. The scalar trigger enforces a quota.\\
\midrule
\multicolumn{3}{@{}l}{\emph{Exchange effects, decisions and individual frames}}\\[1pt]
Pre-cue type predicted two-bit damage on the main task (P-B3). S2-P1 failed with a post-cue score.
& Not tested & No scalar pre-cue type was assigned. The rank correlations in Table~\ref{primary} measure exchange displacement. They do not compare two-bit damage by type.\\[3pt]
Adding exchange type to architecture changed $0/530$ choices (Stage CG).
& Not tested & The scalar analysis added $V$ to a predictor of the loss gap (Table~\ref{primary}). It did not compare policy assignments by architecture and type.\\[3pt]
Message change predicted necessary frames better than task events (P-B7a).
& Not tested & The scalar trials scored entire policies. They did not hold one frame at a time and test its necessity against an event predictor.\\[3pt]
Type-specific schedules failed to match the threshold rule at equal accuracy (P-B7b). The earlier event-based comparison gave mixed results.
& Not tested & Scalar comparisons fixed bits and measured task error. They did not fix accuracy and count frames by type or task event.\\[3pt]
Elementwise E4 restored coverage and beat F4 in both LSTM groups. Against U2 it won in FBK-LSTM and lost in LSTM with addresses charged.
& Not tested & The scalar link has no partial vector updates. The vector comparison with C4 was itself inconclusive because coverage was limited.\\
 \addlinespace[3pt]
Grouping by task changed some GRU and vanilla RNN choices on S2, but no LSTM choices (descriptive S2-P2).
& Not tested & The scalar group benchmarks do not reapply the S2 task-conditioned rule or its eligibility and fallback criteria.\\
\bottomrule
\end{tabular*}
\rsetabnote{Replication refers to the direction of a comparable contrast. Partial replication denotes a result limited to some settings or a related cost mechanism. An untested contrast lacks a matching endpoint or control. Counts use the original denominators. The vector envelope uses accuracy and average traffic, whereas the scalar trigger uses message reconstruction error and a strict sequence budget.}
\end{minipage}
\end{table*}

\Desc{} (Local secondary comparison.) Across these groups, the mean difference was $-0.0000385$, with a descriptive 95\% interval $[-0.0000954,0.0000084]$ from 32,000 resamples stratified by group. Uniform delivery won 393/400 times (Table~\ref{panel}). The full rule found all seven beneficial departures from uniform but changed unnecessarily 11 times. The advantage over the diagonal rule did not transfer.

\subsection{Which permutation rules carried over?}\label{sec:comparison}
\Post{} Table~\ref{tab:rules} compares the two studies retrospectively. We ask whether the direction of each effect recurred, without applying the Stage B decision rules to scalar data. With free timing the trigger consistently beat a fixed schedule at the same precision. Its advantage over uniform delivery depended on the task and the cost of timing.

\section{Why Predicting a Response Can Leave the Best Policy Unknown}\label{thm}
Why did accurate exchange forecasts yield so little improvement in task performance? We use the scores and one-way link in Appendix~\ref{rse}. The receiver starts from a common state and reads only the message. Additional inputs in the permutation networks prevent direct application of the replay argument.

\subsection{State substitution and response prediction}
\rselead{Proposition 1 (prefix replay).}Replace the complete receiver state just after step $k$ with the state from an independent donor. Future outputs equal those obtained by replaying the donor's message prefix followed by the original suffix.

\rselead{Proof.}At step $k$ the replay and replacement states coincide by construction. No feedback changes the suffix. Applying the same state update and readout to the same input preserves equality at every later step. For an LSTM the state includes both the hidden vector and the cell vector.\rseend

The equality holds as a dynamical identity even when mixed prefixes and suffixes are rare under the natural distribution. Estimating the consequence from observations still needs an accurate response map on those inputs. It also gives no such identity for a sender-state replacement.

Consider the score in~\eqref{eqv}. With an exact affine response on replayed histories, $V_k$ equals the mean squared future output displacement caused by that exchange. If natural prefix covariances are nonsingular, the population unpenalized fit identifies the affine coefficients. Under nonlinearity the same calculation is a forecast to test. Different state coordinates or implementations can realize the same response.

\subsection{A margin for choosing a policy}
Use the task risk $R_q$, displacement $d_q$ and predicted score $P_q$ from Appendix~\ref{rse}. Write $\nu_t=\rseE[X^*_t\mid M_{1:t}]$, $\epsilon=\rsenorm{y-\nu}$ and $\eta_q=\rsenorm{d_q-\hat d_q}$. These are population quantities. The policy outputs are measurable in the natural message prefix. The starting point is the conditional-mean decomposition for indirect estimation under squared error~\cite{wolf1970,lee}. We apply it at each time step and allow both imperfect calibration and displacement prediction error.

\rselead{Proposition 2 (risk margin).}For any pair $a,b$ of causal policies (write $j$ for a policy index),
\begin{align}
&\left|(R_a-R_{b})-(P_a-P_{b})\right| \nonumber\\
&\ \leq \sum_{j\in\{a,b\}}\eta_j(2\sqrt{P_j}+\eta_j)
     +2\epsilon\rsenorm{d_a-d_{b}} .\label{eqbd}
\end{align}
The last norm is bounded by $\rsenorm{\hat d_a-\hat d_{b}}+\eta_a+\eta_{b}$. A predicted gap strictly larger in magnitude than the bound has the correct sign. With exact displacement and conditional-mean calibration, the forecast gap equals the task gap.

\rselead{Proof.}The conditional expectation residual is orthogonal to any square-integrable function of the corresponding prefix. Expanding the two risks, with $R_{\rm nat}$ denoting unmodified risk, gives
\begin{equation}
 R_j-R_{\rm nat}=\rsenorm{d_j}^2+2\rseip{y-\nu}{d_j}.\label{eqdec}
\end{equation}
Cauchy--Schwarz bounds the difference of cross terms. The triangle inequality gives $|\rsenorm{d_j}^2-P_j|\leq\eta_j(2\sqrt{P_j}+\eta_j)$. Adding the contributions proves~\eqref{eqbd}.\rseend

The inequality is a sufficient condition. A passive fit alone supplies neither a calibration bound $\epsilon$ against an unseen target nor an error bound $\eta_j$ on modified histories. Using the margin to certify a decision requires additional information.

\rselead{Sharpness for unrestricted targets.}Suppose $d_j=\hat d_j$ and only a calibration radius $\epsilon$ is known. For $w=d_a-d_{b}\ne0$, take conditional means $y\pm\epsilon w/\rsenorm{w}$. Both are causal and can be realized by adding independent mean-zero noise. The endpoints of the interval in~\eqref{eqbd} are attained. Equality of the margin permits a tie. This statement ranges over target laws, without imposing a fixed physical state process. The construction in Appendix~\ref{sec:construction} keeps the physical process fixed.

\rselead{Calibration in the estimation benchmark.}Because the message prefix is a function of the sensor prefix, $\nu_t=\rseE[f_t\mid M_{1:t}]$. Orthogonal projection gives $\epsilon^2\leq\rsenorm{y-f}^2$ in the population. The small validation errors suggest favorable conditions. The medians cannot certify a margin for an individual pair.

\rselead{Checking the margin on the fresh trajectories of Appendix~\ref{bridge}.}For an audit of~\eqref{eqbd}, replace the target by $f_t$ and compute all terms on the same test sequences. Direct expansion on the sample gives a bound for empirical loss relative to $f$ by using $\rsenorm{y-f}$ in place of $\epsilon$. Use the conservative individual radius
\begin{equation}
 \beta_j=\eta_j(2\sqrt{P_j}+\eta_j)+2\rsenorm{y-f}\rsenorm{d_j}.
\end{equation}
Here all norms and $P_j$ use the audit sample and the full response. All empirical conditional loss changes lay in $[P_j-\beta_j,P_j+\beta_j]$. The lowest interval ended below all competing intervals for only 3/480 three-way comparisons, versus 239/480 for the free six-update menu and 304/480 for the per-step-flag menu. This conservative diagnostic needs actual response errors and the sensor model. It cannot certify a choice from passive messages alone.

\subsection{Identical passive records, different policy rankings}\label{sec:construction}
\rselead{Proposition 3 (nonidentifiability).}There exist two deterministic causal senders for the same Gaussian tracking problem, with the same linear receiver, the same joint law of all natural messages and outputs, and the same natural MSE at each step, that strictly reverse the ordering of two equal-payload schedules. Their best choices also differ when uniform delivery is allowed.

\rselead{Construction.}Take $T=12$, $r=.94$ and a stationary standard normal process $X$ with covariance $C_{ts}=r^{|t-s|}$. Observe $Y=X+N$ with independent standard white Gaussian $N$. The target is $X_t$. Let $LL^\top=C+I$ be the lower Cholesky factorization. The standardized innovations $Z=L^{-1}Y$ are independent standard normals, available causally. Put $B=CL^{-\top}$ and $H_0=\operatorname{tril}(B)$, the causal conditional-mean matrix in innovation coordinates.

For an interval $A=[l,u]$ choose $u$ such that
\begin{equation}
 \rseE[Z_1^2\,{\bf 1}_{\{|Z_1|\in A\}}]=m=.06 .
\end{equation}
System A uses $l=0$ and system B uses $l=.8$. Their upper endpoints are about $.633382474$ and $.944766200$. Each sender sets
\begin{equation}
 M_1=(1-2{\bf 1}_{\{|Z_1|\in A\}})Z_1,\qquad M_j=Z_j\quad(j>1).
\end{equation}
The sign of a Gaussian is uniform conditional on its absolute value. Thus each sender emits the same iid standard normal process. The first innovation has cross moment $\rseE[Z_1 M_1]=c_1=1-2m=.88$ in both systems. Put $c_j=1$ for $j>1$. Since the state is jointly Gaussian with the innovations, $\rseE[X_t M_j]=B_{tj}c_j$. Both receivers use $H=H_0\operatorname{diag}(c)$ and $y=HM$. This is the optimal causal \emph{linear} receiver in both systems. Consequently the entire passive law and per-step natural MSE agree. The sign transformation is invertible and nonlinear, so this linear receiver need not give the conditional mean. The prefix-exchange displacement laws agree as well.

\begin{figure}[t]
\centering\includegraphics[width=\columnwidth]{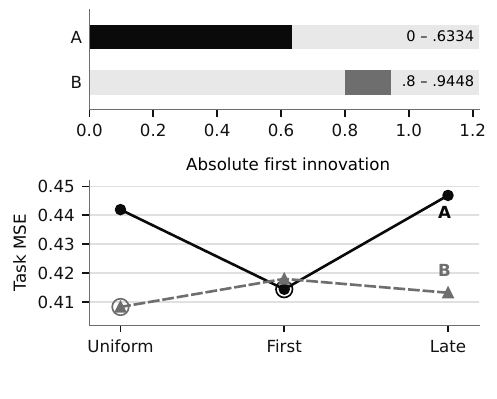}
\caption{Constructed systems. The shaded bands mark where the first innovation changes sign. Equal second-moment mass leaves the natural linear fit unchanged. The circled minima differ under direct quantization. These are analytic examples.}\label{fworld}
\end{figure}

\rselead{Verification of the reversal.}Use nearest-level symmetric scalar quantizers with positive levels
\begin{align*}
 Q_2:\ & .45278003,\ 1.51041761,\\
 Q_4:\ & .12839503,\ .38804830,\ .65675912,\ .94234046,\\
       &1.25623120,\ 1.61804639,\ 2.06901723,\ 2.73258957.
\end{align*}
For the construction the displayed decimals are exact. We use the same $U,F,L^\prime$ schedules and 24-bit payload as in Appendix~\ref{rse}. For $j\leq 11$, $B_{12,j}=rB_{11,j}$, so the terminal forecast simply omits the last innovation.

Define $a_j=\sum_{t=j}^{12} B_{tj}^2$, $v_b=\rseE[Q_b(Z)^2]$ and $h_b=\rseE[Z Q_b(Z)]$ for a standard normal $Z$. If $b_j$ is the precision at a sent step, put $h_{j,b}=h_b$ except at step one, where
\begin{equation}
 h_{1,b}=h_b-2\rseE[Z Q_b(Z){\bf 1}_{\{|Z|\in A\}}].
\end{equation}
Independence and symmetry eliminate all cross-products between distinct quantized messages. The task risk is
\begin{equation}
 R_q=1+\frac1{12}\sum_{j\ {\rm sent}}a_j
      \big(c_j^2v_{b_j}-2c_j h_{j,b_j}\big).\label{mom}
\end{equation}
The message marginals determine $v_b$. The unobserved association between $X_t$ and the sign-adjusted quantized message determines the other term.

\begin{table}[t]
\caption{Same natural records in distribution}\label{world}
\begin{rsetablebody}
\begin{tabular*}{\linewidth}{@{\extracolsep{\fill}}lrrrrr@{}}
\toprule & Natural & $U$ & $F$ & $L'$ & Gap\\\midrule
A &.353634 &.441956 &\textbf{.414431} &.446870 &$+.032439$\\
B &.353634 &\textbf{.408297} &.418014 &.413211 &$-.004804$\\\bottomrule
\end{tabular*}
\rsetabnote{Lower risk wins. The last column is the late minus first task loss.}
\end{rsetablebody}
\end{table}
To compute the entries of $B$, initialize $p_1=1$ and set $p_{j+1}=r^2p_j/(p_j+1)+1-r^2$. This is the scalar prediction variance recursion~\cite{kalman1960}. Gaussian regression gives $B_{tj}=r^{t-j}p_j/\sqrt{p_j+1}$ for $t\geq j$. With standard normal density $\phi$ and distribution $\Phi$, the truncated second moment up to $x$ is $2\Phi(x)-1-2x\phi(x)$. Integrating $z\phi(z)$ on each quantizer cell uses its endpoint density difference. These formulas give Table~\ref{world}. A rational interval check brackets the two roots in intervals of width $10^{-10}$ starting at $.6333824737$ and $.9447661999$. Taylor orders 53 and 54 bound the exponential in the finite integrals. The resulting gaps lie inside $(.032438,.032440)$ and $(-.004805,-.004803)$. This proves the reversal.\rseend

The exact linear displacement forecast gives the same positive gap, $.021680$, in both systems. Even with this forecast the selector would choose the wrong ordering in system B.

\rselead{What receiver probes can resolve.} Suppose the experimenter can change the link or exchange receiver prefixes adaptively and observes only messages and receiver outputs. Couple the two systems to use identical natural message tapes, including donor tapes, and the same random choices of the experimenter. This is possible because their message laws agree. Given identical observations so far, the next probe is the same. The common deterministic receiver returns identical outputs and there is no feedback to the sender. Induction gives identical records after each probe. The coupled records agree at every step, even if probing continues indefinitely. With equal prior probabilities any binary choice of ordering then errs with probability one half. For this constructed pair only, no number of such receiver probes distinguishes A from B, yet one known sender input $Z_1=0.3$ suffices because $0.3$ lies in the sign-flip interval of A alone, giving observable messages $M_1=-0.3$ in A and $M_1=+0.3$ in B. These discontinuous encoders establish a limit for causal systems. They give no frequency estimate for trained networks.

\section{Controlled Switching in Random Telegraph Signals}\label{app:r4}

\subsection{Scoring and the registered tests}
The design and amendment G1 specified the tests in Table~\ref{tab:r4tests}. The counts of degenerate pairs and of pairs that failed to learn were both 0. Among the 2,610 distinguishable records, the task winner was R on 1,315, U on 698 and \Cp{} on 597.

\emph{H3.} Of the 2,057 distinguishable records with a large M gap, 64 lacked a tilt value because the denominator was nonpositive. Table~\ref{tab:r4tests} reports the two registered ranges. \Desc{} For tilt above 1.1 and at most 2, M made 644 correct choices in 699 records (92.1\%). This range had no registered pass threshold.

\emph{H4.} The share for a pair and a scheme is the sum of excess losses at switches divided by the sum at all steps. We took the median of the available shares separately for R and U at 36 bits. A share can exceed 100\% or be negative because excess loss can be negative at individual steps. Table~\ref{tab:r4shares} gives every eligible setting.

\begin{table}[!ht]
\centering
\caption{H4. The median R-to-U loss ratio uses all budgets. The median shares at 36 bits must satisfy R $\geq 80\%$ and U $\leq 50\%$ in every setting with a median ratio above 2.}
\label{tab:r4shares}
\footnotesize
\setlength{\tabcolsep}{2pt}
\begin{tabular*}{\columnwidth}{@{\extracolsep{\fill}}lrrrc@{}}
\toprule
Setting & Ratio & R share & U share & Both met\\
\midrule
G050a & 93.55 & 99.7\% & 16.4\% & Yes\\
G050b & 15.96 & 103.7\% & 26.2\% & Yes\\
G050c & 2.40 & 86.1\% & $-1.3\%$ & Yes\\
G075a & 68.82 & 99.3\% & 20.9\% & Yes\\
G075b & 8.64 & 101.0\% & 26.9\% & Yes\\
G100a & 14.60 & 96.3\% & 18.3\% & Yes\\
G100b & 5.23 & 92.3\% & 29.5\% & Yes\\
G125a & 6.18 & 81.2\% & 25.7\% & Yes\\
G125b & 2.85 & 81.7\% & 30.6\% & Yes\\
G150a & 2.70 & 46.9\% & 27.1\% & No\\
G200a & 2.27 & 43.5\% & 25.4\% & No\\
\bottomrule
\end{tabular*}
\end{table}

\subsection{Hit rates by noise level and switching probability}
\Desc{} No pass threshold was registered for the location of the boundary. Table~\ref{tab:r4settings} uses each predictor's own large-gap records with distinguishable task winners. Following amendment G1, we read each noise level in descending order of $q$ and report the first adjacent change from at least 90\% to below 90\%, without interpolation.

\begin{table*}[!t]
\centering
\caption{Round Four by setting. Descriptive, with no registered pass threshold for the boundary. The resolved column counts all distinguishable task winners. Each hit rate uses the resolved records with a large gap for the indicated predictor. The last column is the median R-to-U loss ratio.}
\label{tab:r4settings}
\footnotesize
\setlength{\tabcolsep}{3pt}
\begin{tabular*}{\textwidth}{@{\extracolsep{\fill}}lrrrrrrrr@{}}
\toprule
 & & & & \multicolumn{2}{c}{Formula (V2)} & \multicolumn{2}{c}{Replay (M)} & \\
\cmidrule(lr){5-6}\cmidrule(lr){7-8}
Setting & Noise & $q$ & Resolved & Hits/eligible & Hit rate & Hits/eligible & Hit rate & Median ratio\\
\midrule
G300a & 0.25 & 0.3 & 79 & 24/43 & 55.8\% & 22/31 & 71.0\% & 1.69\\
G250a & 0.25 & 0.25 & 80 & 17/59 & 28.8\% & 17/34 & 50.0\% & 1.71\\
G200a & 0.25 & 0.2 & 87 & 32/45 & 71.1\% & 47/59 & 79.7\% & 2.27\\
G150a & 0.25 & 0.15 & 100 & 70/83 & 84.3\% & 73/86 & 84.9\% & 2.70\\
G125a & 0.25 & 0.125 & 93 & 54/88 & 61.4\% & 55/89 & 61.8\% & 6.18\\
G100a & 0.25 & 0.1 & 113 & 53/96 & 55.2\% & 54/101 & 53.5\% & 14.60\\
G075a & 0.25 & 0.075 & 135 & 56/90 & 62.2\% & 55/87 & 63.2\% & 68.82\\
G050a & 0.25 & 0.05 & 133 & 60/97 & 61.9\% & 59/95 & 62.1\% & 93.55\\
\midrule
G300b & 0.5 & 0.3 & 72 & 62/69 & 89.9\% & 50/56 & 89.3\% & 1.18\\
G250b & 0.5 & 0.25 & 73 & 71/72 & 98.6\% & 70/71 & 98.6\% & 1.26\\
G200b & 0.5 & 0.2 & 84 & 48/78 & 61.5\% & 48/78 & 61.5\% & 1.67\\
G150b & 0.5 & 0.15 & 84 & 38/62 & 61.3\% & 39/64 & 60.9\% & 1.92\\
G125b & 0.5 & 0.125 & 99 & 24/72 & 33.3\% & 23/73 & 31.5\% & 2.85\\
G100b & 0.5 & 0.1 & 108 & 14/74 & 18.9\% & 10/70 & 14.3\% & 5.23\\
G075b & 0.5 & 0.075 & 134 & 22/85 & 25.9\% & 15/80 & 18.8\% & 8.64\\
G050b & 0.5 & 0.05 & 143 & 26/67 & 38.8\% & 25/67 & 37.3\% & 15.96\\
\midrule
G300c & 1 & 0.3 & 109 & 57/57 & 100.0\% & 58/58 & 100.0\% & 0.98\\
G250c & 1 & 0.25 & 132 & 109/109 & 100.0\% & 107/107 & 100.0\% & 1.00\\
G200c & 1 & 0.2 & 140 & 139/139 & 100.0\% & 139/139 & 100.0\% & 1.07\\
G150c & 1 & 0.15 & 143 & 143/143 & 100.0\% & 143/143 & 100.0\% & 1.19\\
G125c & 1 & 0.125 & 142 & 142/142 & 100.0\% & 142/142 & 100.0\% & 1.26\\
G100c & 1 & 0.1 & 120 & 120/120 & 100.0\% & 120/120 & 100.0\% & 1.52\\
G075c & 1 & 0.075 & 111 & 109/111 & 98.2\% & 109/111 & 98.2\% & 1.74\\
G050c & 1 & 0.05 & 96 & 44/96 & 45.8\% & 44/96 & 45.8\% & 2.40\\
\bottomrule
\end{tabular*}
\end{table*}

At noise 1.0, V2 and M both reached at least 90\% from $q=0.075$ to $0.30$ and fell below it at $q=0.05$.
At noise 0.5, both were already below 90\% at $q=0.30$ (89.9\% for V2 and 89.3\% for M). Both reached at least 90\% at $q=0.25$ and fell below it at $q=0.20$, remaining below it at all lower values of $q$.
At noise 0.25, both were below 90\% at all eight switching probabilities, so there was no downward crossing.
The boundary varied with noise level and was not determined by switching probability alone.

\Desc{} The Spearman correlation defined for H2 was $-1.00$ at both noise 0.25 and noise 1.0. Only noise 0.5 carried a registered criterion for H2.

\subsection{Additional descriptive measures}
\Desc{} No pass thresholds were registered for any of the following summaries.

\emph{Round Three measures.}
We applied the Round Three definitions of T1 through T6. The family-specific condition of T1 does not apply because this round covers a single family.
T1 was 73.2\% (1,534/2,097). At noise levels 0.25, 0.5 and 1.0, T1 was 60.9\% (366/601), 52.7\% (305/579) and 94.1\% (863/917), respectively.
T2 was 80.3\%. The mean cost for T3a was 637\% across 513 records. At noise levels 0.25, 0.5 and 1.0, the means were 1,451\%, 42.6\% and 0.01\%, respectively. T3b was 85.6\%.
T4 was $-1.3$ percentage points (V2 68.3\%, M 69.6\%). T5 was 98.3\%. T6 was $+10.4$ percentage points (F1 57.9\%, ALWAYS-R 50.4\%, TWO 56.4\%).

\emph{Cell type.}
Table~\ref{tab:r4cell} separates the results by recurrent cell. For H4, we retained the 11 settings selected using the pooled data. The settings that missed the share requirements were G150a and G200a for GRU and G125a, G150a and G200a for LSTM.

\begin{table}[!t]
\centering
\caption{Round Four by cell type. Descriptive, with no registered thresholds for the split. The last row gives V2 hits on distinguishable records with a large V2 gap.}
\label{tab:r4cell}
\footnotesize
\setlength{\tabcolsep}{2pt}
\begin{tabular*}{\columnwidth}{@{\extracolsep{\fill}}lrr@{}}
\toprule
Measure & GRU & LSTM\\
\midrule
H1, G100b & 4/38 & 10/36\\
H1, G300b & 28/34 & 34/35\\
H2 & $-1.00$ & $-0.98$\\
H3, tilt $\leq 1.1$ & 360/395 = 91.1\% & 432/488 = 88.5\%\\
H3, tilt $>2$ & 29/290 = 10.0\% & 12/121 = 9.9\%\\
H4, settings meeting both shares & 9 & 8\\
H5 & 1,489/1,496 & 1,354/1,355\\
V2 hits & 748/1,093 = 68.4\% & 786/1,004 = 78.3\%\\
\bottomrule
\end{tabular*}
\end{table}

\emph{Sensitivity unevenness.}
The cutoff of 0.5 came from a post hoc analysis in Round Three. We use it only for description in Round Four. The unit here is a network pair. We included the 1,020 pairs with at least one distinguishable record with a large M gap.
Of the 928 pairs with unevenness above 0.5, 401 had at least one M miss. Of the 92 pairs with unevenness at or below 0.5, 0 had a miss.

\emph{Predicted tilt.}
Table~\ref{tab:r4warning} covers the 2,057 distinguishable records with a large M gap. A warning means that $\text{predicted tilt}/(1+\text{M gap})\geq 0.85$. Round Three used the sensitivity map with $\sigma=0.4$. We also applied the same rule with the map for $\sigma=0.1$.

\begin{table}[!t]
\centering
\caption{Round Four warnings and M outcomes. Descriptive, with no registered pass threshold.}
\label{tab:r4warning}
\footnotesize
\setlength{\tabcolsep}{2pt}
\begin{tabular*}{\columnwidth}{@{\extracolsep{\fill}}lrrrr@{}}
\toprule
 & \multicolumn{2}{c}{Warning} & \multicolumn{2}{c}{No warning}\\
\cmidrule(lr){2-3}\cmidrule(lr){4-5}
Map & Miss & Hit & Miss & Hit\\
\midrule
$\sigma=0.4$ & 279 & 204 & 254 & 1,320\\
$\sigma=0.1$ & 254 & 218 & 279 & 1,306\\
\bottomrule
\end{tabular*}
\end{table}

\emph{Correlations.}
For U and R separately, we divided the mean squared standardized message error at switches by its counterpart at all other steps. Across records, the Spearman correlation of this error ratio with the R-to-U loss ratio was $-0.48$ for U and $0.71$ for R. Across pairs, the Spearman correlation between sensitivity unevenness and the pair's median loss ratio was $0.68$.

\emph{Missing values.}
Across all records, the R-to-U loss ratio was missing in 219 records and tilt in 195. The share attributable to switches was missing in 11 rows for R and 6 for U.

\emph{Cost of a V2 miss.}
Among the 563 distinguishable records with a large V2 gap on which V2 missed, the median relative excess of the chosen scheme's task error over the lowest task error among U, R and \Cp{} was 56.5\%.

\subsection{Source of the results and limits of the audit}
\emph{Delivery.} The execution session ended before the main audit archive was sent. The university mail gateway rejected both messages carrying the original pair tables and data blocks. The auditor retrieved the attachments from sent mail and verified the archive hashes and the manifests inside both archives. The complete Stage~3 directory manifest was unavailable. Only its reported hash appeared in the correspondence. The auditor did not use the separate CSV copy or inspect the contents of the 3 run files.

\emph{Independent scoring.} All Round Four numbers come from the auditor's independent calculations. The auditor used the frozen input generator, verified trained weights and time-stamped trigger configurations, with separate forward passes, coding routines and scoring code. The auditor recomputed U, R and \Cp{} for all 1,152 pairs and 3,456 records without rerunning the execution program. Applying the same independent scoring code to the delivered arrays and time-step tables and to the recomputed data yielded identical counts and verdicts. The task winner and resolution flag agreed on every record.

\emph{Unavailable comparisons.} The auditor did not receive the execution team's scoring tables, report, merged measurements, calibration summary, release records or check records. The verdicts agreed with the brief statement visible in the execution session. No entry-by-entry comparison with the execution team's scoring tables was possible.

\emph{Partial checks.} For the separate task-calibrated trigger, the auditor recomputed 228 pairs and checked only the selected configuration and its error in the calibration table. The auditor checked task MSE after error reassignment row by row without summarizing it. The descriptive T1 through T6 results, cell-type breakdowns and both sensitivity rules above each came from a single calculation with no second source for comparison.

\section{Receiver Replay and the Fifth Prospective Test}\label{app:r5}

\subsection{How the candidates were chosen}
\Post{} For v0.3 we compared three ways to account for the receiver after Rounds~3 and~4. Candidate A weighted squared message errors by a map of the receiver's sensitivity. Receiver replay (B) passed entire reconstructed sequences through the receiver. The switching rule (C) used V2 for pairs with sensitivity unevenness at or below 0.5 and B otherwise. Table~\ref{tab:r5dev} uses only development data. Weighting at $\sigma=0.4$ improved the telegraph results modestly. The contrast with B suggests a nonlinear receiver response that a simple multiplier does not capture.

\begin{table}[!ht]
\centering
\caption{Post hoc, in-sample development results. Each entry counts hits among distinguishable records with a large gap for the indicated method. A was not evaluated in Round Three.}
\label{tab:r5dev}
\footnotesize
\setlength{\tabcolsep}{1pt}
\begin{tabular*}{\columnwidth}{@{\extracolsep{\fill}}lrr@{}}
\toprule
Method & Round Four & Round Three\\
 & Telegraph signals & 27 settings\\
\midrule
V2 & 1,534/2,097 (73.2\%) & 2,318/2,409 (96.2\%)\\
M & 1,524/2,057 (74.1\%) & 2,241/2,334 (96.0\%)\\
A ($\sigma=0.4$) & 1,635/2,087 (78.3\%) & ---\\
B & 2,138/2,141 (99.9\%) & 2,463/2,465 (99.9\%)\\
C & 2,133/2,136 (99.9\%) & 2,466/2,477 (99.6\%)\\
\bottomrule
\end{tabular*}
\end{table}

\Post{} The cutoff of 0.5 came from Round Three alone. On distinguishable records with a large V2 gap, V2 was correct on 1,965/1,975 (99.5\%) at or below the cutoff and 353/434 (81.3\%) above it. Round Four played no part in setting the cutoff. V2 was correct on 229/229 eligible records at or below it in that round. The auditor set all six Round Five criteria after seeing these development results and before any Round Five training.

\subsection{Receiver replay and sensitivity unevenness}
Write $f$ for the frozen receiver. For each network pair, let $m_i$ be the natural message sequence on trial $i$ of stream~8 and $q_{ji}$ its reconstruction under scheme $j$. Use the stream~1 means and standard deviations for calibration. At each bit cap $B$, replay U and R with $B/12$ bits per step and replay \Cp{} with the transmission count, payload precision and threshold chosen by M. Upright B denotes receiver replay and italic $B$ denotes the bit cap. Score each scheme by
\[
 E_j=\operatorname{mean}_{i,t}
 \left(f(q_{ji})_t-f(m_i)_t\right)^2,
 \qquad j\in\{\mathrm{U},\mathrm{R},\Cp\}.
\]
The mean covers all 12 steps of all 8,192 sequences. B chooses the smallest score, breaking ties in the order U, R, \Cp{}. Its gap is the second smallest score divided by the smallest, minus one. A nonpositive minimum makes the gap missing. A large gap is at least 0.20. In K6, the denominator for scheme $j$ is its task mean squared error on stream~9 minus the natural link's task mean squared error on the same stream. We take the median of the recordwise ratios for each scheme separately, retaining only positive denominators.

The sensitivity map uses the first 4,096 sequences on stream~8 and perturbation scale $\sigma=0.1$. Sensitivity unevenness is the variance of the map divided by the square of its mean. We call a pair uniform at or below 0.5 and uneven above 0.5. Computing the map requires 12 receiver passes, whereas replaying the schemes at one budget takes 3. The map describes where V2 worked. Checking that condition itself requires receiver access and offers no computational shortcut.

\subsection{Cohorts and task generators}

Each of the 12 settings included 24 GRU and 24 LSTM sender--receiver
pairs. The 576 pairs yielded 1,728 records across the 24-, 36-, and
48-bit budgets. As in Rounds~3 and~4, the sender and receiver each
had 10 recurrent units. The sender transmitted one scalar per step
over 12 steps.
We trained them jointly without quantization for 3,000 updates with
64 sequences per batch.

\emph{Replication cohort (288 pairs).}
We reused the frozen generators for O3, DP, Q30, and S2 from Round~3
and the random telegraph settings G100b and G300b from Round~4
(noise scale 0.5, flip probabilities 0.10 and 0.30, respectively).
Only the network seeds and data streams changed. None of these settings
used a precomputed window library. This cohort tests reproducibility
across network and data draws within familiar tasks.

\emph{New-task cohort (288 pairs).}
The primary test concerned generalization to six tasks on which no
networks had previously been trained. The auditor selected the tasks
without computing signal statistics or predicting which side of the
sensitivity cutoff the pairs would occupy.

For steps \(t=0,\ldots,11\), let \(x_t\) and \(y_t\) denote the input
and target. All \(g_t\) and \(g'_t\) are independent standard normal
draws. For each sequence, the generator draws the signal first and the
observation noise second.

\emph{SG and TH3.}
Starting from zero, run the AR(1) process
\[
 z_t=0.9z_{t-1}+\sqrt{1-0.81}\,g_t
\]
for 64 burn-in steps and retain the next 12 steps. Both tasks use
\(x_t=z_t+0.25g'_t\). For SG, \(y_t=+1\) if \(z_t\geq 0\) and
\(-1\) otherwise. For TH3, \(y_t=\tanh(3z_t)\).

\emph{T3.}
Draw \(s_0\) uniformly from \(\{-1,0,+1\}\). At each subsequent step,
switch with probability 0.10, choosing either other state with equal
probability. Otherwise retain the current state. Set \(x_t=s_t+0.5g_t\)
and \(y_t=s_t\).

\emph{DL1.}
Draw the symbols \(a_t\) independently and uniformly from
\(\{-1,+1\}\). Set \(x_t=a_t+0.5g_t\), \(y_0=0\), and
\(y_t=a_{t-1}\) for \(t\geq 1\).

\emph{SPK.}
Draw independent Bernoulli variables \(e_t\) with success probability
0.15. Set \(x_t=e_t+0.3g_t\) and \(y_t=e_t\).

\emph{SIN2.}
Draw \(\phi_1,\phi_2\) independently and uniformly on \([0,2\pi)\)
for each sequence. The clean signal is
\[
 z_t=\sin(\pi t/6+\phi_1)+\sin(\pi t/2+\phi_2).
\]
Set \(x_t=z_t+0.5g_t\) and \(y_t=z_t\).

\subsection{Registration, prediction and evaluation}
Claude, acting as auditor, drafted the design and thresholds and selected the new tasks. X.~Yang authorized registration. This authorization does not imply a line-by-line review of the predictions or scores. Table~\ref{tab:hash} lists the formula, design, amendment and dated records. The execution session froze the code and submitted it for checking before training. Amendment Z1 retained the earlier numerical routines and clarified the entry point, smoke tests, incidental outputs and task roster. Incidental fixed-rule, free-timing and 12-bit results did not enter the analysis. We specified in advance that all verdicts would stand without retraining, task replacement or threshold changes.

After training, the execution session used only the trained weights and streams 1, 2, 7 and 8 to generate the predictions. The auditor recomputed them using the frozen input generator and V2 formula code, with separate forward passes, coding routines, threshold selection, sensitivity maps and receiver replay. The second time stamp fixed the predictions, gap flags, sensitivity classifications and trigger configurations before evaluation on stream~9. The evaluation log starts after that time stamp. The measured \Cp{} configurations matched M's frozen configurations in all 1,728 records.

All 576 pairs entered scoring, with 0 degenerate pairs and 0 that failed to learn. For each of the 24-, 36- and 48-bit budgets, a record is distinguishable when the two lowest measured task losses differ by more than twice the paired standard error across 64 blocks. The new tasks constitute the primary test. We report replication and pooled verdicts separately. K3 tested V2 alone. The K3 and K4 sample minima in Table~\ref{tab:r5main} determine testability. Missing a minimum would leave the relevant criterion untestable.

\emph{Scope of verification.} The auditor reproduced the predicted choices and flags, then independently recomputed the measured losses on stream~9 from the saved weights and scored both sets of block losses with separate code. The measured winners and distinguishability flags agreed on all 1,728 records. Counts agreed in all 12 settings, and all counts and verdicts agreed for the new tasks, replication and pooled data. The maximum absolute difference for a block was $1\times10^{-12}$. The maximum relative differences were $1\times10^{-11}$ for mean losses and $2\times10^{-13}$ for the numerical entries in the score tables.

The auditor did not independently recompute the tables for T1 through T6, the separate SG versus TH3 comparison or the breakdowns by cell type. The descriptive results reported below come from the auditor's own scoring. The auditor checked the hashes of the audit and runtime files without running the execution session's programs. The returned data agree with the use of the original weights and frozen trigger configurations. They cannot independently establish every step taken in the execution session.

\subsection{Results by setting and comparator}
\Desc{} Table~\ref{tab:r5settings} combines the medians fixed at the second time stamp with the subsequent task scores. K1 sets a minimum hit rate for qualifying settings. The remaining breakdowns have no registered pass thresholds. Of 159 uniform pairs, 43 came from the new tasks (SIN2 38, TH3 3, T3 2) and 116 from replication (Q30 48, S2 43, DP 18, O3 7).

\begin{table*}[!t]
\centering
\caption{Round Five by setting. Descriptive. Resolved denotes distinguishable task winners out of 144 records per setting. The first three hit counts use all resolved records. The last three columns require resolution and a large gap for the named method. A cell of 0/0 means there were no eligible records.}
\label{tab:r5settings}
\footnotesize
\setlength{\tabcolsep}{2pt}
\renewcommand{\arraystretch}{1.04}
\begin{tabular*}{\textwidth}{@{\extracolsep{\fill}}llrrrrrrrr@{}}
\toprule
 & & Median & & \multicolumn{3}{c}{Hits, all resolved} & \multicolumn{3}{c}{Hits / eligible, large gap}\\
\cmidrule(lr){5-7}\cmidrule(lr){8-10}
Cohort & Task & unevenness & Resolved & B & V2 & M & B & V2, uniform & V2, uneven\\
\midrule
New & SG & 3.203 & 143 & 143 & 142 & 142 & 137/137 & 0/0 & 142/143\\
 & TH3 & 1.436 & 144 & 144 & 144 & 144 & 144/144 & 9/9 & 135/135\\
 & T3 & 1.162 & 139 & 139 & 86 & 90 & 107/107 & 4/4 & 67/97\\
 & DL1 & 6.737 & 97 & 96 & 81 & 80 & 51/51 & 0/0 & 46/49\\
 & SPK & 9.095 & 33 & 32 & 4 & 5 & 1/1 & 0/0 & 0/0\\
 & SIN2 & 0.392 & 124 & 124 & 124 & 124 & 63/63 & 57/57 & 10/10\\
\midrule
Replication & G100b & 18.896 & 111 & 111 & 28 & 21 & 90/90 & 0/0 & 9/67\\
 & G300b & 12.187 & 79 & 78 & 74 & 74 & 47/47 & 0/0 & 70/75\\
 & O3 & 1.607 & 138 & 135 & 114 & 114 & 89/89 & 10/10 & 56/63\\
 & DP & 0.844 & 136 & 135 & 88 & 93 & 1/1 & 0/0 & 5/5\\
 & Q30 & 0.017 & 144 & 144 & 144 & 144 & 144/144 & 144/144 & 0/0\\
 & S2 & 0.330 & 96 & 93 & 92 & 92 & 9/9 & 8/8 & 2/2\\
\bottomrule
\end{tabular*}
\end{table*}

\Desc{} For uneven pairs with a large V2 gap and a distinguishable winner, V2 chose correctly in 142/143 cases on SG, 135/135 on TH3 and 67/97 on T3. The TH3 and T3 counts here exclude the 3 and 2 uniform pairs, respectively. On SPK, V2 chose correctly in 4/33 cases across all distinguishable records. No distinguishable SPK record had a large V2 gap, so SPK contributed no evidence to K4. SPK and DP had 33/144 and 136/144 distinguishable records, respectively. Only one record in each setting was both distinguishable and a large-gap case for B.

\Desc{} In G100b, V2 again missed most large-gap choices (9/67 correct), as in the earlier telegraph test. B was correct on 90/90. Each gap defines its own eligible set. Across all 1,384 distinguishable records, B missed 10 times, all on small gaps (DL1 1, SPK 1, G300b 1, O3 3, DP 1, S2 3). Among distinguishable records the measured winners were R on 485, U on 192 and \Cp{} on 3 in the new tasks and R on 455, U on 198 and \Cp{} on 51 in replication.

\begin{table}[!ht]
\centering
\caption{Round Five descriptive comparisons. Counts use all distinguishable records except in the V2 large-gap rows. Cost is the mean relative excess of the selected scheme's task loss over the lowest measured loss.}
\label{tab:r5others}
\footnotesize
\setlength{\tabcolsep}{1pt}
\begin{tabular*}{\columnwidth}{@{\extracolsep{\fill}}lrrr@{}}
\toprule
Measure & New tasks & Replication & Pooled\\
\midrule
Distinguishable & 680 & 704 & 1,384\\
M hits & 585 & 538 & 1,123\\
C hits & 678 & 670 & 1,348\\
F1 hits & 521 & 408 & 929\\
TWO hits & 485 & 459 & 944\\
ALWAYS-R hits & 485 & 455 & 940\\
\midrule
V2 large-gap hits & 470/504 & 304/374 & 774/878\\
V2 hit rate at large gaps & 93.3\% & 81.3\% & 88.2\%\\
Mean cost, B & 0.004\% & 0.028\% & 0.016\%\\
Mean cost, V2 & 0.61\% & 6.97\% & 3.85\%\\
\bottomrule
\end{tabular*}
\end{table}

\Desc{} Table~\ref{tab:r5others} reports the other methods and costs. The rule C that switches between V2 and B had no registered pass threshold. The V2 large-gap rows pool both sides of the sensitivity cutoff.

\section{Author Contributions and Use of AI Tools}
\label{sec:ai}
X.~Yang posed the equal-bit question, selected the title, and organized the study around what can be observed, how accurately an intervention can be predicted and whether that prediction improves communication. He specified the transition from persistent to continuously changing messages, proposed classifying a message before evaluating candidate codes and required an equal-bit comparison even for the high-budget example. He selected the remote estimation benchmark, the observation limits, the contemporaneous-gain control and the tests of actual exchanges and communication changes. He determined how to credit Howe's earlier question and use it in constructing baselines.

After the second round, X.~Yang asked whether omitted factors explained the misses. He requested that a close prediction be flagged while still returning a choice, selected replay for the trigger, added new tasks to the third round to check dependence on previously seen settings and requested the investigation of G10 and the boundary of the prediction. After the controlled experiment, he requested a revised method and decided to test it prospectively on new tasks in a preregistered study. He pointed out that designers usually have access to the receiver (otherwise the task itself would be ill-defined), so we present receiver replay as the default method and the formula as an option when the receiver is unavailable. T.~Guo identified the electronic hardware application of the two-module model in~\cite{yang2026} and contributed ideas and guidance on electronic signal transmission. The authors chose among designs, adopted predictions, interpreted the evidence and take responsibility for the manuscript.

For the working-memory study, X.~Yang posed the questions, made the design choices and stated or adopted the registered predictions before the corresponding results existed. He adopted both Stage C analyses and specified the direction of S2-P1. Claude and Claude Code (Anthropic) and ChatGPT (OpenAI) assisted with the designs and analyses, wrote and reviewed code, drafted the predictions and decision rules, computed verdicts under the recorded criteria, assisted with literature searches and drafted the original manuscript from the time-stamped records. The authors reviewed the original version.

For the scalar studies, ChatGPT and Codex (OpenAI) assisted with the derivations and experimental designs, wrote and ran experimental code, checked records and drafted revisions. Claude (Anthropic) assisted with the test designs, decision criteria and derivations, and independently recomputed and checked results within the audit scope stated in the appendices. ChatGPT and Claude assisted with the literature review. The records distinguish authorization to fix a plan from line-by-line review.

\section*{Acknowledgment}
The working-memory computations used the Tillicum cluster of the University of Washington. The additional estimation experiments used a separate CPU environment.

\end{document}